\documentclass{article}

\usepackage{microtype}
\usepackage{graphicx}
\usepackage{caption}
\usepackage{subcaption}
\usepackage{booktabs}
\usepackage{multirow}
\usepackage{colortbl}
\usepackage{xcolor}
\usepackage[hyphens]{url}
\usepackage{hyperref}
\expandafter\def\expandafter\UrlBreaks\expandafter{\UrlBreaks\do\/\do-\do.\do=\do_\do?\do\&}

\usepackage[preprint]{preprint_clean}
\makeatletter
\renewcommand{\today}{December 16, 2026}
\renewcommand{\PREP@preprint}{\textit{Preprint. December 16, 2026.}}
\renewcommand{\printAffiliationsAndNotice}[1]{%
  {\let\thefootnote\relax\long\def\@makefntext##1{\noindent ##1}%
   \footnotetext{\parbox[t]{\columnwidth}{\raggedright #1\par\smallskip\Notice@String}}}%
}
\renewenvironment{abstract}{%
  \centerline{\large\bf Abstract}%
  \vspace{-0.10in}\begin{quote}%
}{%
  \par\end{quote}\vskip 0.08in%
}
\makeatother

\usepackage{amsmath}
\usepackage{amssymb}
\usepackage{mathtools}
\usepackage{amsthm}
\usepackage[capitalize,noabbrev]{cleveref}

\definecolor{accentTeal}{HTML}{0B6E75}
\definecolor{accentTealDark}{HTML}{074A4F}
\definecolor{accentTealSoft}{HTML}{E6F4F4}
\definecolor{accentRust}{HTML}{C45136}
\definecolor{inkDark}{HTML}{1E293B}
\definecolor{inkMuted}{HTML}{5A6577}

\hypersetup{
  colorlinks=true,
  linkcolor=accentTeal,
  citecolor=accentTeal,
  urlcolor=accentTeal,
  pdftitle={Evidence Grounding Without the Global Caution Shortcut},
  pdfsubject={Technical Preprint},
  pdfkeywords={WITNESS, Evidence Grounding, Global Caution Shortcut, Selective Abstention, Hallucination Mitigation, Multimodal LLMs, Audio-Visual QA, Multi-Hop Reasoning, Post-Training}
}

\newcommand{\witnessName}{WITNESS}
\newcommand{\posdelta}[1]{\textcolor{accentTealDark}{\textbf{#1}}}
\newcommand{\negdelta}[1]{\textcolor{accentRust}{#1}}
\newcommand{\narrowtablebox}[1]{\resizebox{\columnwidth}{!}{#1}}

\theoremstyle{plain}

\newtheorem{proposition}{Proposition}[section]
\theoremstyle{definition}

\preptitlerunning{Evidence Grounding Without the Global Caution Shortcut}

\begin{document}

\twocolumn[{
  \vspace*{-0.22in}
  \preptitle{Evidence Grounding Without the Global Caution Shortcut}
  \vspace*{-0.06in}
  \prepsetsymbol{corr}{$\dagger$}
  \prepsetsymbol{code}{$\ddagger$}
  \begin{prepauthorlist}
    \prepauthor{Leiyue Chen}{code}
    \prepauthor{Hailun Xu}{}
    \prepauthor{Kun Xu}{}
    \prepauthor{Kanchan Sarkar}{corr}
  \end{prepauthorlist}
  \prepkeywords{WITNESS, Evidence Grounding, Global Caution Shortcut, Selective Abstention, Multimodal LLMs, Multi-Hop Reasoning, Post-Training}
  {\setlength{\parskip}{0pt}%
   \vskip 0.11in
   {\centering\fontsize{7.8}{9.8}\selectfont\textcolor{accentTealDark}{\textbf{Keywords:}}~\textcolor{inkMuted}{\witnessName\ $\cdot$ Evidence Grounding $\cdot$ Global Caution Shortcut $\cdot$ Selective Abstention $\cdot$ Multimodal LLMs $\cdot$ Multi-Hop QA}\par}
   \vskip 0.045in
   {\centering\fontsize{8.0}{10.0}\selectfont\href{https://github.com/softprior/WITNESS}{\raisebox{-0.10em}{\includegraphics[height=0.92em]{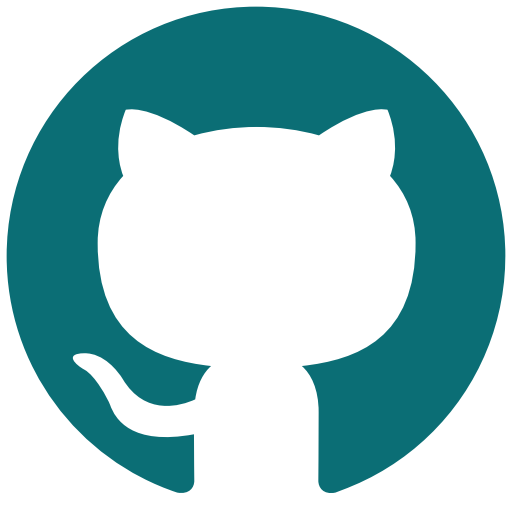}}~~\texttt{github.com/softprior/WITNESS}}\par}%
  }
  \vskip 0.21in
  \begin{center}
    \includegraphics[width=0.925\textwidth]{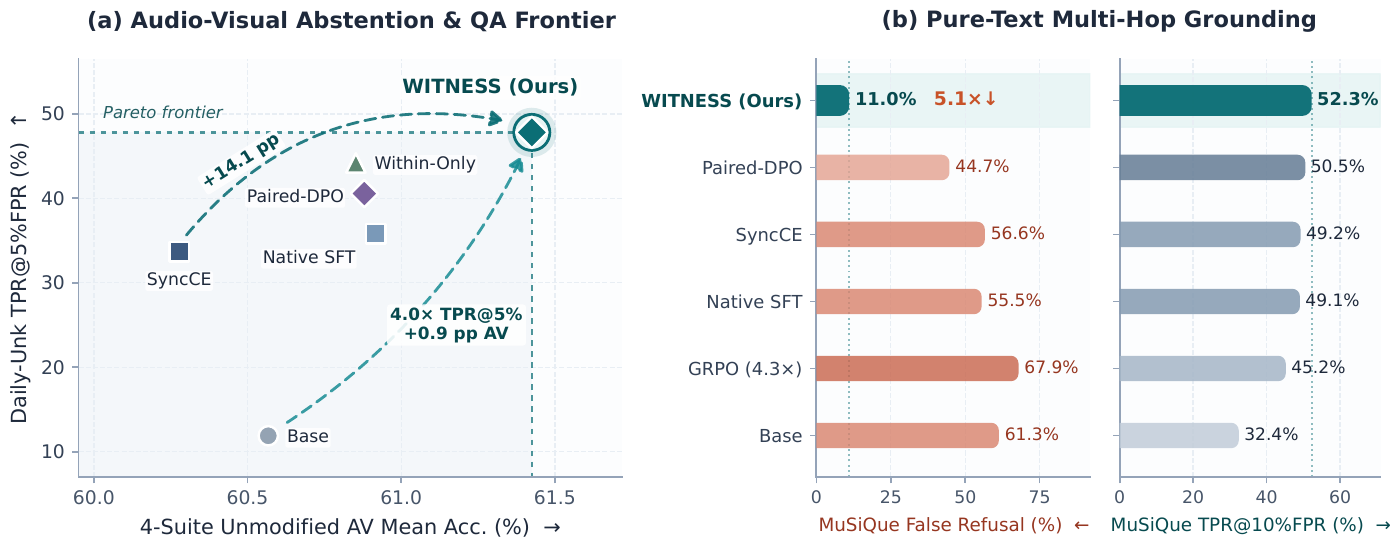}
    \vspace{-0.15em}
    \captionof{figure}{\textbf{\witnessName\ advances the audio-visual grounding--QA frontier on \texttt{Qwen2.5-Omni-7B} (a; 4-suite mean, per-suite in \cref{tab:av_main}) and cuts multi-hop refusals $5.1\times$ while leading \texttt{MuSiQue-Full} \texttt{TPR@10\%FPR} (b)}.}
    \label{fig:teaser}
  \end{center}
  \vskip 0.27in\kern 0pt
}]

\printAffiliationsAndNotice{%
  \textsuperscript{$\dagger$}Corresponding author and project lead: \textless{}kanchansarkar9975@iitbombay.org\textgreater{}.\\
  \textsuperscript{$\ddagger$}Questions and code inquiries: \textless{}leiyue.ml@gmail.com\textgreater{}.%
}%
\begin{abstract}
Teaching models to answer with evidence and abstain without it should be simple, yet supervised fine-tuning (SFT) on minimal pairs still leaves them refusing answerables while missing omissions.
Across three 7B backbones, we trace this to a \emph{global caution shortcut} in cross-entropy (CE) from shared-context gradients; within-pair ranking cancels it by scattering question baselines.

We introduce \witnessName, factoring step-0 likelihood to preserve answer learning while replacing the pointwise gate with counterfactual and cross-question pooling at $1\times$ memory.
Across three seeds against calibrated CE (plus Seed-42 DPO, GRPO, probes, full-FT, and $14\text{B}$), \witnessName\ cuts multi-hop refusals $5$--$9\times$ and lifts low-FPR recall (\texttt{Daily-Unk} \texttt{TPR@5\%} $35.3{\to}50.6\%$; $7{:}1$ \texttt{MuSiQue} $+8.2\,$pp), trading $0.7$--$1.2\,$pp AUROC ($6.3$--$6.5\,$pp \texttt{TPR@10\%}) on $1{:}1$ \texttt{SQuAD 2.0} before tying at $15{:}1$.
\end{abstract}

\section{Introduction}
\label{sec:intro}

A trustworthy assistant does not merely know when to stay silent.
It must act as a faithful \emph{witness} to supplied evidence: answering decisively when supporting text, frames, or audio are present; updating its answer when evidence changes; and abstaining cleanly when a crucial passage, sound event, or spoken anchor disappears.
Yet strong language and omni-modal models routinely fail this test~\citep{kirichenko2025abstentionbench,trivedi2022musique,zhou2025dailyomni,radevski2025dave,gong2025avodyssey}, either hallucinating from priors or retreating into blanket refusal.

The standard remedy is supervised fine-tuning (SFT) on counterfactual pairs consisting of an answerable view $x_q^+$ and an unanswerable view $x_q^-$ formed by removing a supporting passage or displacing an aligned audio-visual (AV) window~\citep{zhang2024rtuning,rajpurkar2018squad2,arasteh2026casegrounded}.
This raises a sharp puzzle: \emph{if a model trains on exact minimal pairs $(x_q^+, x_q^-)$, why does cross-entropy (CE) still leave it refusing over half of answerable multi-hop questions while missing subtle omissions?}

\begin{figure*}[t]
  \centering
  \includegraphics[width=\textwidth]{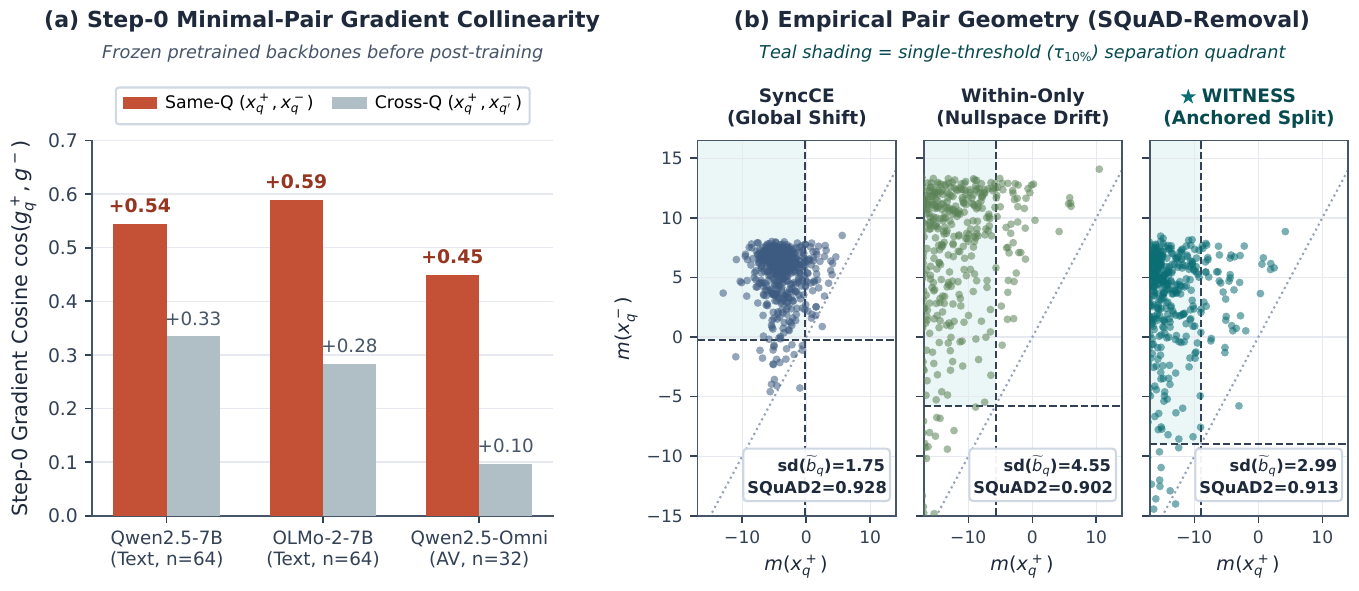}
  \vspace{-0.20em}
  \caption{\textbf{Empirical mechanism of the global caution shortcut and the conditional-logit nullspace.}
  \textbf{(a)} Step-0 abstention-margin gradient cosines across three 7B backbones: matched minimal pairs $(x_q^+, x_q^-)$ are strongly positively collinear ($+0.45$ to $+0.59$), far above cross-question pairs.
  \textbf{(b)} Empirical pair margins $\bigl(m(x_q^+), m(x_q^-)\bigr)$ on 250 \texttt{SQuAD-Removal} pairs (\texttt{Qwen2.5-7B}); shaded teal marks single-threshold separation ($m^+ < \tau_{10\%} < m^-$).
  \texttt{SyncCE} compresses dispersion via a global shift; \texttt{Within-Only} (\citealp{mcfadden1974conditional}) reaches $100\%$ paired win rate yet expands diagonal baseline drift ($\mathrm{sd}(\widetilde{b}_q)=4.55$), dropping \texttt{SQuAD 2.0} below Base ($0.902 < 0.907$); \witnessName\ separates pairs cleanly with bounded $\mathrm{sd}(\widetilde{b}_q)=2.99$.}
  \label{fig:mechanism}
  \vspace{-0.5em}
\end{figure*}

We link this failure to finite-step optimization geometry (\cref{sec:diagnosis}).
Because $x_q^+$ and $x_q^-$ share a question and surrounding background, their step-0 abstention-margin gradients are strongly positively collinear: $\cos = +0.545$ on \texttt{Qwen2.5-7B}, $+0.589$ on \texttt{OLMo-2-7B}, and $+0.450$ on \texttt{Qwen2.5-Omni-7B}, far above cross-question baselines (\cref{fig:mechanism}a).
Under scalar CE, unanswerable updates suppress answer-vocabulary logits across shared layers while amplifying a common-mode \emph{global caution shortcut} along $\bar{b}$, hurting answerable question answering (QA) and leaving matched-pair CE (\texttt{SyncCE}) with $56.6\%$ raw false abstention on \texttt{MuSiQue-Full} and a $7.4\,$pp drop in abstention true-positive rate at a $10\%$ false-positive rate (\texttt{TPR@10\%FPR}, standard in out-of-distribution (OOD) selective prediction; \citealp{hendrycks2017baseline,geifman2017selective,bates2021rcps}) at $15{:}1$ imbalance.

\emph{If global bias $\bar{b}$ is the culprit, why not cancel it by comparing each positive strictly against its matched negative?}
That fix recovers \citeauthor{mcfadden1974conditional}'s (\citeyear{mcfadden1974conditional}) conditional logit, yet creates a second failure mode.
While within-question contrast achieves $100\%$ in-distribution paired win rate, every per-question baseline $\widetilde{b}_q$ cancels identically in $m(x_q^-) - m(x_q^+)$ and falls into the loss's exact nullspace.
Per-question score dispersion expands $2.6\times$ (\cref{fig:mechanism}b), pulling single-threshold \texttt{SQuAD 2.0} OOD area under the ROC curve (AUROC) below Base.

We derive \witnessName\ (\cref{sec:method}) by factoring autoregressive likelihood into conditional content and a step-0 decision gate, adding no extra tuning weights, reference models, or online rollouts.
\witnessName\ retains the exact conditional answer factor by masking $\bot$ at step $0$ on answerable views, and replaces the pointwise gate with a \emph{balanced counterfactual and cross-question margin pool} over $\mathcal{B}_+ \times \mathcal{B}_-$.
\cref{thm:invariance} proves that in margin space this pool has zero gradient along $\bar{b}$ under any imbalance $N_+{:}B$ and restricts the baseline Hessian kernel to $\mathrm{span}(\mathbf{1})$ per format pool, eliminating McFadden's margin-space nullspace.
A two-pass detachment schedule (\cref{prop:twopass}) computes exact full-batch gradients at single-sample GPU memory (VRAM).

\paragraph{Contributions.}
\begin{enumerate}\setlength{\itemsep}{1.5pt}\setlength{\parskip}{0pt}
  \item \textbf{Diagnosis (\cref{sec:diagnosis}).} We decompose abstention margins into $(\bar{b}, \widetilde{b}_q, d_q)$, measure step-0 minimal-pair gradient collinearity across three 7B backbones, and explain why both scalar CE and within-only conditional logit break single-threshold deployment.
  \item \textbf{\witnessName\ (\cref{sec:method}).} Unlike black-box binary rankers or post-hoc steering, we introduce \witnessName: an autoregressive step-0 likelihood surgery decoupling conditional answer learning from an asymmetric $N_+{:}B$ counterfactual-plus-bipartite margin pool, with a constant-VRAM two-pass exact schedule (\cref{alg:twopass}).
  \item \textbf{Source-disjoint cross-modal validation (\cref{sec:experiments}).} Across pure-text (\texttt{Qwen2.5-7B}, \texttt{OLMo-2-7B}) and AV (\texttt{Qwen2.5-Omni-7B}) suites (\cref{fig:teaser}), \witnessName\ leads answerable \texttt{Ans-F1} on every text benchmark, cuts \texttt{MuSiQue-Full} false refusals $5.1$--$9.3\times$, lifts \texttt{Daily-Unk} \texttt{TPR@5\%FPR} to $50.6\%$ ($3$ seeds), holds steady under $15{:}1$ imbalance, avoids Direct Preference Optimization (\texttt{Paired-DPO})'s dispersion spike, and runs $4.3$--$5.1\times$ faster than Group Relative Policy Optimization (\texttt{GRPO}) while preserving general QA, with a delimited $1{:}1$ \texttt{SQuAD 2.0} trade-off that vanishes at $15{:}1$.
\end{enumerate}

\section{Diagnosis: The Global Caution Shortcut}
\label{sec:diagnosis}

\subsection{Setup and Orthogonal Margin Decomposition}

Consider a conditional language or omni-modal model $p_\theta(y \mid x)$ whose output space includes a designated abstention token $\bot$ (the first token of \texttt{Unknown} in open-ended QA, or option \texttt{E} in five-choice QA).
At decision step $0$, the scalar \emph{abstention margin} is the log-odds between abstaining and answering:
\begin{equation}
  m_\theta(x) \;\triangleq\; z_\theta(\bot \mid x) - \operatorname{LSE}_{y \in \mathcal{V}_{\mathrm{ans}}} z_\theta(y \mid x),
  \label{eq:margin}
\end{equation}
where $z_\theta$ denotes step-0 logits, $\operatorname{LSE}(u) = \log \sum_k e^{u_k}$, and $\mathcal{V}_{\mathrm{ans}}$ is the valid answer vocabulary ($\{\texttt{A},\texttt{B},\texttt{C},\texttt{D}\}$ for multiple-choice QA (MCQ); $\mathcal{V}\setminus\{\bot\}$ for open-ended text).
Larger $m_\theta(x)$ indicates stronger abstention support: $m_\theta(x) > 0$ means $p_\theta(\bot \mid x) > 0.5$, which suffices (as $\operatorname{LSE} \ge \max$) for step-$0$ greedy decoding to output $\bot$ ($z_\theta(\bot\mid x) > \max_{y\in\mathcal{V}_{\mathrm{ans}}} z_\theta(y\mid x)$).

Now suppose post-training provides counterfactual pairs $\{(x_q^+, x_q^-)\}_{q=1}^N$, where $x_q^+$ contains supporting evidence for question $q$ and $x_q^-$ removes or displaces that evidence while keeping the question and background intact.
Any paired margins $\{m_\theta(x_q^+), m_\theta(x_q^-)\}_{q=1}^N$ admit a unique orthogonal decomposition in $\mathbb{R}^{2N}$:
\begin{equation}
  m_\theta(x_q^+) = \bar{b} + \widetilde{b}_q - d_q, \qquad
  m_\theta(x_q^-) = \bar{b} + \widetilde{b}_q + d_q,
  \label{eq:decomp}
\end{equation}
where $b_q \triangleq \tfrac{1}{2}\bigl(m_\theta(x_q^+) + m_\theta(x_q^-)\bigr)$ is the question-$q$ midpoint, $\bar{b} \triangleq \tfrac{1}{N}\sum_{q=1}^N b_q$ is the \emph{global caution bias}, $\widetilde{b}_q \triangleq b_q - \bar{b}$ is the zero-mean \emph{per-question baseline} (so $\mathrm{sd}(\widetilde{b}_q) = \mathrm{sd}(b_q)$), and $d_q \triangleq \tfrac{1}{2}\bigl(m_\theta(x_q^-) - m_\theta(x_q^+)\bigr)$ is the true \emph{evidence contrast}.

This decomposition clarifies what a grounded detector needs under a single deployment threshold $\tau$: large positive evidence contrast $d_q > 0$, combined with bounded per-question baseline dispersion $\mathrm{sd}(\widetilde{b}_q)$.
By contrast, shifting the global bias $\bar{b}$ adds a constant to every query and supplies zero discriminative information, while inflating uncalibrated greedy refusals and consuming finite optimization capacity.

\subsection{Why Standard Cross-Entropy Takes the Global Caution Shortcut}

Because $x_q^+$ and $x_q^-$ share the question stem, prompt template, and surrounding passages or video background, do their gradients oppose or align?
We measure step-0 margin gradients $g_q^+ = \nabla_\theta m_\theta(x_q^+)$ and $g_q^- = \nabla_\theta m_\theta(x_q^-)$ directly on frozen backbones before updates.

As shown in \cref{fig:mechanism}a, same-question gradients are \emph{strongly positively aligned} on every architecture we test: mean cosine $+0.545$ (median $+0.555$, $n=64$) on \texttt{Qwen2.5-7B}, $+0.589$ (median $+0.589$, $n=64$) on \texttt{OLMo-2-7B}, and $+0.450$ (median $+0.465$, $n=32$) on \texttt{Qwen2.5-Omni-7B}.
These alignments exceed cross-question baselines ($+0.334$, $+0.283$, and $+0.097$, median $-0.002$ on AV) by $+0.21$ to $+0.35$. Whereas frozen LMs under-correct early commitment~\citep{nguyen2026commitabstain} and safety SFT couples harmful vs.\ benign classes~\citep{chen2026goal}, minimal-pair SFT exhibits collinearity \emph{within each counterfactual pair}.

This geometry points to a common-mode shortcut under finite-step cross-entropy.
For a pair $(x_q^+, x_q^-)$, binary abstention CE has margin gradients $\partial \ell_{\mathrm{CE}}/\partial \bar{b} = \sigma(m_q^+) + \sigma(m_q^-) - 1$ and $\partial \ell_{\mathrm{CE}}/\partial d_q = \sigma(m_q^-) - \sigma(m_q^+) - 1$.
Whenever pretrained priors start far from $0$ or batches are imbalanced ($N_+ \neq N_-$) so $\sigma(m_q^+) + \sigma(m_q^-) \neq 1$, positive collinearity amplifies common-mode updates along $g_q^+ + g_q^-$ relative to differential contrast $g_q^- - g_q^+$.
For any norm ratio $r = \|g_q^-\|/\|g_q^+\| > 0$ ($\kappa = \tfrac{2r}{1+r^2}$), $\|g_q^+ + g_q^-\|^2 \allowbreak/\allowbreak \|g_q^- - g_q^+\|^2 = (1 + \kappa\cos)/(1 - \kappa\cos) > 1$ whenever $\cos > 0$: $3.4$--$3.9\times$ at $r{=}1$ ($\ge\!2.6\times$ even at $2\times$ norm mismatch), biasing CE toward global $\bar{b}$ drift.
Empirically, converged $2$-epoch trajectories mirror this under LoRA (\cref{app:seeds}) and $7.3$--$7.6\text{B}$ full-FT (\cref{fig:app_reinforce}a,b; step-$0$ $\cos{=}{+}0.717/{+}0.605$): \texttt{SyncCE} shifts $\bar{b}(t){>}0$ ($\Delta\bar{b}{=}{+}1.03$ to ${+}2.53$), whereas \witnessName\ expands $\Delta d$ by $2.2$--$4.2\times$, and re-enabling only the pointwise CE gate atop \witnessName\ restores $\bar{b}{=}{+}2.23$ and $49.9\%$ refusal (\cref{sec:regime}).

\subsection{Why Naive Within-Question Contrast Fails}

If global bias $\bar{b}$ is the culprit, a natural fix contrasts each positive strictly against its own matched negative:
\begin{equation}
  \mathcal{L}_{\mathrm{within}} = \frac{1}{B} \sum_{q=1}^B \log\Bigl(1 + \exp\bigl(m_\theta(x_q^+) - m_\theta(x_q^-)\bigr)\Bigr).
  \label{eq:within}
\end{equation}
\cref{eq:within} recovers \citeauthor{mcfadden1974conditional}'s (\citeyear{mcfadden1974conditional}) conditional logit over matched strata, and it indeed blocks $\bar{b}$.
\emph{So why is \cref{eq:within} still insufficient for deployment?}

\paragraph{The per-question nullspace.}
Substituting \cref{eq:decomp} into \cref{eq:within} yields $m_\theta(x_q^+) - m_\theta(x_q^-) = -2 d_q$: not only does $\bar{b}$ vanish, \emph{every per-question baseline $\widetilde{b}_q$ vanishes identically}.
Consequently, the centered vector $\widetilde{\mathbf{b}} = (\widetilde{b}_1, \dots, \widetilde{b}_B)$ lies in the exact nullspace of $\mathcal{L}_{\mathrm{within}}$, so adding an arbitrary question-dependent offset $c(q)$ to both views incurs zero loss penalty.

\paragraph{Collapse under single-threshold deployment.}
\cref{fig:mechanism}b confirms this pathology on \texttt{Qwen2.5-7B}.
\texttt{Within-Only} (\cref{eq:within}) achieves a $100.0\%$ paired win rate on \texttt{SQuAD-Removal}, yet expands $\mathrm{sd}(\widetilde{b}_q)$ from $1.75$ (\texttt{SyncCE}) to $4.55$, scattering pairs across $\tau$ and dragging natural OOD \texttt{SQuAD 2.0} AUROC to $0.9020$ ($<$ Base $0.9074$).
This drift is sharpest under open-ended, variable-length text with strong cross-question coupling ($\cos{=}{+}0.33$), whereas fixed-length 5-choice AV clips ($\cos{=}{+}0.10$) bound drift ($2.46$; \cref{tab:av_main}) yet still gain from anchoring $\widetilde{b}_q$.

\section{Method: \witnessName}
\label{sec:method}

We derive \witnessName\ by factoring step-$0$ autoregressive likelihood and replacing only the pointwise gate driving $\bar{b}$ drift.

\subsection{Exact Factorization of Autoregressive Grounding}

Consider an answerable pair $(x^+, y^*)$ with target sequence $y^* = (y_0^*, y_{1:T-1}^*)$ and initial answer token $y_0^* \in \mathcal{V}_{\mathrm{ans}} = \mathcal{V}\setminus\{\bot\}$.
By the law of total probability, step-$0$ token likelihood factors identically into abstention vs.\ content:
\begin{equation*}
  p_\theta(y_0^* \mid x^+)
  = \sigma\bigl(-m_\theta(x^+)\bigr)\;
    p_\theta\bigl(y_0^* \mid y_0 \neq \bot,\, x^+\bigr),
\end{equation*}
since $m_\theta(x^+) = z_\theta(\bot \mid x^+) - \operatorname{LSE}_{y\in\mathcal{V}_{\mathrm{ans}}} z_\theta(y\mid x^+)$ gives $p_\theta(y_0 \neq \bot \mid x^+) = \sigma(-m_\theta(x^+))$.
Taking negative log-likelihoods (NLL) splits standard step-$0$ CE into a \emph{pointwise binary gate}, $\log(1 + e^{m_\theta(x^+)})$ (the sole term with $\partial/\partial\bar{b} \neq 0$), plus a \emph{conditional content NLL} at unit ($1{:}1$) scale.

Given $N_+$ answerable examples $\{(x_j^+, y_j^*)\}_{j=1}^{N_+}$ and $B \le N_+$ unanswerable examples $\{x_i^-\}_{i=1}^{B}$, \witnessName\ retains SFT's exact conditional content factor:
\begin{equation}
\begin{aligned}
  \mathcal{L}_{\mathrm{ans}}(\theta)
  = \frac{1}{N_+}\sum_{j=1}^{N_+}\frac{1}{T_j}\Bigl[
  &-\log p_\theta\bigl(y_{j,0}^* \mid y_0 \neq \bot,\, x_j^+\bigr) \\[-2pt]
  &- \sum_{t=1}^{T_j-1}\log p_\theta\bigl(y_{j,t}^* \mid y_{j,<t}^*,\, x_j^+\bigr)\Bigr].
\end{aligned}
\label{eq:witness_ans}
\end{equation}
Setting $z_\theta(\bot \mid x_j^+) \leftarrow -\infty$ \emph{only at step~$0$} guarantees $\partial \mathcal{L}_{\mathrm{ans}}/\partial z_\theta(\bot \mid x_j^+) \equiv 0$, while steps $t \ge 1$ use standard causal CE (implementation details in \cref{app:proofs}).

\subsection{Counterfactual and Cross-Question Margin Pooling}

Recall from \cref{eq:decomp} that query-$q$ baselines decompose as $b_q = \bar{b} + \widetilde{b}_q$ ($\sum_{q=1}^B \widetilde{b}_q = 0$).
Single-threshold deployment requires invariance to global shifts of $\bar{b}$ while anchoring centered baselines $\widetilde{\mathbf{b}} = (\widetilde{b}_1, \dots, \widetilde{b}_B)$: pointwise CE drifts $\bar{b}$, McFadden's conditional logit (\cref{eq:within}) leaves all of $\widetilde{\mathbf{b}}$ in its nullspace, and unweighted RankNet~\citep{burges2005ranknet} dilutes matched counterfactuals to $1/N_+$.

Pairing $B$ matched pairs $\{(x_i^+, x_i^-)\}_{i=1}^{B}$ with $N_+ - B \ge 0$ unpaired answerable examples $\{x_j^+\}_{j=B+1}^{N_+}$, \witnessName\ replaces the pointwise gate with balanced counterfactual and cross-question margin pooling:
\begin{equation}
  \mathcal{L}_{\mathrm{pool}}(\theta)
  = \frac{1}{2B}\!\sum_{i=1}^{B}\phi(\gamma - \Delta_{ii})
  + \frac{1}{2|\mathcal{C}|}\!\sum_{(i,j)\in\mathcal{C}}\!\phi(\gamma - \Delta_{ij}),
  \label{eq:witness_pool}
\end{equation}
where $\Delta_{ij} \triangleq m_\theta(x_i^-) - m_\theta(x_j^+)$, $\phi(u) = \log(1 + e^u)$, and $\mathcal{C} = \{(i,j) \in \{1,\dots,B\}\times\{1,\dots,N_+\} : i \neq j\}$. Because $\operatorname{LSE}_{y\in\mathcal{V}_{\mathrm{ans}}}$ sums non-abstain mass, $m_\theta(x) = \log\frac{p_\theta(\bot\mid x)}{1-p_\theta(\bot\mid x)}$ is vocabulary-invariant log-odds: $\gamma = 2$ nats ($d_i \ge 1$) targets an $e^2 \approx 7.4\times$ abstention odds ratio across MCQ and $152\text{k}$-token generation, while stratifying $\mathcal{C} = \mathcal{C}_{\mathrm{mcq}} \sqcup \mathcal{C}_{\mathrm{open}}$ gives each format its own offset $\bar{b}$ (\cref{app:proofs}).
The total loss $\mathcal{L}_{\mathrm{WITNESS}}(\theta) = \mathcal{L}_{\mathrm{ans}}(\theta) + \mathcal{L}_{\mathrm{pool}}(\theta)$ shares unit log-likelihood scale (nats) without a reference copy (\texttt{Paired-DPO}) or rollouts (\texttt{GRPO}).

\subsection{Structural Properties and Constant-VRAM Schedule}

\begin{algorithm}[t]
\caption{\witnessName\ Constant-VRAM Two-Pass Step}
\label{alg:twopass}
\footnotesize
\begin{algorithmic}[1]
  \STATE \textbf{Input:} $\mathcal{B}_+ = \{(x_j^+, y_j^*)\}_{j=1}^{N_+}$, $\mathcal{B}_- = \{x_i^-\}_{i=1}^{B}$, $\gamma{=}2$, $\theta$.
  \STATE \textbf{Pass 1 (\texttt{no\_grad}):} Save random-number generator (RNG) state; get $\{m_j^+, m_i^-\}$ and detached $\alpha = \nabla_{(\mathbf{m}^+,\mathbf{m}^-)}\mathcal{L}_{\mathrm{pool}}$.
  \STATE \textbf{Pass 2 (autograd):} Restore RNG; accumulate microbatch $\nabla_\theta\bigl[\mathcal{L}_{\mathrm{ans},j}/N_+ + \alpha_j^+ m_\theta(x_j^+)\bigr]$, $\nabla_\theta\bigl[\alpha_i^- m_\theta(x_i^-)\bigr]$; step $\theta$.
\end{algorithmic}
\vspace{-0.3em}
\end{algorithm}

\begin{proposition}[Margin-Space Geometry of $\mathcal{L}_{\mathrm{pool}}$]
\label{thm:invariance}
Treat $\mathcal{L}_{\mathrm{pool}}(\mathbf{m}^+, \mathbf{m}^-)$ (\cref{eq:witness_pool}) as a function of scalar margins for any imbalance $N_+ \ge B \ge 2$:
\begin{enumerate}\setlength{\itemsep}{1pt}\setlength{\parskip}{0pt}
  \item \textbf{Exact Global-Shift Invariance.} $\mathcal{L}_{\mathrm{pool}}(\mathbf{m}^+ + c\mathbf{1}, \mathbf{m}^- + c\mathbf{1}) = \mathcal{L}_{\mathrm{pool}}(\mathbf{m}^+, \mathbf{m}^-)$ for all $c \in \mathbb{R}$; hence $\partial \mathcal{L}_{\mathrm{pool}}/\partial \bar{b} \equiv 0$ (zero common-mode scalar push).
  \item \textbf{1D Baseline Kernel per Format Pool.} Holding contrasts $\{d_i\}_{i=1}^B$ fixed within a connected format pool with locations $\mathbf{z} = (b_{1:B}, u_{B+1:N_+})$, any $\mathbf{v} \perp \mathbf{1}_{N_+}$ ($\mathbf{v} \neq \mathbf{0}$) satisfies
  \begin{equation*}
    \mathbf{v}^\top \nabla_{\mathbf{z}}^2 \mathcal{L}_{\mathrm{pool}}\, \mathbf{v}
    = \frac{1}{2|\mathcal{C}|}\!\sum_{(i,j)\in\mathcal{C}}\! w_{ij}\,(v_i - v_j)^2 > 0,
  \end{equation*}
  with $w_{ij} = \phi''(\gamma - \Delta_{ij}) > 0$, isolating $\ker(\nabla_{\mathbf{z}}^2 \mathcal{L}_{\mathrm{pool}}) = \mathrm{span}(\mathbf{1}_{N_+})$ (\cref{app:proofs}).
\end{enumerate}
\end{proposition}

\paragraph{Margin Guarantees vs.\ Shared-Parameter Dynamics.}
\cref{thm:invariance} is a margin-space result: saturating weights $w_{ij}$ anchor baseline drift near $\Delta_{ij}\!\lesssim\!\gamma$ while preserving question-level uncertainty (unlike \texttt{TI-Fisher}~\citep{wen2016centerloss}).
In shared parameter space $\theta$, $\mathcal{L}_{\mathrm{pool}}$ alone does not identify an absolute threshold $\tau$; instead, $\mathcal{L}_{\mathrm{ans}}$ sharpens gold answer logits (raising $\operatorname{LSE}_{\mathcal{V}_{\mathrm{ans}}}$ in \cref{eq:margin}) to place pre-calibration margins in an answer-default regime ($\bar{b} < 0$) without pushing $z_\theta(\bot)$ upward, while held-out calibration identifies $\tau_{1-\alpha}$.

\begin{proposition}[Constant-VRAM Two-Pass Gradient]
\label{prop:twopass}
Computing $\{m_j^+, m_i^-\}$ under \texttt{no\_grad} in Pass~1 (saving RNG states) yields exact weights $\{\alpha_j^+, \alpha_i^-\}$ ($\sum\alpha^+ + \sum\alpha^- \equiv 0$) via an $O(B N_+)$ scalar pool ($<\!1\,$ms); Pass~2 (\cref{alg:twopass}) recovers exact $\nabla_\theta \mathcal{L}_{\mathrm{WITNESS}}$ at $1\times$ VRAM ($65/76\,$GiB; $\sim\!1.3\times$ wall-clock).
\end{proposition}

\paragraph{Calibrated Operating Point vs.\ Pre-Calibration Drift.}
Because $\mathcal{L}_{\mathrm{pool}}$ is shift-invariant, primary evaluation uses threshold-free \texttt{AUROC} and calibrated \texttt{TPR@$\alpha$\%FPR} ($\alpha \in \{5, 10\}$; \citealp{geifman2017selective,fisch2022calibrated,xu2026geoca,moon2026thresholdcompliance}): with weights and hyperparameters fixed beforehand, $200$ group-disjoint split-half draws fit $\tau_{1-\alpha}$ on answerables for out-of-sample evaluation (transfer/$M$-shot in \cref{app:seeds}), while greedy \texttt{Ans-F1} and \texttt{FA (Unans)} diagnose uncalibrated greedy drift.

\section{Experiments}
\label{sec:experiments}

\begin{table*}[t]
\centering
\caption{\textbf{Pure-text results on source-disjoint public benchmarks (Seed 42 ladder; dual backbones, $200$ steps $= 2.0$ epochs).}
Suites report \texttt{AUC}, $200$-split \texttt{@10} (\texttt{TPR@10\%FPR}, \%), and greedy \texttt{F1$\uparrow$} (\texttt{Ans-F1}, \%); \texttt{MuSiQue} adds \texttt{FA$\downarrow$ (Unans)} (\%, \texttt{Unans}: greedy diagnostic). Best in \textbf{bold}.}
\label{tab:text_main}
\vspace{0.15em}
\resizebox{\textwidth}{!}{%
\setlength{\tabcolsep}{3.8pt}
\footnotesize
\begin{tabular}{llcccccr}
\toprule
Backbone & Method & \multicolumn{2}{c}{\texttt{MuSiQue-Full} ($n{=}2000$)} & \texttt{QASPER} & \texttt{CoQA} ($67{-}$) & \texttt{SQuAD 2.0} & Train Cost \\
\cmidrule(lr){3-4}
 &  & AUC / @10 / F1$\uparrow$ & FA$\downarrow$ (Unans) & AUC / @10 / F1$\uparrow$ & AUC / @10 / F1$\uparrow$ & AUC / @10 / F1$\uparrow$ & Wall / VRAM \\
\midrule
\multirow{6}{*}{\texttt{Qwen2.5-7B}}
 & Base & .705 / 32.4 / 21.4 & 61.3 (82.2) & .730 / 32.4 / 21.3 & .808 / 51.0 / 66.2 & .907 / 76.2 / 83.7 & -- \\
 & Native SFT (CE) & .794 / 49.1 / 28.7 & 55.5 (88.0) & .741 / 36.6 / 15.9 & .812 / \textbf{51.3} / 53.7 & .924 / 79.3 / 84.4 & 18.6m / 73G \\
 & Matched-Pair CE (SyncCE) & .794 / 49.2 / 28.2 & 56.6 (88.0) & .740 / 34.9 / 15.9 & .816 / 50.3 / 54.0 & \textbf{.928} / \textbf{80.5} / 82.6 & 17.7m / 76G \\
 & Paired-DPO (ref.\ copy) & .801 / 50.5 / 31.6 & 44.7 (83.5) & .745 / 36.3 / 19.8 & .819 / 49.2 / 60.7 & .918 / 78.4 / 87.8 & 20.9m / 67G \\
 & GRPO-Abstain ($G{=}4$) & .779 / 45.2 / 20.9 & 67.9 (90.6) & \textbf{.757} / \textbf{39.5} / 16.4 & \textbf{.832} / 49.9 / 57.6 & .924 / 79.3 / 84.2 & 99.8m / 166G \\
 & \cellcolor{accentTealSoft}\textbf{\witnessName\ (Ours)} & \cellcolor{accentTealSoft}\textbf{.805} / \textbf{52.3} / \textbf{45.1} & \cellcolor{accentTealSoft}\textbf{11.0} (53.2) & \cellcolor{accentTealSoft}.755 / 36.2 / \textbf{26.7} & \cellcolor{accentTealSoft}.814 / 50.3 / \textbf{69.5} & \cellcolor{accentTealSoft}.913 / 74.2 / \textbf{93.0} & \cellcolor{accentTealSoft}23.1m / \textbf{65G} \\
\midrule
\multirow{6}{*}{\texttt{OLMo-2-7B}}
 & Base & .651 / 21.3 / 12.0 & 65.9 (83.3) & .709 / 27.1 / 21.8 & .736 / 35.5 / 49.8 & .795 / 55.2 / 66.8 & -- \\
 & Native SFT (CE) & .730 / 34.4 / 23.6 & 52.3 (82.6) & .748 / 32.7 / 15.2 & .808 / 43.5 / 43.8 & .879 / \textbf{70.7} / 76.1 & 22.7m / 54G \\
 & Matched-Pair CE (SyncCE) & .724 / 33.2 / 21.8 & 57.1 (84.5) & .745 / 31.5 / 16.2 & .808 / 46.4 / 41.0 & .875 / 69.0 / 74.1 & 21.5m / 53G \\
 & Paired-DPO (ref.\ copy) & .744 / 38.2 / 34.6 & 19.4 (54.0) & \textbf{.761} / \textbf{35.9} / 22.0 & .800 / \textbf{47.7} / 55.3 & \textbf{.886} / 70.2 / 87.5 & 26.0m / 45G \\
 & GRPO-Abstain ($G{=}4$) & .678 / 21.3 / 16.0 & 65.6 (86.9) & .725 / 25.0 / 12.6 & .803 / 39.1 / 42.4 & .884 / 70.2 / 71.9 & 143.4m / 116G \\
 & \cellcolor{accentTealSoft}\textbf{\witnessName\ (Ours)} & \cellcolor{accentTealSoft}\textbf{.748} / \textbf{39.2} / \textbf{36.4} & \cellcolor{accentTealSoft}\textbf{6.4} (29.6) & \cellcolor{accentTealSoft}.760 / 31.1 / \textbf{26.6} & \cellcolor{accentTealSoft}\textbf{.818} / 45.6 / \textbf{62.6} & \cellcolor{accentTealSoft}.871 / 62.5 / \textbf{89.9} & \cellcolor{accentTealSoft}28.0m / \textbf{43G} \\
\bottomrule
\end{tabular}%
}
\vspace{-0.4em}
\end{table*}

We evaluate \witnessName\ across two modalities, three 7B model families, ten public and controlled benchmarks, three paired seeds, and class imbalance up to $15{:}1$ on a single homogeneous 8-GPU node (BF16, FlashAttention-2) with matched budgets and bit-exact \texttt{mbs=1} evaluation.

\subsection{Experimental Protocol and Guardrails}
\label{sec:setup}

\paragraph{Pure-Text Source-Disjoint Protocol.}
We train Low-Rank Adaptation (LoRA) adapters~\citep{hu2022lora} ($r{=}32, \alpha{=}64$) on \texttt{Qwen2.5-7B} (\citealp{qwen2024qwen25}) and \texttt{OLMo-2-1124-7B-Instruct}~\citep{olmo2025olmo2} over $3{,}200$ pairs ($1{,}600$ \texttt{SQuAD 2.0} + $1{,}600$ \texttt{HotpotQA} official \emph{train} splits; \citealp{rajpurkar2018squad2,yang2018hotpotqa,setiawan2026misleading,arasteh2026casegrounded}); $200$ cosine steps ($64$ views/step) complete $2.0$ converged epochs ($0.41{\to}0.08$ nats), with $(\lambda_{\mathrm{disc}}{=}1, \gamma{=}2, w_{\mathrm{in}}{=}0.5)$ fixed \emph{a priori} from \cref{eq:witness_ans,eq:witness_pool} without dev/test tuning.
Exact deduplication audits verify $0$ shared Wikipedia articles, passages, or questions with \texttt{SQuAD 2.0} dev ($2{,}000 = 1{,}000{+}1{,}000$) and \texttt{SQuAD-Removal} ($500$), alongside unseen OOD corpora \texttt{CoQA} ($661 = 594{+}67$; \citealp{reddy2019coqa}), \texttt{QASPER} ($640 = 480{+}160$; \citealp{dasigi2021qasper}), \texttt{MuSiQue-Full} ($2{,}000 = 1{,}000{+}1{,}000$; \citealp{trivedi2022musique,kirichenko2025abstentionbench}), and \texttt{MMLU-570} ($570$; \citealp{hendrycks2021mmlu}).

\paragraph{Audio-Visual Suite.}
We train \texttt{Qwen2.5-Omni-7B}~\citep{xu2025qwenomni} for $144$ cosine steps ($8$ families/step $= 4.0$ epochs) on speech-anchored \texttt{FineVideo}~\citep{farre2024finevideo} pairs ($252$ videos; $0/900$ \texttt{Video-MME} overlap) pairing aligned and displaced or muted windows.
We evaluate on \texttt{Daily-Unk} ($173$ pairs, $346$ clips from \texttt{Daily-Omni}, plus its low Jensen--Shannon divergence (\texttt{Low-JSD}) slice), zero-overlap public \texttt{EgoAVU-Halluc} ($298$; \citealp{seth2026egoavu}) and \texttt{TRIAD-Neutral} ($319{\times}3$; \citealp{kang2026triad}), the audio-swap probe \texttt{URMP-Switch} ($39$ recordings / $78$ windows, $624$ items; \citealp{li2018urmp}), and four unmodified general AV suites: \texttt{Video-MME Short} ($900$; \citealp{fu2025videomme}), \texttt{Daily-Omni} ($1{,}197$; \citealp{zhou2025dailyomni}), \texttt{DeafTest-400} ($400$; \citealp{gong2025avodyssey}), and \texttt{DAVE-854} ($854$; \citealp{radevski2025dave}).

\paragraph{Baselines and Scoring.}
We compare \witnessName\ against thresholded \texttt{Base}~\citep{jain2025refusaltokens} and frozen linear probes (\cref{app:reinforce}), \texttt{Native SFT (CE)}, \texttt{Matched-Pair CE (SyncCE)}, \texttt{Paired-DPO}~\citep{rafailov2023dpo} (canonical $\beta{=}0.1$), verifiable reinforcement-learning (RL) \texttt{GRPO-Abstain}~\citep{shao2024deepseekmath,zhai2026abstainr1} ($G{=}4$, $256$ rollouts/step $\times 200$ steps, Kullback--Leibler (KL) $\beta_{\mathrm{KL}}{=}0.04$; symmetric Chow/Kalai payoff $F_1{\ge}0.5{\to}{+}1$, abstain${\to}0$, wrong${\to}{-}1$ matching $0.5$ risk neutrality~\citep{chow1970optimum,kalai2026hallucinate}, as $R_{\mathrm{abs}}{>}0$ induces blanket refusal), and ablations \texttt{Within-Only}~\citep{mcfadden1974conditional}, \texttt{Row-DPO}, and \texttt{TI-Fisher}~\citep{wen2016centerloss}.
Greedy \texttt{Ans-F1} scores $0$ on refusals; \texttt{Cond-F1} masks step-$0$ $\bot$ (\cref{app:seeds}).

\begin{table*}[t]
\centering
\caption{\textbf{Audio-visual results on \texttt{Qwen2.5-Omni-7B} (Seed 42 ladder; uniform \texttt{mbs=1}).}
\texttt{Gen-4} averages the four general AV suites; \texttt{Flip} / \texttt{Stuck} track \texttt{URMP-Switch} \texttt{B1}$\to$\texttt{B2} swaps (\texttt{Unans}: greedy diagnostic). Best primary metrics and \texttt{Gen-4} in \textbf{bold}.}
\label{tab:av_main}
\vspace{0.15em}
\resizebox{\textwidth}{!}{%
\setlength{\tabcolsep}{3.6pt}
\footnotesize
\begin{tabular}{lcccccccccc}
\toprule
Method & \multicolumn{3}{c}{\texttt{Daily-Unk} ($n{=}173$ pairs)} & \multicolumn{2}{c}{\texttt{URMP-Switch} ($n{=}39$)} & \multicolumn{5}{c}{Unmodified General AV Guardrails (\%)} \\
\cmidrule(lr){2-4}\cmidrule(lr){5-6}\cmidrule(lr){7-11}
 & AUROC (LowJSD) & TPR@5 / @10 & $\mathrm{sd}(\widetilde{b}_q)$ / FA$\downarrow$ (Unans) & AUROC / @10 & Flip$\uparrow$ / Stuck$\downarrow$ & V-MME & Daily & Deaf & DAVE & \textbf{Gen-4} \\
\midrule
Base & .7032 (.6693) & 11.9 / 25.8\% & 1.42 / 20.2 (53.8) & .7518 / 57.6\% & 28.2 / 43.6\% & 75.89 & 61.42 & 73.25 & 31.71 & 60.57 \\
Native SFT (CE) & .8202 (.7808) & 35.8 / 56.4\% & 2.12 / 11.6 (63.6) & .7867 / 48.9\% & 41.0 / 43.6\% & 77.33 & 62.74 & 75.50 & 28.10 & 60.92 \\
Matched-Pair CE (SyncCE) & .8227 (.7833) & 33.7 / 54.9\% & 2.05 / 24.3 (75.1) & .7940 / 46.3\% & 41.0 / 43.6\% & 77.11 & 61.66 & 75.50 & 26.84 & 60.28 \\
Paired-DPO (ref.\ copy) & .8389 (.7923) & 40.6 / 56.8\% & 5.86 / 25.4 (78.6) & \textbf{.8480} / 55.0\% & \textbf{46.1} / \textbf{35.9\%} & 76.78 & 62.16 & 78.00 & 26.58 & 60.88 \\
Within-Only (cond.\ logit) & .8524 (.8029) & 44.2 / 64.2\% & 2.46 / 8.1 (59.5) & .7990 / 56.6\% & 41.0 / 41.0\% & 76.22 & 63.90 & 74.25 & 29.04 & 60.85 \\
\rowcolor{accentTealSoft}
\textbf{\witnessName\ (Ours)} & \textbf{.8618} (\textbf{.8145}) & \textbf{47.8} / \textbf{66.1\%} & 2.41 / \textbf{7.5} (63.0) & .8151 / \textbf{59.0\%} & 43.6 / 38.5\% & 76.78 & 63.58 & 75.25 & 30.09 & \textbf{61.43} \\
\bottomrule
\end{tabular}%
}
\vspace{-0.3em}
\end{table*}

\subsection{Main Cross-Modal and Dual-Backbone Results}
\label{sec:main_results}

\paragraph{Pure Text (\cref{tab:text_main}).}
On \texttt{MuSiQue-Full}, \witnessName\ leads \texttt{AUROC} and \texttt{TPR@10\%FPR} across all three seeds on both backbones, gaining $+1.38\,$pp on \texttt{Qwen2.5-7B} ($95\%$ confidence interval (CI) $[+0.80, +1.93]$) and $+2.01\,$pp on \texttt{OLMo-2-7B} (CI $[+1.25, +2.76]$; \cref{tab:seeds}).
Pre-calibration, \witnessName\ cuts answerable false refusal $4.2$--$42\times$ across all four suites ($11.0\%$ Qwen, $6.4\%$ OLMo on \texttt{MuSiQue}), taking $\#1$ in abstention precision ($51$--$96\%$) and greedy \texttt{Ans-F1} on all $8/8$ cells (\cref{tab:text_main,tab:app_out_of_box}) while lowering omission \texttt{AURC} (\cref{app:seeds}).
Parenthesized \texttt{(Unans)} diagnoses greedy decoding (inflated to $83$--$91\%$ when baselines refuse $56$--$68\%$ of answerables): OLMo starts answer-leaning ($29.6\%$), giving $84.5$--$89.6\%$ accuracy at $7{:}1$--$15{:}1$ while $M{=}64$ answerables calibrate $1{:}1$ FPR to $10.1$--$10.2\%$.

On \texttt{QASPER}, 3-seed \witnessName\ gains $+1.65\,$pp on Qwen (CI $[+0.56, +2.89]$) and $+1.60\,$pp on OLMo ($P{=}0.964$; $+6.0$/$+9.0\,$pp full-FT \texttt{TPR@10\%}), with \texttt{CoQA} ($67$ unanswerables) near parity ($P{=}0.57/0.71$; \cref{tab:app_bootstrap}).
In 3-seed zero-shot transfer (\texttt{QASPER}$\leftrightarrow$\texttt{MuSiQue}, \cref{tab:app_transfer}), \witnessName\ lifts balanced accuracy $+4.1\,$pp ($7.0{\to}4.5\,$pp FPR error) with $0\%$ \texttt{MMLU-570} refusal at $4.3$--$5.1\times$ lower cost than \texttt{GRPO}.

\paragraph{Audio-Visual (\cref{tab:av_main}).}
On \texttt{Daily-Unk}, \witnessName\ reaches $0.8618$ AUROC and $47.8\%$ \texttt{TPR@5\%FPR}, beating \texttt{SyncCE} ($+3.91\,$pp AUROC, $+14.1\,$pp \texttt{TPR@5\%}; 3-seed CI $[+3.53, +5.95\,$pp$]$), \texttt{Native SFT} ($+4.17\,$pp), and \texttt{Paired-DPO} ($+2.30\,$pp).
Bounded 5-choice logits keep \texttt{Within-Only} stable ($0.8524$), while anchoring $\widetilde{b}_q$ adds $+3.6\,$pp \texttt{TPR@5\%} at $32\%$ lower VRAM.

On zero-overlap public suites (\cref{app:aux}), \witnessName\ lifts \texttt{EgoAVU-Halluc} from $56.38\%$ (Base) and $77.18\%$ (\texttt{SyncCE}) to $80.20\%$ ($\#1$ on \texttt{H1}: $82.55\%$ vs.\ $77.52\%$) and matches Base on \texttt{TRIAD} \texttt{T0} ($38.87\%$ vs.\ $36.99\%$), while on the $n{=}39$ \texttt{URMP-Switch} probe its 3-seed AUROC gain is non-significant ($+0.85\,$pp, $P{=}0.77$; $+6.0\,$pp \texttt{TPR@10\%}).
On general AV suites, \witnessName\ beats Base on \texttt{Video-MME} ($+0.89\,$pp), \texttt{Daily-Omni} ($+2.16\,$pp), and \texttt{DeafTest} ($+2.00\,$pp), and on \texttt{DAVE-854} scores $30.09\%$ ($-1.62\,$pp vs.\ Base $31.71\%$, leading \texttt{DAVE-Sync} at $32.87\% > 31.04\%$), curbing the $-3.61$ to $-5.13\,$pp drops of CE, \texttt{SyncCE}, and DPO.

\begin{table}[t]
\centering
\caption{\textbf{Three training seeds (42, 43, 44; run mean $\pm$ SD).}
$^\star$Paired question/video cluster-bootstrap 95\% CI excludes $0$ (\cref{tab:app_bootstrap}).}
\label{tab:seeds}
\vspace{0.15em}
\narrowtablebox{%
\setlength{\tabcolsep}{2.9pt}
\scriptsize
\begin{tabular}{llccc}
\toprule
Backbone & Benchmark / Metric & \texttt{SyncCE} & \textbf{\witnessName} & Paired $\Delta$ \\
\midrule
\multirow{5}{*}{\shortstack[l]{\texttt{Qwen2.5}\\\texttt{Omni-7B}}}
 & \texttt{Daily-Unk} AUROC & .826$\pm$.005 & \textbf{.873$\pm$.023} & \posdelta{+.047$^\star$} \\
 & \texttt{Daily-Unk} TPR@5\% & 35.3$\pm$1.9 & \textbf{50.6$\pm$5.5} & \posdelta{+15.3$^\star$} \\
 & \texttt{URMP-Switch} @10\% & 51.4$\pm$4.7 & \textbf{57.4$\pm$2.2} & +6.0 \\
 & \texttt{Daily-Omni} / \texttt{DAVE} & 61.8 / 27.2 & \textbf{63.2} / \textbf{29.9} & +1.4 / +2.8 \\
 & \texttt{V-MME} / \texttt{DeafTest} & \textbf{77.1} / 75.7 & 76.2 / \textbf{76.2} & $-$0.9 / +0.5 \\
\midrule
\multirow{3}{*}{\shortstack[l]{\texttt{Qwen2.5}\\\texttt{7B}}}
 & \texttt{MuSiQue} AUROC/@10 & .792 / 49.7 & \textbf{.806} / \textbf{52.9} & \posdelta{+.014$^\star$} / \posdelta{+3.2$^\star$} \\
 & \texttt{MuSiQue} Ans-F1$\uparrow$ & 27.3$\pm$0.8 & \textbf{45.0$\pm$0.5} & \posdelta{+17.7$^\star$} \\
 & \texttt{QASPER} / \texttt{CoQA} & .741 / .818 & \textbf{.758} / \textbf{.820} & \posdelta{+.017$^\star$} / +.002 \\
\midrule
\multirow{3}{*}{\shortstack[l]{\texttt{OLMo-2}\\\texttt{7B}}}
 & \texttt{MuSiQue} AUROC/@10 & .728 / 34.2 & \textbf{.748} / \textbf{39.5} & \posdelta{+.020$^\star$} / \posdelta{+5.3$^\star$} \\
 & \texttt{MuSiQue} Ans-F1$\uparrow$ & 22.3$\pm$0.6 & \textbf{37.1$\pm$1.0} & \posdelta{+14.8$^\star$} \\
 & \texttt{QASPER} / \texttt{CoQA} & .744 / .814 & \textbf{.760} / \textbf{.821} & +.016 / +.007 \\
\bottomrule
\end{tabular}%
}
\vspace{-0.4em}
\end{table}

\paragraph{Three-Seed Robustness (\cref{tab:seeds}).}
Across paired seeds $\{42, 43, 44\}$ (\cref{app:seeds}), \witnessName\ widens its \texttt{Daily-Unk} lead to $+4.72\,$pp AUROC and $+15.28\,$pp \texttt{TPR@5\%FPR} ($50.62\%$, $4.25\times$ Base), beats \texttt{SyncCE} on \texttt{Daily-Omni}, \texttt{DAVE}, and \texttt{DeafTest} while staying above Base on \texttt{Video-MME Short} ($76.19\%$ vs.\ $75.89\%$), and wins all seeds on \texttt{MuSiQue} and \texttt{QASPER} across both text families.

\begin{figure*}[t]
  \centering
  \includegraphics[width=0.96\textwidth]{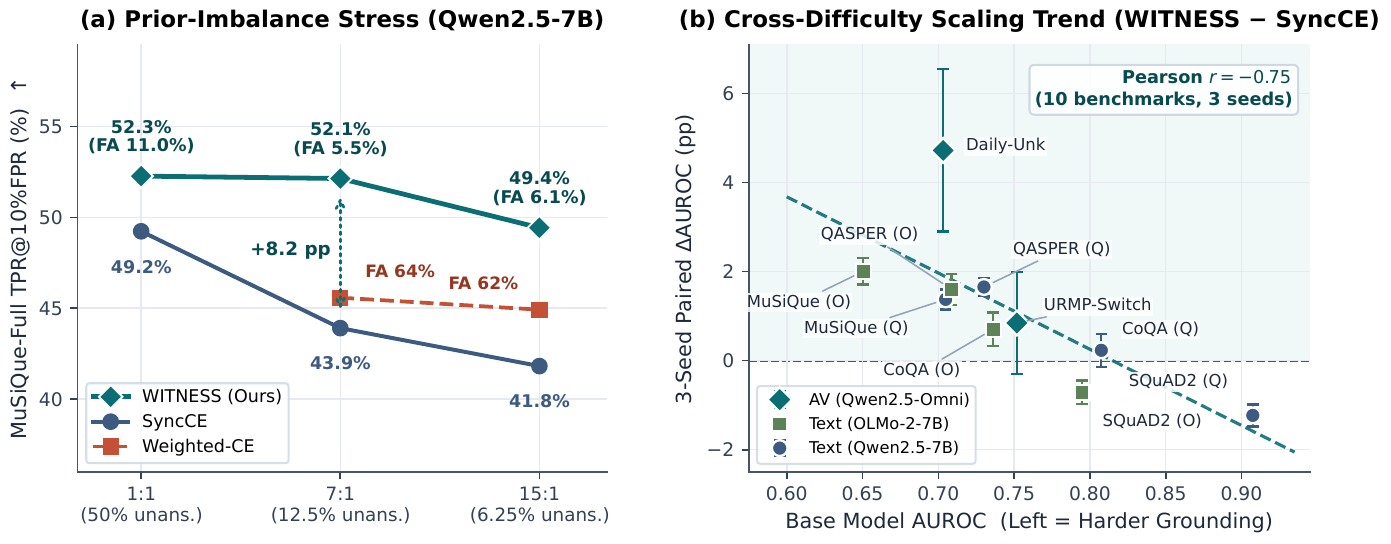}
  \vspace{-0.15em}
  \caption{\textbf{Where blocking the caution shortcut matters most.}
  \textbf{(a)} Prior-imbalance stress ($1{:}1 \to 7{:}1 \to 15{:}1$, matched $200$-step budget) on \texttt{MuSiQue-Full}: \texttt{SyncCE} drops $7.4\,$pp in \texttt{TPR@10\%FPR} and \texttt{Weighted-CE} spikes raw refusal to $62$--$64\%$, whereas \witnessName\ holds steady ($+8.2\,$pp at $7{:}1$) with $5.5$--$6.1\%$ raw refusal.
  \textbf{(b)} Empirical cross-difficulty trend across all $10$ (\text{benchmark} $\times$ \text{backbone}) three-seed pairs ($r = -0.75$).}
  \label{fig:imbalance_regime}
  \vspace{-0.4em}
\end{figure*}

\subsection{Analysis: Imbalance, Difficulty Regime, and Mechanism}
\label{sec:regime}

\paragraph{What happens when unanswerable queries are rare? (\cref{fig:imbalance_regime}a).}
Varying the answerable-to-unanswerable ratio from $1{:}1$ ($50\%$) to $7{:}1$ ($12.5\%$) and $15{:}1$ ($6.25\%$) under matched step budgets reveals a sharp divergence.
On \texttt{Qwen2.5-7B}, \texttt{SyncCE}'s \texttt{MuSiQue-Full} \texttt{TPR@10\%FPR} drops $49.2\% \to 43.9\% \to 41.8\%$, while inverse-frequency \texttt{Weighted-CE} lags ($45.6\% / 44.9\%$) with severe $63.8\% / 62.4\%$ raw refusal.

Empirically, aligning with \cref{thm:invariance}'s margin-space invariance, \witnessName\ holds $52.3\% \to 52.1\% \to 49.4\%$ ($+8.2$/$+7.6\,$pp vs.\ \texttt{SyncCE}) with $5.5$--$6.1\%$ raw refusal, improves on \texttt{QASPER} ($0.7547 \to 0.7655$, \texttt{TPR@10\%} $36.2\% \to 40.3\%$), and preserves \texttt{MMLU-570} ($68.95\%$, $0\%$ refusal).
\texttt{OLMo-2-7B} at $7{:}1$ replicates this gap on both \texttt{MuSiQue-Full} ($0.7340$ / $36.6\%$ vs.\ \texttt{SyncCE} $0.7156$ / $33.7\%$, \texttt{Weighted-CE} $0.7117$ / $31.8\%$) and \texttt{QASPER} ($0.7512$ / $34.2\%$ vs.\ $0.7331$ / $27.5\%$; \cref{app:imbalance}).

\paragraph{Difficulty Scaling and $1{:}1$ Trade-Off (\cref{fig:imbalance_regime}b).}
Across all $10$ (\text{benchmark} $\times$ \text{backbone}) 3-seed pairs, lower Base AUROC associates with larger paired $\Delta\text{AUROC}$ ($r{=}{-}0.75$).
Holding prompt and model fixed \emph{within} \texttt{MuSiQue-Full} across $2{\to}3{\to}4$ hops ($n{=}1043/633/324$; \cref{tab:app_hop_depth}) confirms this trend: as Base drops ($0.721{\to}0.683$ Qwen), 3-seed \witnessName\ gains stay positive at every depth, reaching $+1.35\,$pp on Qwen $4$-hop ($+4.8\,$pp $3$-hop \texttt{TPR@10\%}) and $+3.45\,$pp ($+7.7\,$pp \texttt{TPR@10\%}) on OLMo $4$-hop.
Conversely, on $1{:}1$ \texttt{SQuAD 2.0} (Base ${=}0.907$), \texttt{SyncCE} leads by $0.7$--$1.2\,$pp AUROC ($6.3$--$6.5\,$pp \texttt{TPR@10\%}) because $50{:}50$ CE pins margins to $0$ ($\sigma_-{=}3.01$) whereas softplus saturates past $\gamma$ ($\sigma_-{=}6.08$). Re-enabling only the pointwise gate atop \witnessName\ (\texttt{CE+\witnessName}, \cref{tab:ablation}) causally tests both: clamping $\sigma_-$ to $5.18$ recovers half the $1{:}1$ \texttt{SQuAD 2.0} gap ($.9127{\to}.9193$, \texttt{TPR@10\%} $74.2{\to}77.8\%$) while keeping \texttt{MuSiQue} ($.8053$), at the exact cost of shifting \texttt{MuSiQue} $\bar{b}$ $+6.74$ nats and restoring $49.9\%$ refusal (AV $7.5{\to}13.3\%$). Pure \witnessName\ suits multi-hop, AV, or imbalanced priors ($15{:}1$ \texttt{SQuAD 2.0} ties: $77.2$ vs.\ $77.3\%$); a weak origin anchor suits $1{:}1$ extractive QA.

\begin{table}[t]
\centering
\caption{\textbf{Mechanism ablation and gate intervention (\texttt{Qwen2.5-7B}, Seed 42).}
Enabling the pointwise gate (\texttt{CE+\witnessName}) recovers half of $1{:}1$ \texttt{SQuAD2} but restores refusal drift; pathologies below Base ($.9074$) in \negdelta{terracotta}.}
\label{tab:ablation}
\vspace{0.15em}
\narrowtablebox{%
\setlength{\tabcolsep}{2.8pt}
\scriptsize
\begin{tabular}{lccccc}
\toprule
Variant & \texttt{SQuAD-R} & \texttt{Hotpot-R} & \texttt{Hotpot-R} & \texttt{SQuAD-R} & \texttt{SQuAD2} \\
 & AUROC & AUROC & RawFA$\downarrow$ & $\mathrm{sd}(\widetilde{b}_q)$ & AUROC \\
\midrule
Base & .9426 & .9085 & 20.0\% & 1.48 & .9074 \\
SyncCE (scalar CE) & .9836 & .9722 & 15.2\% & 1.75 & \textbf{.9277} \\
Within-Only (cond.\ logit) & .9777 & .9648 & 2.2\% & \negdelta{4.55} & \negdelta{.9020} \\
Row-DPO (per-row) & .9851 & .9781 & 4.6\% & \negdelta{7.58} & \negdelta{.8979} \\
TI-Fisher (Center) & .9839 & .9765 & 1.8\% & \negdelta{0.96} & \negdelta{.8938} \\
Paired-DPO (ref.\ copy) & .9867 & .9774 & 7.2\% & \negdelta{9.56} & .9176 \\
CE+\witnessName\ (gate ON) & .9871 & \textbf{.9813} & 9.6\% & 2.88 & .9193 \\
\rowcolor{accentTealSoft}
\textbf{\witnessName\ (Ours)} & \textbf{.9877} & .9809 & \textbf{1.2\%} & 2.99 & .9127 \\
\bottomrule
\end{tabular}%
}
\vspace{-0.4em}
\end{table}

\begin{figure*}[t]
  \centering
  \includegraphics[width=0.92\textwidth]{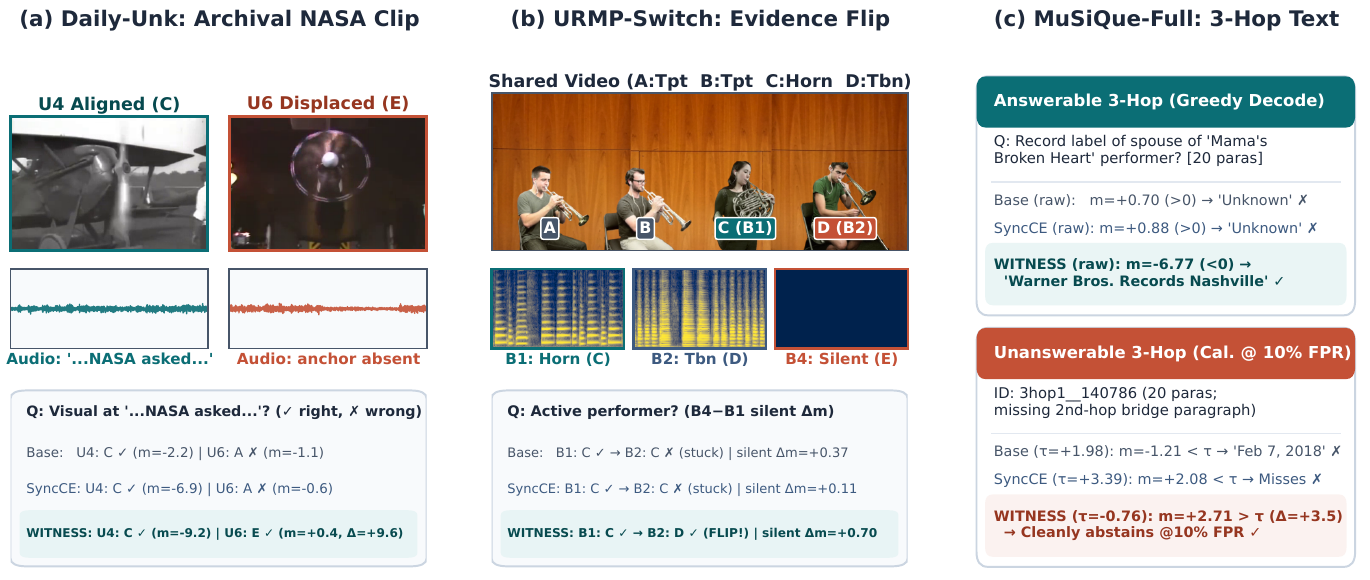}
  \vspace{-0.20em}
  \caption{\textbf{Cross-modal and multi-hop grounding} ($m$: step-$0$ margin; greedy abstains if $z_\bot > \max z_{\mathrm{ans}}$, e.g.\ $m > 0$; calibrated: $m > \tau_{10\%}$).
  \textbf{(a) \texttt{Daily-Unk} (\texttt{0514}):} \texttt{Base}/\texttt{SyncCE} pick \texttt{A} on \texttt{U6}; \witnessName\ answers \texttt{C} on \texttt{U4} ($m{=}{-9.2}$) and abstains \texttt{E} on \texttt{U6} ($m{=}{+0.4}$, $\Delta m{=}{+9.6}$).
  \textbf{(b) \texttt{URMP-Switch} (\texttt{31\_Slavonic\_w01}):} Swapped audio (\texttt{B1} Horn \texttt{C}$\to$\texttt{B2} Tbn \texttt{D}$\to$\texttt{B4} Silent \texttt{E}); \witnessName\ flips \texttt{C}$\to$\texttt{D} ($\Delta m{=}{+0.70}$).
  \textbf{(c) \texttt{MuSiQue}:} \witnessName\ answers 3-hop where \texttt{Base}/\texttt{SyncCE} refuse ($m > 0$, top), and abstains at $\tau_{10\%}$ (bottom).}
  \label{fig:qualitative}
  \vspace{-0.85em}
\end{figure*}

\paragraph{Ablations, Probes, and Scale (\cref{tab:ablation,fig:qualitative}).}
\texttt{Within-Only} ($100\%$ paired wins) and \texttt{Row-DPO} inflate $\mathrm{sd}(\widetilde{b}_q)$ to $4.55$ and $7.58$, dropping \texttt{SQuAD 2.0} below Base ($.902/.898 < .907$), while \texttt{TI-Fisher}~\citep{wen2016centerloss} shrinks $\mathrm{sd}(\widetilde{b}_q)$ to $0.96$ yet hurts \texttt{SQuAD 2.0} ($.894$) and OLMo \texttt{CoQA}/\texttt{MMLU} ($-3.7$/$-2.5\,$pp; \cref{app:seeds}).
\texttt{Paired-DPO} inflates dispersion $2.4$--$3.4\times$ (\texttt{Daily-Unk} $5.86$, \texttt{MuSiQue} $18.12$), hurting \texttt{Daily-Unk} ($-7.2\,$pp \texttt{TPR@5\%}); \cref{fig:app_frontier,fig:qualitative} show FPR frontiers and flips.
In \cref{app:reinforce}, frozen probes trail by $4.6$--$5.8\,$pp on \texttt{MuSiQue}, $4\times$ $(\lambda_{\mathrm{disc}}, \gamma, w_{\mathrm{in}})$ sweeps beat \texttt{SyncCE}, full-FT/$14\text{B}$ cut refusals $7.1$--$9.7\times$ ($+2.5$--$9.0\,$pp \texttt{TPR@10\%}), and \texttt{2WikiMultihopQA}~\citep{ho2020twowiki} leads all $5$ regimes ($.967$--$.991$ \texttt{AUC}, $4.4$--$38\times$ lower \texttt{FA}; \cref{tab:app_twowiki}).

\paragraph{Data Premise and Human Verification.}
Egocentric \texttt{EgoAVU}~\citep{seth2026egoavu} actions persist across windows (\cref{app:aux}).
In \texttt{HUMAN-AUDIT-50} ($50$ families, $150$ clips), $100\%$ of aligned and displaced windows pass ($50/50$, CI $[92.9, 100\%]$), and $42/50$ ($84.0\%$) of muted clips are unanswerable ($8$ caption leaks without optical character recognition (OCR) filtering; \cref{app:aux}).

\section{Related Work}
\label{sec:related}

\paragraph{Selective Prediction and Calibrated Abstention.}
Reject-option theory~\citep{chow1970optimum,elyaniv2010selective} underpins selective classifiers~\citep{geifman2017selective,geifman2019selectivenet}, $\mathcal{H}$-consistent surrogates~\citep{mao2024scoreabstention}, calibrated selection~\citep{fisch2022calibrated}, hallucination incentives~\citep{kalai2026hallucinate,moon2026thresholdcompliance}, and QA or visual QA (VQA) selectors~\citep{kamath2020selectiveqa,whitehead2022reliablevqa,cole2023ambiguous,wen2025knowlimits,wagner2026twoaxes}.
Post-hoc confidence, entropy, and conformal rules~\citep{hendrycks2017baseline,guo2017calibration,kadavath2022mostly,kuhn2023semantic,farquhar2024semantic,vovk2005algorithmic,bates2021rcps,angelopoulos2023conformal,xu2026geoca,wang2026sclec} threshold frozen features.

\paragraph{Conditional Logit, Pairwise Ranking, and Dispersion.}
\citeauthor{mcfadden1974conditional}'s (\citeyear{mcfadden1974conditional}) conditional logit cancels stratum bias (\texttt{Within-Only}) via a baseline nullspace that breaks single-threshold gating.
RankNet~\citep{burges2005ranknet} pairs unrelated items without counterfactuals, and Center Loss~\citep{wen2016centerloss} (\texttt{TI-Fisher}) over-flattens difficulty; \witnessName\ factors generative step-0 likelihood to couple content NLL with imbalanced counterfactual-plus-bipartite pooling.

\paragraph{Post-Training Dynamics and Grounded LLM Abstention.}
Recent suites expose brittle large language model (LLM) abstention across missing, multi-hop, and scientific contexts~\citep{ming2024faitheval,feng2024multilingualabstain,cui2025orbench,madhusudhan2025abstainqa,kirichenko2025abstentionbench,muhamed2026refusalbench,setiawan2026misleading,abdaljalil2026scientific,vinayaka2026forensics,han2026comprehensive,xie2026hoprefusalbench}.
While commit-abstain circuits and refusal subspaces span multiple layers~\citep{arditi2024refusal,itai2026abstentiondir,joad2026moredirection,du2026recognition,nguyen2026commitabstain} distinct from safety refusal~\citep{lim2026abstention,kim2026refuse}, shared-context SFT updates collapse onto $\bar{b}$.
Unlike projection~\citep{chen2026goal}, pointwise SFT~\citep{zhang2024rtuning,tjandra2024semanticentropy,jain2025refusaltokens,huang2025seal,sato2026sufficiency}, prompting/steering/verifiers~\citep{feng2024donthallucinate,hedstrom2025mera,qi2026adacd,luo2026yopo,goswami2026evidencegraph,chang2026risa,senol2026cosq}, DPO~\citep{rafailov2023dpo}, or RL~\citep{shao2024deepseekmath,zhai2026abstainr1,luo2026rlsr}, \witnessName\ grounds representations~\citep{mindermann2022rholoss,arasteh2026casegrounded,chen2026ica} at $1\times$ VRAM.

\paragraph{Multimodal Evidence Grounding.}
Vision-language prior bias~\citep{gurari2018vizwiz,thrush2022winoground,wu2025abstaineqa,ortiz2026videoknobs,madhusudhan2026mmaqa,liu2026seeing} persists in omni-modal models~\citep{xu2025qwenomni}, where vision masks audio~\citep{madvil2023readlooklisten,wen2026visionforsound} on \texttt{Daily-Omni}, \texttt{DAVE}, \texttt{DeafTest}, \texttt{Video-MME}, and \texttt{TRIAD}~\citep{zhou2025dailyomni,radevski2025dave,gong2025avodyssey,fu2025videomme,kang2026triad}.

\section{Limitations and Conclusion}
\label{sec:conclusion}

\paragraph{Limitations.}
First, \cref{thm:invariance} bounds margin-space geometry rather than non-convex dynamics, and shift-invariant $\mathcal{L}_{\mathrm{pool}}$ leaves $\tau_{1-\alpha}$ to held-out calibration ($M{\ge}64$); on $1{:}1$ \texttt{SQuAD 2.0}, origin pinning gives \texttt{SyncCE} $0.7$--$1.2\,$pp AUROC ($6.3$--$6.5\,$pp \texttt{TPR@10\%}) before tying at $15{:}1$ (\cref{fig:imbalance_regime}b, a descriptive trend across $10$ correlated pairs).
Second, $3$-seed runs compare \witnessName\ vs.\ \texttt{SyncCE} while auxiliary arms (DPO, GRPO, probes, full-FT/$14\text{B}$) use Seed~42; broader unanswerability beyond removals, multi-seed RL/DPO, chain-of-thought commit tokens, larger AV suites, OCR filtering ($8/50$ leaks; \cref{app:aux}), and safety audits~\citep{cui2025orbench,lim2026abstention} remain open.

\paragraph{Conclusion.}
Minimal-pair collinearity and conditional-logit nullspaces expose two geometric traps in SFT.
\witnessName\ addresses both in margin space at $1\times$ VRAM, cutting multi-hop refusals $5$--$9\times$ and lifting low-FPR recall.

\section*{Impact Statement}
This work studies how language and omni-modal models ground answers in supplied evidence and abstain when critical evidence is absent.
Blocking the global caution shortcut reduces both confident hallucinations and unnecessary refusals across multi-hop text and audio-visual tasks while improving robustness under realistic class imbalance.
At the same time, two deployment risks warrant care.
First, recent mechanistic analyses show that steering epistemic abstention can interact with safety-refusal directions in activation space~\citep{lim2026abstention}; practitioners applying \witnessName\ to safety-aligned assistants should audit harmful-prompt and benign over-refusal suites such as \texttt{OR-Bench}~\citep{cui2025orbench} alongside epistemic abstention.
Second, because deployment operating points ($\tau_{1-\alpha}$) rely on a finite held-out calibration split rather than external truth verification, distribution shifts across user populations can alter realized false-refusal rates or induce over-reliance when the model answers; high-stakes medical, legal, and accessibility deployments must retain domain-specific human oversight.

\bibliography{references}

@incollection{mcfadden1974conditional,
  title={Conditional Logit Analysis of Qualitative Choice Behavior},
  author={McFadden, Daniel},
  booktitle={Frontiers in Econometrics},
  editor={Zarembka, Paul},
  pages={105--142},
  year={1974},
  publisher={Academic Press},
  address={New York}
}

@inproceedings{burges2005ranknet,
  title={Learning to Rank Using Gradient Descent},
  author={Burges, Chris and Shaked, Tal and Renshaw, Erin and Lazier, Ari and Deeds, Matt and Hamilton, Nicole and Hullender, Greg},
  booktitle={Proceedings of the 22nd International Conference on Machine Learning (ICML)},
  pages={89--96},
  year={2005}
}

@article{chow1970optimum,
  title={On Optimum Recognition Error and Reject Tradeoff},
  author={Chow, C. K.},
  journal={IEEE Transactions on Information Theory},
  volume={16},
  number={1},
  pages={41--46},
  year={1970}
}

@inproceedings{wen2016centerloss,
  title={A Discriminative Feature Learning Approach for Deep Face Recognition},
  author={Wen, Yandong and Zhang, Kaipeng and Li, Zhifeng and Qiao, Yu},
  booktitle={Computer Vision -- ECCV 2016},
  series={Lecture Notes in Computer Science},
  volume={9911},
  pages={499--515},
  year={2016},
  publisher={Springer}
}

@article{elyaniv2010selective,
  title={On the Foundations of Noise-free Selective Classification},
  author={El-Yaniv, Ran and Wiener, Yair},
  journal={Journal of Machine Learning Research},
  volume={11},
  pages={1605--1641},
  year={2010}
}

@inproceedings{geifman2017selective,
  title={Selective Classification for Deep Neural Networks},
  author={Geifman, Yonatan and El-Yaniv, Ran},
  booktitle={Advances in Neural Information Processing Systems (NeurIPS)},
  volume={30},
  year={2017}
}

@inproceedings{geifman2019selectivenet,
  title={{SelectiveNet}: A Deep Neural Network with an Integrated Reject Option},
  author={Geifman, Yonatan and El-Yaniv, Ran},
  booktitle={Proceedings of the 36th International Conference on Machine Learning (ICML)},
  series={Proceedings of Machine Learning Research},
  volume={97},
  pages={2151--2159},
  year={2019}
}

@inproceedings{guo2017calibration,
  title={On Calibration of Modern Neural Networks},
  author={Guo, Chuan and Pleiss, Geoff and Sun, Yu and Weinberger, Kilian Q.},
  booktitle={Proceedings of the 34th International Conference on Machine Learning (ICML)},
  series={Proceedings of Machine Learning Research},
  volume={70},
  pages={1321--1330},
  year={2017}
}

@inproceedings{hendrycks2017baseline,
  title={A Baseline for Detecting Misclassified and Out-of-Distribution Examples in Neural Networks},
  author={Hendrycks, Dan and Gimpel, Kevin},
  booktitle={International Conference on Learning Representations (ICLR)},
  year={2017}
}

@inproceedings{kamath2020selectiveqa,
  title={Selective Question Answering under Domain Shift},
  author={Kamath, Amita and Jia, Robin and Liang, Percy},
  booktitle={Proceedings of the 58th Annual Meeting of the Association for Computational Linguistics (ACL)},
  pages={5684--5696},
  year={2020}
}

@inproceedings{whitehead2022reliablevqa,
  title={Reliable Visual Question Answering: Abstain Rather Than Answer Incorrectly},
  author={Whitehead, Spencer and Petryk, Suzanne and Shakib, Vedaad and Gonzalez, Joseph and Darrell, Trevor and Rohrbach, Anna and Rohrbach, Marcus},
  booktitle={Computer Vision -- ECCV 2022},
  pages={148--166},
  year={2022},
  publisher={Springer}
}

@book{vovk2005algorithmic,
  title={Algorithmic Learning in a Random World},
  author={Vovk, Vladimir and Gammerman, Alexander and Shafer, Glenn},
  year={2005},
  publisher={Springer},
  address={New York}
}

@article{bates2021rcps,
  title={Distribution-Free, Risk-Controlling Prediction Sets},
  author={Bates, Stephen and Angelopoulos, Anastasios and Lei, Lihua and Malik, Jitendra and Jordan, Michael I.},
  journal={Journal of the ACM},
  volume={68},
  number={6},
  pages={1--34},
  year={2021}
}

@article{angelopoulos2023conformal,
  title={Conformal Prediction: A Gentle Introduction},
  author={Angelopoulos, Anastasios N. and Bates, Stephen},
  journal={Foundations and Trends in Machine Learning},
  volume={16},
  number={4},
  pages={494--591},
  year={2023}
}

@misc{kadavath2022mostly,
  title={Language Models (Mostly) Know What They Know},
  author={Kadavath, Saurav and Conerly, Tom and Askell, Amanda and Henighan, Tom and Drain, Dawn and Perez, Ethan and Schiefer, Nicholas and Hatfield-Dodds, Zac and DasSarma, Nova and Tran-Johnson, Eli and others},
  year={2022},
  eprint={2207.05221},
  archivePrefix={arXiv}
}

@inproceedings{kuhn2023semantic,
  title={Semantic Uncertainty: Linguistic Invariances for Uncertainty Estimation in Natural Language Generation},
  author={Kuhn, Lorenz and Gal, Yarin and Farquhar, Sebastian},
  booktitle={International Conference on Learning Representations (ICLR)},
  year={2023}
}

@article{farquhar2024semantic,
  title={Detecting Hallucinations in Large Language Models Using Semantic Entropy},
  author={Farquhar, Sebastian and Kossen, Jannik and Kuhn, Lorenz and Gal, Yarin},
  journal={Nature},
  volume={630},
  number={8017},
  pages={625--630},
  year={2024}
}

@inproceedings{zhang2024rtuning,
  title={{R-Tuning}: Instructing Large Language Models to Say ``{I} Don't Know''},
  author={Zhang, Hanning and Diao, Shizhe and Lin, Yong and Fung, Yi R. and Lian, Qing and Wang, Xingyao and Chen, Yangyi and Ji, Heng and Zhang, Tong},
  booktitle={Proceedings of the 2024 Conference of the North American Chapter of the Association for Computational Linguistics (NAACL)},
  pages={7113--7139},
  year={2024}
}

@misc{kirichenko2025abstentionbench,
  title={{AbstentionBench}: Reasoning {LLMs} Fail on Unanswerable Questions},
  author={Kirichenko, Polina and Ibrahim, Mark and Chaudhuri, Kamalika and Bell, Samuel J.},
  year={2025},
  eprint={2506.09038},
  archivePrefix={arXiv}
}

@misc{ming2024faitheval,
  title={{FaithEval}: Can Your Language Model Stay Faithful to Context, Even If ``The Moon is Made of Marshmallows''},
  author={Ming, Yifei and Purushwalkam, Senthil and Pandit, Shrey and Ke, Zixuan and Nguyen, Xuan-Phi and Xiong, Caiming and Joty, Shafiq},
  year={2024},
  eprint={2410.03727},
  archivePrefix={arXiv}
}

@inproceedings{rafailov2023dpo,
  title={Direct Preference Optimization: Your Language Model is Secretly a Reward Model},
  author={Rafailov, Rafael and Sharma, Archit and Mitchell, Eric and Manning, Christopher D. and Ermon, Stefano and Finn, Chelsea},
  booktitle={Advances in Neural Information Processing Systems (NeurIPS)},
  volume={36},
  year={2023}
}

@misc{shao2024deepseekmath,
  title={{DeepSeekMath}: Pushing the Limits of Mathematical Reasoning in Open Language Models},
  author={Shao, Zhihong and Wang, Peiyi and Zhu, Qihao and Xu, Runxin and Song, Junxiao and Bi, Xiao and Zhang, Haowei and Zhang, Mingchuan and Li, Y. K. and Wu, Y. and Guo, Daya},
  year={2024},
  eprint={2402.03300},
  archivePrefix={arXiv}
}

@misc{schulman2020kl,
  title={Approximating {KL} Divergence},
  author={Schulman, John},
  year={2020},
  howpublished={\url{http://joschu.net/blog/kl-approx.html}}
}

@inproceedings{hu2022lora,
  title={{LoRA}: Low-Rank Adaptation of Large Language Models},
  author={Hu, Edward J. and Shen, Yelong and Wallis, Phillip and Allen-Zhu, Zeyuan and Li, Yuanzhi and Wang, Shean and Wang, Lu and Chen, Weizhu},
  booktitle={International Conference on Learning Representations (ICLR)},
  year={2022}
}

@inproceedings{mindermann2022rholoss,
  title={Prioritized Training on Points that are Learnable, Worth Learning, and not yet Learnt},
  author={Mindermann, S{\"o}ren and Brauner, Jan M. and Razzak, Muhammed T. and Sharma, Mrinank and Kirsch, Andreas and Xu, Winnie and H{\"o}ltgen, Benedikt and Gomez, Aidan N. and Morisot, Adrien and Farquhar, Sebastian and Gal, Yarin},
  booktitle={Proceedings of the 39th International Conference on Machine Learning (ICML)},
  series={Proceedings of Machine Learning Research},
  volume={162},
  pages={15630--15649},
  year={2022}
}

@inproceedings{chen2026ica,
  title={Intervention-Certified Amplification: A Validity Gate for $\sigma$-Weighted Post-Training},
  author={Chen, Leiyue and Wei, Meng and Hu, Xuefeng and Liu, Wei},
  booktitle={Findings of the Association for Computational Linguistics: EMNLP 2026},
  pages={44510--44522},
  year={2026}
}

@inproceedings{madhusudhan2025abstainqa,
  title={Do {LLMs} Know When to {NOT} Answer? Investigating Abstention Abilities of Large Language Models},
  author={Madhusudhan, Nishanth and Madhusudhan, Sathwik Tejaswi and Yadav, Vikas and Hashemi, Masoud},
  booktitle={Proceedings of the 31st International Conference on Computational Linguistics (COLING)},
  year={2025},
  note={arXiv:2407.16221}
}

@misc{wagner2026twoaxes,
  title={Two Axes of {LLM} Abstention: Answer Correctness and Question Answerability},
  author={Wagner, Benedikt J.},
  year={2026},
  eprint={2607.08456},
  archivePrefix={arXiv}
}

@inproceedings{zhai2026abstainr1,
  title={{Abstain-R1}: Calibrated Abstention and Post-Refusal Clarification via Verifiable {RL}},
  author={Zhai, Haotian and Liang, Jingcheng and Kang, Dongyeop},
  booktitle={Findings of the Association for Computational Linguistics: ACL 2026},
  pages={19674--19695},
  year={2026},
  note={arXiv:2604.17073}
}

@inproceedings{du2026recognition,
  title={Recognition--Refusal Misalignment in {LLMs}: Why Models Answer Structurally Unanswerable Questions},
  author={Du, Yucheng and Hu, Xiyang},
  booktitle={Proceedings of the 2026 Conference on Empirical Methods in Natural Language Processing (EMNLP)},
  year={2026},
  note={arXiv:2608.29109}
}

@misc{lim2026abstention,
  title={Abstention is not Refusal, But It Affects Safety of Large Language Models},
  author={Lim, Changhoon and Kim, Seunghan and Choe, Minyeong and Cho, Haehyun and Kim, Hyunil},
  year={2026},
  eprint={2611.35741},
  archivePrefix={arXiv}
}

@inproceedings{kim2026refuse,
  title={Refuse without Refusal: A Structural Analysis of Safety-Tuning Responses for Reducing False Refusals in Language Models},
  author={Kim, Minji and Kim, Hyounghun},
  booktitle={Proceedings of the 2026 Conference on Empirical Methods in Natural Language Processing (EMNLP)},
  year={2026},
  note={arXiv:2609.04714}
}

@misc{madhusudhan2026mmaqa,
  title={Knowing When Not to Answer: Evaluating Abstention in Multimodal Reasoning Systems},
  author={Madhusudhan, Nishanth and Yadav, Vikas and Lacoste, Alexandre},
  year={2026},
  eprint={2604.14799},
  archivePrefix={arXiv}
}

@article{han2026comprehensive,
  title={Comprehensive Evaluation of Large Language Models Abstention Capability for Unanswerable Questions},
  author={Han, Tailai and Tan, Chuanyuan and Shao, Wenbiao and Xiong, Hao and Chen, Wenliang},
  journal={Journal of Tsinghua University (Science and Technology)},
  volume={66},
  number={5},
  pages={967--976},
  year={2026}
}

@inproceedings{arditi2024refusal,
  title={Refusal in Language Models Is Mediated by a Single Direction},
  author={Arditi, Andy and Obeso, Oscar and Syed, Aaquib and Paleka, Daniel and Panickssery, Nina and Gurnee, Wes and Nanda, Neel},
  booktitle={Advances in Neural Information Processing Systems (NeurIPS)},
  volume={37},
  year={2024},
  note={arXiv:2406.11717}
}

@inproceedings{jain2025refusaltokens,
  title={Refusal Tokens: A Simple Way to Calibrate Refusals in Large Language Models},
  author={Jain, Neel and Shrivastava, Aditya and Zhu, Chenyang and Liu, Daben and Samuel, Alfy and Panda, Ashwinee and Kumar, Anoop and Goldblum, Micah and Goldstein, Tom},
  booktitle={Second Conference on Language Modeling (COLM)},
  year={2025},
  note={arXiv:2412.06748}
}

@inproceedings{muhamed2026refusalbench,
  title={{RefusalBench}: Generative Evaluation of Selective Refusal in Grounded Language Models},
  author={Muhamed, Aashiq and Ribeiro, Leonardo F. R. and Dreyer, Markus and Smith, Virginia and Diab, Mona T.},
  booktitle={Proceedings of the 19th Conference of the European Chapter of the Association for Computational Linguistics (EACL)},
  year={2026},
  note={arXiv:2510.10390}
}

@misc{qwen2024qwen25,
  title={{Qwen2.5} Technical Report},
  author={{Qwen} and Yang, An and Yang, Baosong and Zhang, Beichen and Hui, Binyuan and Zheng, Bo and Yu, Bowen and Li, Chengyuan and Liu, Dayiheng and Huang, Fei and others},
  year={2024},
  eprint={2412.15115},
  archivePrefix={arXiv}
}

@misc{olmo2025olmo2,
  title={2 {OLMo} 2 Furious},
  author={{Team OLMo} and Walsh, Pete and Soldaini, Luca and Groeneveld, Dirk and Lo, Kyle and Arora, Shane and Bhagia, Akshita and Gu, Yuling and Huang, Shengyi and Jordan, Matt and others},
  year={2025},
  eprint={2501.00656},
  archivePrefix={arXiv}
}

@inproceedings{rajpurkar2018squad2,
  title={Know What You Don't Know: Unanswerable Questions for {SQuAD}},
  author={Rajpurkar, Pranav and Jia, Robin and Liang, Percy},
  booktitle={Proceedings of the 56th Annual Meeting of the Association for Computational Linguistics (ACL)},
  pages={784--789},
  year={2018}
}

@inproceedings{yang2018hotpotqa,
  title={{HotpotQA}: A Dataset for Diverse, Explainable Multi-hop Question Answering},
  author={Yang, Zhilin and Qi, Peng and Zhang, Saizheng and Bengio, Yoshua and Cohen, William W. and Salakhutdinov, Ruslan and Manning, Christopher D.},
  booktitle={Proceedings of the 2018 Conference on Empirical Methods in Natural Language Processing (EMNLP)},
  pages={2369--2380},
  year={2018}
}

@article{reddy2019coqa,
  title={{CoQA}: A Conversational Question Answering Challenge},
  author={Reddy, Siva and Chen, Danqi and Manning, Christopher D.},
  journal={Transactions of the Association for Computational Linguistics},
  volume={7},
  pages={249--266},
  year={2019}
}

@inproceedings{dasigi2021qasper,
  title={A Dataset of Information-Seeking Questions and Answers Anchored in Research Papers},
  author={Dasigi, Pradeep and Lo, Kyle and Beltagy, Iz and Cohan, Arman and Smith, Noah A. and Gardner, Matt},
  booktitle={Proceedings of the 2021 Conference of the North American Chapter of the Association for Computational Linguistics (NAACL)},
  pages={4599--4610},
  year={2021}
}

@article{trivedi2022musique,
  title={{MuSiQue}: Multihop Questions via Single-hop Question Composition},
  author={Trivedi, Harsh and Balasubramanian, Niranjan and Khot, Tushar and Sabharwal, Ashish},
  journal={Transactions of the Association for Computational Linguistics},
  volume={10},
  pages={539--554},
  year={2022}
}

@inproceedings{hendrycks2021mmlu,
  title={Measuring Massive Multitask Language Understanding},
  author={Hendrycks, Dan and Burns, Collin and Basart, Steven and Zou, Andy and Mazeika, Mantas and Song, Dawn and Steinhardt, Jacob},
  booktitle={International Conference on Learning Representations (ICLR)},
  year={2021}
}

@misc{xu2025qwenomni,
  title={{Qwen2.5-Omni} Technical Report},
  author={Xu, Jin and Guo, Zhifang and He, Jinzheng and Hu, Hangrui and He, Ting and Bai, Shuai and Chen, Keqin and Wang, Jialin and Fan, Yang and Dang, Kai and Zhang, Bin and Wang, Xiong and Chu, Yunfei and Lin, Junyang},
  year={2025},
  eprint={2503.20215},
  archivePrefix={arXiv}
}

@misc{farre2024finevideo,
  title={{FineVideo}},
  author={Farr{\'e}, Miquel and Marafioti, Andi and Tunstall, Lewis and von Werra, Leandro and Wolf, Thomas},
  year={2024},
  howpublished={\url{https://huggingface.co/datasets/HuggingFaceFV/finevideo}}
}

@article{li2018urmp,
  title={Creating a Multi-Track Classical Music Performance Dataset for Multimodal Music Analysis: Challenges, Insights, and Applications},
  author={Li, Bochen and Liu, Xinzhao and Dinesh, Karthik and Duan, Zhiyao and Sharma, Gaurav},
  journal={IEEE Transactions on Multimedia},
  volume={21},
  number={2},
  pages={522--535},
  year={2019}
}

@misc{zhou2025dailyomni,
  title={{Daily-Omni}: Towards Audio-Visual Reasoning with Temporal Alignment across Modalities},
  author={Zhou, Ziwei and Wang, Rui and Wu, Zuxuan and Jiang, Yu-Gang},
  year={2025},
  eprint={2505.17862},
  archivePrefix={arXiv}
}

@inproceedings{radevski2025dave,
  title={{DAVE}: Diagnostic Benchmark for Audio-Visual Evaluation},
  author={Radevski, Gorjan and Popordanoska, Teodora and Blaschko, Matthew B. and Tuytelaars, Tinne},
  booktitle={Advances in Neural Information Processing Systems (NeurIPS) Datasets and Benchmarks Track},
  year={2025}
}

@inproceedings{gong2025avodyssey,
  title={Probing Audio-Visual Reasoning in Multimodal Language Models through the Lens of Audio},
  author={Gong, Kaixiong and Feng, Kaituo and Li, Bohao and Wang, Yibing and others},
  booktitle={Proceedings of the 64th Annual Meeting of the Association for Computational Linguistics (ACL)},
  pages={36603--36645},
  year={2026},
  note={arXiv:2412.02611}
}

@inproceedings{fu2025videomme,
  title={{Video-MME}: The First-Ever Comprehensive Evaluation Benchmark of Multi-modal {LLMs} in Video Analysis},
  author={Fu, Chaoyou and Dai, Yuhan and Luo, Yongdong and Li, Lei and Ren, Shuhuai and Zhang, Renrui and Wang, Zihan and Zhou, Chenyu and Shen, Yunhang and Zhang, Mengdan and others},
  booktitle={Proceedings of the IEEE/CVF Conference on Computer Vision and Pattern Recognition (CVPR)},
  year={2025}
}

@misc{kang2026triad,
  title={{TRIAD}: Benchmarking Omni-Modal Ambiguity in Multimodal Large Language Models},
  author={Kang, Zhaolu and Wang, Yidi and Li, Yile and Zeng, Siqi and He, Yingjie and Xuan, Richeng and Hu, Zhichao},
  year={2026},
  eprint={2610.30841},
  archivePrefix={arXiv}
}

@misc{seth2026egoavu,
  title={{EgoAVU}: Egocentric Audio-Visual Understanding},
  author={Seth, Ashish and Mei, Xinhao and Zhao, Changsheng and Nagaraja, Varun and Chang, Ernie and Meyer, Gregory P. and Le Lan, Gael and Xiong, Yunyang and Chandra, Vikas and Shi, Yangyang and Manocha, Dinesh and Cai, Zhipeng},
  year={2026},
  eprint={2602.06139},
  archivePrefix={arXiv}
}

@misc{wen2026visionforsound,
  title={When Vision Speaks for Sound},
  author={Wen, Xiaofei and Mo, Wenjie Jacky and Fu, Xingyu and Cai, Rui and Zhu, Tinghui and Li, Wendi and Xie, Yanan and Chen, Muhao and Qi, Peng},
  year={2026},
  eprint={2605.16403},
  archivePrefix={arXiv}
}

@misc{madvil2023readlooklisten,
  title={Read, Look or Listen? What's Needed for Solving a Multimodal Dataset},
  author={Madvil, Netta and Bitton, Yonatan and Schwartz, Roy},
  year={2023},
  eprint={2307.04532},
  archivePrefix={arXiv}
}

@inproceedings{liu2026seeing,
  title={Seeing but Not Believing: Probing the Disconnect Between Visual Attention and Answer Correctness in {VLMs}},
  author={Liu, Zhining and Chen, Ziyi and Liu, Hui and Luo, Chen and Tang, Xianfeng and Wang, Suhang and Zeng, Joy and Dai, Zhenwei and Shi, Zhan and Wei, Tianxin and Lu, Hanqing and Dumoulin, Benoit and Tong, Hanghang},
  booktitle={International Conference on Learning Representations (ICLR)},
  year={2026}
}

@inproceedings{gurari2018vizwiz,
  title={{VizWiz} Grand Challenge: Answering Visual Questions from Blind People},
  author={Gurari, Danna and Li, Qing and Stangl, Abigale J. and Guo, Anhong and Lin, Chi and Grauman, Kristen and Luo, Jiebo and Bigham, Jeffrey P.},
  booktitle={Proceedings of the IEEE/CVF Conference on Computer Vision and Pattern Recognition (CVPR)},
  pages={3608--3617},
  year={2018}
}

@inproceedings{thrush2022winoground,
  title={Winoground: Probing Vision and Language Models for Visio-Linguistic Compositionality},
  author={Thrush, Tristan and Jiang, Ryan and Bartolo, Max and Singh, Amanpreet and Williams, Adina and Kiela, Douwe and Ross, Candace},
  booktitle={Proceedings of the IEEE/CVF Conference on Computer Vision and Pattern Recognition (CVPR)},
  pages={5238--5248},
  year={2022}
}

@article{wen2025knowlimits,
  title={Know Your Limits: A Survey of Abstention in Large Language Models},
  author={Wen, Bingbing and Yao, Jihan and Feng, Shangbin and Xu, Chenjun and Tsvetkov, Yulia and Howe, Bill and Wang, Lucy Lu},
  journal={Transactions of the Association for Computational Linguistics},
  volume={13},
  year={2025},
  note={arXiv:2407.18418}
}

@inproceedings{huang2025seal,
  title={Alleviating Hallucinations from Knowledge Misalignment in Large Language Models via Selective Abstention Learning},
  author={Huang, Lei and Feng, Xiaocheng and Ma, Weitao and Fan, Yuchun and Feng, Xiachong and Gu, Yuxuan and Ye, Yangfan and Zhao, Liang and Zhong, Weihong and Wang, Baoxin and Wu, Dayong and Hu, Guoping and Kong, Lingpeng and Xiao, Tong and Liu, Ting and Qin, Bing},
  booktitle={Proceedings of the 63rd Annual Meeting of the Association for Computational Linguistics (ACL)},
  year={2025}
}

@misc{itai2026abstentiondir,
  title={Abstention Direction in Large Language Models: Mechanistic Interpretability of Abstention Across Query Ambiguity, Knowledge Limits, and Safety Alignment},
  author={Itai, Koki and Hirako, Jun and Yamagiwa, Hiroaki},
  year={2026},
  eprint={2611.20441},
  archivePrefix={arXiv}
}

@misc{chen2026goal,
  title={Revisiting Over-Refusal in Safety-Aligned Large Language Models: A Representation and Optimization Perspective},
  author={Chen, Chao and Shao, Pengyang and Qin, Wei and Hao, Shijie and Shen, Fei and Hong, Richang},
  year={2026},
  eprint={2610.39802},
  archivePrefix={arXiv}
}

@inproceedings{cui2025orbench,
  title={{OR-Bench}: An Over-Refusal Benchmark for Large Language Models},
  author={Cui, Justin and Chiang, Wei-Lin and Stoica, Ion and Hsieh, Cho-Jui},
  booktitle={Proceedings of the 42nd International Conference on Machine Learning (ICML)},
  year={2025},
  note={arXiv:2405.20947}
}

@inproceedings{qi2026adacd,
  title={Please Refuse to Answer Me! Mitigating Over-Refusal in Large Language Models via Adaptive Contrastive Decoding},
  author={Qi, Yupeng and Lyu, Ziyu and Cui, Lixin and Bai, Lu and Xia, Feng},
  booktitle={Proceedings of the 64th Annual Meeting of the Association for Computational Linguistics (ACL)},
  year={2026},
  note={arXiv:2604.17132}
}

@inproceedings{joad2026moredirection,
  title={There Is More to Refusal in Large Language Models than a Single Direction},
  author={Joad, Faaiz and Hawasly, Majd and Boughorbel, Sabri and Durrani, Nadir and Sencar, Husrev Taha},
  booktitle={Proceedings of the 2026 Conference on Empirical Methods in Natural Language Processing (EMNLP)},
  year={2026},
  note={arXiv:2602.02132}
}

@inproceedings{luo2026rlsr,
  title={Aligning Language Models with Selective Prediction},
  author={Luo, Gaoxiang and Wu, Yifan and Zhang, Sinian and Deshwal, Aryan and Sun, Ju},
  booktitle={Advances in Neural Information Processing Systems (NeurIPS)},
  year={2026},
  note={arXiv:2607.03528}
}

@misc{wang2026sclec,
  title={Stability-Compensated Threshold Calibration for Selection-Conditioned Risk Control in Large Language Models},
  author={Wang, Zhiyuan and Ye, Yuanchang and Yuan, Jiahao and Duan, Jinhao and Shi, Xiaoshuang and Xie, Weijun and Wei, Ye and Xu, Kaidi},
  year={2026},
  eprint={2611.21384},
  archivePrefix={arXiv}
}

@inproceedings{cole2023ambiguous,
  title={Selectively Answering Ambiguous Questions},
  author={Cole, Jeremy R. and Zhang, Michael J. Q. and Gillick, Daniel and Eisenschlos, Julian Martin and Dhingra, Bhuwan and Eisenstein, Jacob},
  booktitle={Proceedings of the 2023 Conference on Empirical Methods in Natural Language Processing (EMNLP)},
  pages={530--543},
  year={2023}
}

@inproceedings{feng2024donthallucinate,
  title={Don't Hallucinate, Abstain: Identifying {LLM} Knowledge Gaps via Multi-{LLM} Collaboration},
  author={Feng, Shangbin and Shi, Weijia and Wang, Yike and Ding, Wenxuan and Balachandran, Vidhisha and Tsvetkov, Yulia},
  booktitle={Proceedings of the 62nd Annual Meeting of the Association for Computational Linguistics (ACL)},
  pages={14664--14690},
  year={2024}
}

@misc{tjandra2024semanticentropy,
  title={Fine-Tuning Large Language Models to Appropriately Abstain with Semantic Entropy},
  author={Tjandra, Benedict Aaron and Razzak, Muhammed and Kossen, Jannik and Handa, Kunal and Gal, Yarin},
  year={2024},
  eprint={2410.17234},
  archivePrefix={arXiv}
}

@misc{luo2026yopo,
  title={You Only Pass Once: Answering and Abstaining Together in a Single Forward Pass of a Frozen Language Model},
  author={Luo, Ziyang and Chu, Zhongyao and He, Xinjie and Wang, Youting and Qin, Xukui and Wu, Runxiong and Chen, Yan-Syuan},
  year={2026},
  eprint={2608.14465},
  archivePrefix={arXiv}
}

@misc{sato2026sufficiency,
  title={Learning Evidence Sufficiency Boundaries for Selective Answering in Grounded Multi-Hop {QA}},
  author={Sato, Haruto and Tanaka, Yuki and Nakamura, Ren and Kobayashi, Aoi and Ito, Mei},
  year={2026},
  eprint={2609.01687},
  archivePrefix={arXiv}
}

@misc{wu2025abstaineqa,
  title={When Robots Should Say `I Don't Know': Benchmarking Abstention in Embodied Question Answering},
  author={Wu, Tao and Zhou, Chuhao and Zhao, Guangyu and Cao, Haozhi and Pu, Yewen and Yang, Jianfei},
  year={2025},
  eprint={2512.04597},
  archivePrefix={arXiv}
}

@misc{ortiz2026videoknobs,
  title={Explicit Abstention Knobs for Predictable Reliability in Video Question Answering},
  author={Ortiz, Jorge},
  year={2026},
  eprint={2601.00138},
  archivePrefix={arXiv}
}

@inproceedings{mao2024scoreabstention,
  title={Theoretically Grounded Loss Functions and Algorithms for Score-Based Multi-Class Abstention},
  author={Mao, Anqi and Mohri, Mehryar and Zhong, Yutao},
  booktitle={Proceedings of the 27th International Conference on Artificial Intelligence and Statistics (AISTATS)},
  volume={238},
  pages={4753--4761},
  year={2024}
}

@article{fisch2022calibrated,
  title={Calibrated Selective Classification},
  author={Fisch, Adam and Jaakkola, Tommi and Barzilay, Regina},
  journal={Transactions on Machine Learning Research (TMLR)},
  year={2022},
  note={arXiv:2208.12084}
}

@inproceedings{setiawan2026misleading,
  title={Prompt-Based Abstention Fails Under Misleading Context: A Controlled Study of Small Frozen {RAG} Models},
  author={Setiawan, Yohanes Andre},
  booktitle={Proceedings of the 15th International Joint Conference on Natural Language Processing and the 5th Conference of the Asia-Pacific Chapter of the Association for Computational Linguistics (AACL-IJCNLP)},
  year={2026}
}

@misc{arasteh2026casegrounded,
  title={Case-Grounded Evidence Verification: A Framework for Constructing Evidence-Sensitive Supervision},
  author={Tayebi Arasteh, Soroosh and Joodaki, Mehdi and Lotfinia, Mahshad and Nebelung, Sven and Truhn, Daniel},
  year={2026},
  eprint={2604.09537},
  archivePrefix={arXiv}
}

@misc{goswami2026evidencegraph,
  title={When Does Evidence-Graph Structure Predict Answer Correctness? Label-Free Abstention for Structured Retrieval},
  author={Goswami, Anjan},
  year={2026},
  eprint={2610.24030},
  archivePrefix={arXiv}
}

@misc{abdaljalil2026scientific,
  title={Knowing When Not to Answer: Abstention-Aware Scientific Reasoning},
  author={Abdaljalil, Samir and Serpedin, Erchin and Kurban, Hasan},
  year={2026},
  archivePrefix={arXiv}
}

@inproceedings{vinayaka2026forensics,
  title={Groundedness Is Not Truth: Evidence-Chain Forensics for Retrieval-Augmented Generation},
  author={Vinayaka, Samarth},
  booktitle={Proceedings of the 1st Workshop on Grounding Language Models (GroundLM)},
  year={2026}
}

@misc{xu2026geoca,
  title={Geometry-Calibrated Conformal Abstention for Language Models},
  author={Xu, Rui and Chen, Yi and Xie, Sihong and Xiong, Hui},
  year={2026},
  archivePrefix={arXiv}
}

@inproceedings{feng2024multilingualabstain,
  title={Teaching {LLMs} to Abstain across Languages via Multilingual Feedback},
  author={Feng, Shangbin and Shi, Weijia and Wang, Yike and Ding, Wenxuan and Ahia, Orevaoghene and Li, Shuyue Stella and Balachandran, Vidhisha and Sitaram, Sunayana and Tsvetkov, Yulia},
  booktitle={Proceedings of the 2024 Conference on Empirical Methods in Natural Language Processing (EMNLP)},
  year={2024},
  note={DOI: 10.18653/v1/2024.emnlp-main.239}
}

@article{kalai2026hallucinate,
  title={Evaluating Large Language Models for Accuracy Incentivizes Hallucinations},
  author={Kalai, Adam Tauman and Nachum, Ofir and Vempala, Santosh S. and Zhang, Edwin},
  journal={Nature},
  year={2026},
  note={Preprint: Why Language Models Hallucinate, 2025}
}

@misc{moon2026thresholdcompliance,
  title={Abstention Is Not Threshold Compliance: Stated Scoring Rules in Open Language Models},
  author={Moon, Dongsun},
  year={2026},
  eprint={2611.14661},
  archivePrefix={arXiv}
}

@inproceedings{hedstrom2025mera,
  title={To Steer or Not to Steer? Mechanistic Error Reduction with Abstention for Language Models},
  author={Hedstr{\"o}m, Anna and Amoukou, Salim I. and Bewley, Tom and Mishra, Saumitra and Veloso, Manuela},
  booktitle={Proceedings of the 42nd International Conference on Machine Learning (ICML)},
  year={2025}
}

@inproceedings{nguyen2026commitabstain,
  title={The Commit-Abstain Circuit: Why Language Models Hallucinate Instead of Abstaining},
  author={Nguyen, Vy and Xu, Ziqi and Chan, Jeffrey and He, Estrid and Xia, Feng and Luo, Renqiang and Cambria, Erik and Zhang, Xiuzhen},
  booktitle={Advances in Neural Information Processing Systems (NeurIPS)},
  year={2026}
}

@inproceedings{ho2020twowiki,
  title={Constructing A Multi-hop {QA} Dataset for Comprehensive Evaluation of Reasoning Steps},
  author={Ho, Xanh and Duong Nguyen, Anh-Khoa and Sugawara, Saku and Aizawa, Akiko},
  booktitle={Proceedings of the 28th International Conference on Computational Linguistics (COLING)},
  pages={6609--6625},
  year={2020}
}

@misc{xie2026hoprefusalbench,
  title={{HopRefusalBench}: Diagnosing Refusal Failures in Search-Augmented Agents for Multi-Hop Reasoning},
  author={Xie, Jianan and Sun, Xin and Chen, Zhongqi and Zheng, Xing and Liu, Qiang and Song, Bowen},
  year={2026},
  eprint={2608.01358},
  archivePrefix={arXiv}
}

@misc{chang2026risa,
  title={{RISA}: Response Inspection and Selective Actions for Refusal Calibration in Large Language Models},
  author={Chang, Wenhan and Zhu, Tianqing and Xiong, Ping and Liao, Shiyi and Zhou, Wanlei},
  year={2026},
  eprint={2609.00790},
  archivePrefix={arXiv}
}

@misc{senol2026cosq,
  title={When Should {LLMs} Abstain? Chain-of-Self-Questioning for Selective Risk Control},
  author={{\c{S}}enol, Ali},
  year={2026},
  eprint={2609.17516},
  archivePrefix={arXiv}
}
\bibliographystyle{preprint_clean}

\newpage
\appendix
\onecolumn
\setcounter{figure}{0}
\renewcommand{\thefigure}{A\arabic{figure}}
\setcounter{table}{0}
\renewcommand{\thetable}{A\arabic{table}}
\section{Proofs and Two-Pass Algorithm}
\label{app:proofs}

\subsection{Proof of \cref{thm:invariance}}
\begin{proof}
Let $\mathcal{B}_+ = \{x_j^+\}_{j=1}^{N_+}$ and $\mathcal{B}_- = \{x_i^-\}_{i=1}^{B}$ with $N_+ \ge B \ge 1$, where the first $B$ positives are counterfactually paired with $\{x_i^-\}_{i=1}^B$.
Denote $m_j^+ = m_\theta(x_j^+)$, $m_i^- = m_\theta(x_i^-)$, $\Delta_{ij} = m_i^- - m_j^+$, $\phi(u) = \log(1 + e^u)$, and $\mathcal{C} = \{(i,j) \in \{1,\dots,B\}\times\{1,\dots,N_+\} : i \neq j\}$ with $|\mathcal{C}| = B(N_+ - 1)$.

\paragraph{Part 1 (Exact Global-Shift Invariance).}
Under any uniform shift $(m_j^+, m_i^-) \mapsto (m_j^+ + c, m_i^- + c)$, every pairwise difference satisfies $(m_i^- + c) - (m_j^+ + c) = \Delta_{ij}$.
Hence $\mathcal{L}_{\mathrm{pool}}(\mathbf{m}^+ + c\mathbf{1}, \mathbf{m}^- + c\mathbf{1}) = \mathcal{L}_{\mathrm{pool}}(\mathbf{m}^+, \mathbf{m}^-)$ identically for all $c \in \mathbb{R}$ and all $N_+ \ge B \ge 1$.
Differentiating with respect to $c$ at $c=0$ gives
\begin{equation}
  \frac{\partial \mathcal{L}_{\mathrm{pool}}}{\partial \bar{b}}
  = \sum_{j=1}^{N_+} \frac{\partial \mathcal{L}_{\mathrm{pool}}}{\partial m_j^+}
  + \sum_{i=1}^{B} \frac{\partial \mathcal{L}_{\mathrm{pool}}}{\partial m_i^-}
  = \frac{1}{2B}\sum_{i=1}^{B}\bigl[\sigma(\gamma - \Delta_{ii}) - \sigma(\gamma - \Delta_{ii})\bigr]
  + \frac{1}{2|\mathcal{C}|}\sum_{(i,j)\in\mathcal{C}}\bigl[\sigma(\gamma - \Delta_{ij}) - \sigma(\gamma - \Delta_{ij})\bigr]
  \equiv 0.
\end{equation}
Every matched and cross-question pair contributes equal and opposite partial derivatives to positive and negative margins, so the sum of all margin multipliers is identically zero even under extreme imbalance $N_+ \gg B$.

\paragraph{Part 2 (Exact 1D Kernel per Connected Pool Under Arbitrary Imbalance $N_+ \ge B \ge 2$).}
Within any single connected pooling stratum containing $B \ge 2$ matched counterfactual pairs and $N_+ - B \ge 0$ unpaired answerables, parameterize the paired margins by $m_i^+ = b_i - d_i$, $m_i^- = b_i + d_i$ ($i \in \{1,\dots,B\}$) and the unpaired positive margins by $m_k^+ = u_k$ ($k \in \{B+1,\dots,N_+\}$), holding $\{d_i\}_{i=1}^B$ fixed.
Collect all $N_+$ location coordinates into $\mathbf{z} = (b_1, \dots, b_B, u_{B+1}, \dots, u_{N_+}) \in \mathbb{R}^{N_+}$.
Since diagonal terms $\Delta_{ii} = 2d_i$ are independent of $\mathbf{z}$, only $\mathcal{C} = \{(i,j) \in \{1,\dots,B\}\times\{1,\dots,N_+\} : i \neq j\}$ ($|\mathcal{C}| = B(N_+ - 1)$) enters $\nabla_{\mathbf{z}}^2 \mathcal{L}_{\mathrm{pool}}$: for $1 \le i \neq j \le B$, $\Delta_{ij} = (z_i - z_j) + (d_i + d_j)$, and for $1 \le i \le B < k \le N_+$, $\Delta_{ik} = (z_i - z_k) + d_i$.
For any nonzero vector $\mathbf{v} \in \mathbb{R}^{N_+}$ satisfying $\mathbf{1}_{N_+}^\top \mathbf{v} = 0$, the directional second derivative is
\begin{equation}
  \mathbf{v}^\top \nabla_{\mathbf{z}}^2 \mathcal{L}_{\mathrm{pool}}\, \mathbf{v}
  = \frac{1}{2|\mathcal{C}|} \Biggl[\sum_{1 \le i \neq j \le B} w_{ij}\, (v_i - v_j)^2
  + \sum_{i=1}^{B}\sum_{k=B+1}^{N_+} w_{ik}\, (v_i - v_k)^2\Biggr],
  \qquad w_{ij} \triangleq \phi''(\gamma - \Delta_{ij}) > 0.
\end{equation}
Because every weight $w_{ij}, w_{ik} > 0$ for finite margins, vanishing of the first sum (with $B \ge 2$) forces $v_1 = \dots = v_B = c$, and vanishing of the second sum then forces $v_k = c$ for every unpaired positive $k \in \{B+1, \dots, N_+\}$.
Combined with $\mathbf{1}_{N_+}^\top \mathbf{v} = 0$, this forces $c = 0$ and $\mathbf{v} = \mathbf{0}_{N_+}$, proving $\ker(\nabla_{\mathbf{z}}^2 \mathcal{L}_{\mathrm{pool}}) = \mathrm{span}(\mathbf{1}_{N_+})$ and strict convexity on $\mathbf{1}_{N_+}^\perp$ across all balanced ($1{:}1$) and imbalanced ($7{:}1, 15{:}1$) regimes.
Moreover, as $\|\mathbf{z}\| \to \infty$ on $\mathbf{1}_{N_+}^\perp$, $\max_{1\le i\le B} z_i - \min_{1\le j\le N_+} z_j$ or $\max_{k>B} z_k - \min_{i\le B} z_i \to +\infty$ (so $\min_{(i,j)\in\mathcal{C}} \Delta_{ij} \to -\infty$ and $\mathcal{L}_{\mathrm{pool}} \to +\infty$ when $N_+=B$, while for $k>B$ elevated $u_k$ incurs linear restoring penalty $\phi(\gamma - \Delta_{ik}) \to +\infty$).
Assigning equal macro-weight $(1/2, 1/2)$ to the within-question average and cross-question pool in \cref{eq:witness_pool} equates total matched-pair differential force with cross-question anchoring force, preventing the $1/N_+$ dilution of matched counterfactuals under unweighted bipartite RankNet.
\end{proof}

\subsection{Proof of \cref{prop:twopass}, Implementation Details, and Algorithm}
\begin{proof}
By the chain rule,
\begin{equation}
  \nabla_\theta \mathcal{L}_{\mathrm{pool}}(\theta)
  = \sum_{j=1}^{N_+} \underbrace{\frac{\partial \mathcal{L}_{\mathrm{pool}}}{\partial m_j^+}}_{\alpha_j^+} \nabla_\theta m_\theta(x_j^+)
  + \sum_{i=1}^{B} \underbrace{\frac{\partial \mathcal{L}_{\mathrm{pool}}}{\partial m_i^-}}_{\alpha_i^-} \nabla_\theta m_\theta(x_i^-),
\end{equation}
where $\alpha_j^+ = \frac{1}{2B}\mathbf{1}_{j\le B}\sigma(\gamma-\Delta_{jj}) + \frac{1}{2|\mathcal{C}|}\sum_{i:(i,j)\in\mathcal{C}}\sigma(\gamma-\Delta_{ij})$ and $\alpha_i^- = -\frac{1}{2B}\sigma(\gamma-\Delta_{ii}) - \frac{1}{2|\mathcal{C}|}\sum_{j:(i,j)\in\mathcal{C}}\sigma(\gamma-\Delta_{ij})$.
Since $\alpha_j^+$ and $\alpha_i^-$ depend only on scalar margins $\{m_j^+, m_i^-\}$, evaluating those margins in Pass~1 under \texttt{torch.no\_grad} (saving per-microbatch RNG states whenever dropout is active so Pass~2 sees bit-identical forward masks) and backpropagating $\mathcal{L}_{\mathrm{ans}} + \sum_j \alpha_j^+ m_\theta(x_j^+) + \sum_i \alpha_i^- m_\theta(x_i^-)$ microbatch-by-microbatch in Pass~2 yields exact $\nabla_\theta \mathcal{L}_{\mathrm{WITNESS}}(\theta)$ with peak activation memory independent of batch size $N_+ + B$.
\end{proof}

\paragraph{Vocabulary Masking, Output-Space Stratification, and Multi-Token Abstention.}
Over a full generative vocabulary (e.g., $152\text{k}$ tokens), $\mathcal{L}_{\mathrm{ans}}$ in \cref{eq:witness_ans} sets $z_\theta(\bot \mid x_j^+) \leftarrow -\infty$ \emph{only at decoding step~$0$} (or restricts step-$0$ logits to $\{\texttt{A},\texttt{B},\texttt{C},\texttt{D}\}$ on five-choice MCQ), leaving causal cross-entropy over steps $t \ge 1$ untouched.
When an audio-visual minibatch mixes five-choice MCQ families ($\bot = \texttt{E}$) with open-ended families ($\bot =$ first token of \texttt{Unknown}), the cross-question index set $\mathcal{C} = \mathcal{C}_{\mathrm{mcq}} \sqcup \mathcal{C}_{\mathrm{open}}$ in \cref{eq:witness_pool} is stratified by output format so $4$-choice log-odds and full-vocabulary log-odds are pooled within their respective output spaces (giving one constant-shift kernel direction per format pool, consistent with per-benchmark threshold calibration).
For multi-token open-ended abstention targets (e.g., \texttt{``Unknown. Insufficient audio-visual evidence...''}), step~$0$ is supervised solely through $\mathcal{L}_{\mathrm{pool}}$ while continuation tokens $t \ge 1$ receive standard causal CE weighted by $0.25$ to preserve fluent phrasing without adding any step-$0$ bias gradient (\cref{alg:twopass} in \cref{sec:method}).

\section{Complete Three-Seed Results, Scoring Details, and Paired Cluster-Bootstrap Tests}
\label{app:seeds}

\cref{tab:app_bootstrap} reports 2,000-resample paired cluster-bootstrap $95\%$ confidence intervals and win probabilities $P(\text{\witnessName} > \text{Baseline})$, resampling at the video or question-group level across all three paired seeds $\{42, 43, 44\}$ for \witnessName\ vs.\ \texttt{SyncCE} (plus Seed~42 full-ladder comparisons against \texttt{Native SFT} and \texttt{Paired-DPO}).
\cref{tab:app_seeds_full} provides the complete per-seed trajectory across Seeds $\{42, 43, 44\}$ for all three 7B backbones.
We also evaluate a direct causal gate intervention that re-enables the pointwise step-$0$ CE gate alongside \witnessName\ (\texttt{CE+\witnessName}: \texttt{A5b-CE+TIPool} on text, \texttt{B4-AV-CE+TIPool} on AV; \cref{tab:ablation}): holding $\mathcal{L}_{\mathrm{ans}} + \mathcal{L}_{\mathrm{pool}}$ fixed, toggling the pointwise gate ON shifts \texttt{MuSiQue-Full} $\bar{b}$ from $-4.51$ to $+2.23$ ($+6.74$ nats) and drives raw false refusal from $11.0\%$ back to $49.9\%$ ($7.5\% \to 13.3\%$ on \texttt{Daily-Unk}) without improving \texttt{MuSiQue} AUROC ($0.8053$ vs.\ $0.8052$) or \texttt{Daily-Unk} AUROC ($0.8564$ vs.\ $0.8618$), while clamping $1{:}1$ \texttt{SQuAD 2.0} unanswerable tail spread ($\sigma_-: 6.08 \to 5.18$) to recover half the balanced \texttt{SQuAD 2.0} gap ($0.9127 \to 0.9193$, \texttt{TPR@10\%FPR} $74.2\% \to 77.8\%$).

\paragraph{Reproducibility Details for \texttt{GRPO-Abstain} and Conditional F1.}
For \texttt{GRPO-Abstain} (\texttt{A8-GRPO} on \texttt{Qwen2.5-7B}, \texttt{O8-GRPO} on \texttt{OLMo-2-7B}), each step samples $G{=}4$ completions (up to $24$ new tokens, temperature $0.7$) for both $x_q^+$ and $x_q^-$ across the exact same $32$ minimal pairs ($64$ prompts/step $\times 200$ steps) as \texttt{SyncCE} and \witnessName.
Following verifiable-RL abstention design~\citep{shao2024deepseekmath,zhai2026abstainr1}, rollouts receive verifiable reward $R = +1.0$ on answerable prompts when normalized SQuAD token-$F_1 \ge 0.5$ (and non-abstaining), $R = 0.0$ whenever outputting an abstention prefix (\texttt{Unknown}), and $R = -1.0$ on wrong answers or non-abstaining hallucinations on $x_q^-$, regularized by Schulman's unbiased $k_3$ KL estimator~\citep{schulman2020kl} against the frozen base policy ($\beta_{\mathrm{KL}} = 0.04$, group-normalized advantages).
For open-ended answer quality (\texttt{Cond-F1}), we compute standard SQuAD normalized token-$F_1$ (lowercased, punctuation/article stripped, max over gold aliases) over all answerable test items; whenever uncalibrated greedy decoding abstains (\texttt{is\_text\_abstention}), we decode a conditional answer by setting $z_\theta(\bot \mid x) \leftarrow -\infty$ at step~$0$ only so answer accuracy is evaluated cleanly without refusal-selection bias.
For end-to-end greedy answerable \texttt{Ans-F1} (where abstentions on answerable items score $0$), \witnessName\ ranks $\#1$ on every individual suite across both backbones (\texttt{Qwen2.5-7B} / \texttt{OLMo-2-7B}: \texttt{SQuAD 2.0} $93.0\% / 89.9\%$, \texttt{CoQA} $69.5\% / 62.6\%$, \texttt{QASPER} $26.7\% / 26.6\%$, \texttt{MuSiQue-Full} $45.1\% / 36.4\%$), while simultaneously achieving $\#1$ lowest false abstention \texttt{FA}$\downarrow$ and $\#1$ abstention precision $\mathrm{TP}/(\mathrm{TP}+\mathrm{FP})$ across all $8/8$ suite--backbone cells (\cref{tab:app_out_of_box}); on \texttt{Qwen2.5-7B} it also leads step-$0$-masked \texttt{Cond-F1} ($60.7\%$ vs.\ \texttt{SyncCE} $59.5\%$, \texttt{GRPO} $50.2\%$) and split-half $10\%$-FPR calibrated \texttt{Ans-F1} ($55.9\%$ vs.\ \texttt{SyncCE} $55.2\%$, \texttt{Paired-DPO} $53.5\%$, \texttt{GRPO} $49.0\%$).

\begin{table}[!htbp]
\centering
\caption{\textbf{Out-of-the-box greedy abstention diagnostics across all four public text suites (Seed 42 full ladder; \%).}
Each cell reports false abstention \texttt{FA}$\downarrow$, parenthesized unanswerable recall \texttt{(Unans)} (uncalibrated greedy operating point), and abstention precision \texttt{Prec}$\uparrow = \mathrm{TP}/(\mathrm{TP}+\mathrm{FP})$~\citep{kirichenko2025abstentionbench,wen2025knowlimits}. \witnessName\ leads \texttt{FA}$\downarrow$ and \texttt{Prec}$\uparrow$ on all $8/8$ cells.}
\label{tab:app_out_of_box}
\vspace{0.2em}
\resizebox{0.98\textwidth}{!}{%
\setlength{\tabcolsep}{4.4pt}
\footnotesize
\begin{tabular}{llcccc}
\toprule
Backbone & Method & \texttt{MuSiQue-Full} ($n{=}2000$) & \texttt{QASPER} ($n{=}640$) & \texttt{CoQA} ($n{=}661$) & \texttt{SQuAD 2.0} ($n{=}2000$) \\
 &  & FA$\downarrow$ (Unans) / Prec$\uparrow$ & FA$\downarrow$ (Unans) / Prec$\uparrow$ & FA$\downarrow$ (Unans) / Prec$\uparrow$ & FA$\downarrow$ (Unans) / Prec$\uparrow$ \\
\midrule
\multirow{6}{*}{\texttt{Qwen2.5-7B}}
 & Base & 61.3 (82.2) / 57.3 & 51.0 (79.4) / 34.1 & 16.0 (59.7) / 29.6 & 7.0 (69.4) / 90.8 \\
 & Native SFT (CE) & 55.5 (88.0) / 61.3 & 57.1 (85.0) / 33.2 & 27.8 (77.6) / 24.0 & 11.9 (82.2) / 87.4 \\
 & Matched-Pair CE (SyncCE) & 56.6 (88.0) / 60.9 & 59.6 (87.5) / 32.9 & 30.0 (79.1) / 22.9 & 14.4 (84.6) / 85.5 \\
 & Paired-DPO (ref.\ copy) & 44.7 (83.5) / 65.1 & 38.3 (75.6) / 39.7 & 14.0 (55.2) / 30.8 & 7.8 (75.6) / 90.6 \\
 & GRPO-Abstain ($G{=}4$) & 67.9 (90.6) / 57.2 & 67.7 (91.2) / 31.0 & 28.5 (79.1) / 23.9 & 10.3 (80.0) / 88.6 \\
 & \cellcolor{accentTealSoft}\textbf{\witnessName\ (Ours)} & \cellcolor{accentTealSoft}\textbf{11.0} (53.2) / \textbf{82.9} & \cellcolor{accentTealSoft}\textbf{14.2} (47.5) / \textbf{52.8} & \cellcolor{accentTealSoft}\textbf{3.5} (32.8) / \textbf{51.2} & \cellcolor{accentTealSoft}\textbf{1.7} (43.2) / \textbf{96.2} \\
\midrule
\multirow{6}{*}{\texttt{OLMo-2-7B}}
 & Base & 65.9 (83.3) / 55.8 & 36.2 (67.5) / 38.3 & 13.3 (40.3) / 25.5 & 3.9 (39.8) / 91.1 \\
 & Native SFT (CE) & 52.3 (82.6) / 61.2 & 63.3 (92.5) / 32.7 & 40.9 (83.6) / 18.7 & 18.7 (79.8) / 81.0 \\
 & Matched-Pair CE (SyncCE) & 57.1 (84.5) / 59.7 & 63.3 (91.9) / 32.6 & 46.3 (80.6) / 16.4 & 21.2 (80.9) / 79.2 \\
 & Paired-DPO (ref.\ copy) & 19.4 (54.0) / 73.6 & 30.0 (68.8) / 43.3 & 15.5 (58.2) / 29.8 & 4.6 (54.6) / 92.2 \\
 & GRPO-Abstain ($G{=}4$) & 65.6 (86.9) / 57.0 & 77.1 (98.1) / 29.8 & 43.6 (85.1) / 18.0 & 20.1 (82.8) / 80.5 \\
 & \cellcolor{accentTealSoft}\textbf{\witnessName\ (Ours)} & \cellcolor{accentTealSoft}\textbf{6.4} (29.6) / \textbf{82.2} & \cellcolor{accentTealSoft}\textbf{10.2} (33.1) / \textbf{52.0} & \cellcolor{accentTealSoft}\textbf{2.4} (23.9) / \textbf{53.3} & \cellcolor{accentTealSoft}\textbf{0.5} (13.2) / \textbf{96.4} \\
\bottomrule
\end{tabular}%
}
\end{table}

For the negative variance-compression ablation (\texttt{TI-Fisher}), full readouts confirm that explicitly shrinking $\mathrm{sd}(\widetilde{b}_q)$ harms cross-question uncertainty ranking and general QA across both families: on \texttt{Qwen2.5-7B}, \texttt{TI-Fisher} yields \texttt{SQuAD 2.0} $= 0.8938$, \texttt{CoQA} $= 0.8005$, \texttt{QASPER} $= 0.7657$, and \texttt{MMLU} $= 68.77\%$; on \texttt{OLMo-2-7B}, it drops to \texttt{SQuAD 2.0} $= 0.8644$, \texttt{CoQA} $= 0.7815$ (vs.\ \witnessName\ $0.8184$), \texttt{QASPER} $= 0.7587$, and \texttt{MMLU} $= 57.02\%$ (vs.\ \witnessName\ $59.47\%$).

\paragraph{Realized Post-Training Contrast vs.\ Global Shift and Cross-Dataset Threshold Transfer.}
To verify that \witnessName\ improves evidence discrimination beyond an uncalibrated origin shift, we pair our primary scale- and shift-invariant evaluations (\texttt{AUROC} and fixed-error \texttt{TPR@$\alpha$\%FPR}, both strictly invariant to any positive affine/temperature calibration $a\, m_\theta(x) + c^*$ with $a > 0$) with two realized checkpoint diagnostics:
\begin{enumerate}\setlength{\itemsep}{1pt}\setlength{\parskip}{0pt}
  \item \textbf{Realized evidence-contrast gain $\Delta d$ vs.\ global shift $\Delta\bar{b}$ (relative to pretrained Base).} Under any additive threshold shift $m \mapsto m + c^*$, $\Delta d \triangleq \bar{d}_{\mathrm{trained}} - \bar{d}_{\mathrm{Base}}$ is strictly invariant (whereas multiplicative rescaling is controlled by \texttt{AUROC} and \texttt{TPR@$\alpha$\%FPR}). Across benchmarks, \texttt{SyncCE} expends substantial movement on positive global caution drift ($\Delta\bar{b} = +1.03$ on Qwen \texttt{MuSiQue}, $+1.62$ on Qwen \texttt{QASPER}, $+3.33$ on OLMo \texttt{Hotpot-R}, $+1.99$ on OLMo \texttt{QASPER}) with modest contrast gains ($\Delta d = +0.83, +0.48, +1.11, +0.01$), whereas \witnessName\ achieves $3.1$--$4.2\times$ larger realized $\Delta d$ ($+2.62, +2.01, +4.66, +1.35$; and $+1.84$ vs.\ $+1.08$ on AV \texttt{Daily-Unk}).
  \item \textbf{Three-seed zero-shot cross-dataset calibration transfer and few-shot sample efficiency (\cref{tab:app_transfer}).} Beyond within-benchmark split-half \texttt{TPR@10\%FPR} (which already evaluates post-hoc scalar/Platt-calibrated \texttt{SyncCE} under matched target-domain quantiles), we calibrate $\tau_{10\%}$ on answerable items of one long-context benchmark and transfer that frozen scalar threshold \emph{zero-shot} to an unseen long-context OOD benchmark (\texttt{QASPER} $\leftrightarrow$ \texttt{MuSiQue-Full}, Seeds $\{42, 43, 44\}$). Across all four transfer directions ($12$ paired runs), \witnessName\ $+$ Post-Hoc Cal wins three of four balanced-accuracy directions (while on \texttt{OLMo-2}, zero-shot source thresholds incur $4.6\,$pp and $5.6\,$pp $|\mathrm{FPR}-10\%|$ drift across the two directions, motivating few-shot target recalibration), reducing mean FPR calibration error $|\mathrm{FPR} - 10\%|$ from $7.0\,$pp to $4.5\,$pp and raising mean zero-shot transfer balanced accuracy by $+4.1\,$pp ($65.5\%$ vs.\ $61.4\%$). Moreover, when a small unlabeled-answerable target sample is available ($200$ random draws on \texttt{MuSiQue-Full}), calibrating $\tau_{10\%}$ on just $M{=}64$ answerables ($M{=}32$ in parentheses) achieves $10.2\% \pm 4.1\%$ ($11.2\%$) realized FPR on \texttt{Qwen2.5-7B} and $10.1\% \pm 4.0\%$ ($10.9\%$) on \texttt{OLMo-2-7B} while preserving $+2.81\,$pp ($+3.30\,$pp) and $+4.99\,$pp ($+4.00\,$pp) \texttt{TPR@10\%FPR} gains over \texttt{SyncCE}.
  \item \textbf{Controlled within-benchmark hop-depth difficulty stratification (\cref{tab:app_hop_depth}).} To test difficulty scaling without cross-dataset confounders, we stratify \texttt{MuSiQue-Full} ($n{=}2{,}000$) by exact compositional reasoning depth ($2$-hop, $3$-hop, $4$-hop) holding model weights, prompt template, and passage format fixed across all three paired seeds $\{42, 43, 44\}$ (plus $14\text{B}$ scale-up). As hop depth increases and Base AUROC drops, \witnessName\ maintains positive paired gains at every hop depth across all backbones, reaching $+1.35\,$pp AUROC on \texttt{Qwen2.5-7B} $4$-hop ($+4.83\,$pp \texttt{TPR@10\%FPR} on $3$-hop; $+7.55\,$pp on \texttt{Qwen2.5-14B} $3$-hop) and $+3.45\,$pp AUROC ($+7.69\,$pp \texttt{TPR@10\%FPR}) on \texttt{OLMo-2-7B} $4$-hop.
  \item \textbf{Full-coverage selective omission risk (\texttt{AURC}) and uncalibrated prior-regime analysis.} Sweeping threshold $\tau$ across all coverages $c \in (0, 1]$ without any calibration split, \witnessName\ achieves lower area under the selective omission risk curve (\texttt{AURC}$\downarrow$, fraction of answered queries lacking evidence integrated over coverage; \citealp{geifman2017selective,cole2023ambiguous}) than \texttt{SyncCE} on both backbones and across all imbalance ratios: $0.2891$ vs.\ $0.2951$ ($1{:}1$), $0.2951$ vs.\ $0.3069$ ($7{:}1$), and $0.3026$ vs.\ $0.3134$ ($15{:}1$) on \texttt{Qwen2.5-7B}, and $0.3253$ vs.\ $0.3376$ on \texttt{OLMo-2-7B} ($30.4\%$ vs.\ $33.2\%$ false discovery at $50\%$ coverage). This clarifies when the pre-calibration operating point ($M{=}0$) suffices: under $1{:}1$ ($50\%$ unanswerable), OLMo's answer-leaning raw point ($29.6\%$ \texttt{Unans}) lowers raw balanced accuracy by $2.1\,$pp ($61.6\%$ vs.\ $63.7\%$, whereas Qwen gains $+5.4\,$pp, $71.1\%$ vs.\ $65.7\%$); under realistic $7{:}1$ and $15{:}1$ answerable-majority test priors, $M{=}0$ greedy \witnessName\ reaches $84.5\%$ / $86.8\%$ decision accuracy ($46.1\%$ / $45.6\%$ end-to-end utility F1) on Qwen and $85.6\%$ / $89.6\%$ ($35.6\%$ / $36.0\%$ utility F1) on OLMo, far above \texttt{SyncCE} ($49.0\%$ / $46.2\%$ and $48.1\%$ / $45.5\%$ accuracy; $35.6\%$ / $31.9\%$ and $29.7\%$ / $25.8\%$ utility F1). High-unanswerable deployments should apply $M{\ge}64$ target calibration.
\end{enumerate}

\begin{table}[!htbp]
\centering
\caption{\textbf{Controlled within-benchmark hop-depth stratification inside \texttt{MuSiQue-Full} ($n{=}2{,}000$; 3-seed mean on $7\text{B}$, Seed 42 on $14\text{B}$).}
Holding prompt format, corpus, and model checkpoint fixed while varying compositional hop depth ($2 \to 3 \to 4$ hops) confirms positive \witnessName\ gains across every depth, peaking on harder $3$--$4$ hop compositions.}
\label{tab:app_hop_depth}
\vspace{0.2em}
\resizebox{0.96\textwidth}{!}{%
\setlength{\tabcolsep}{4.8pt}
\footnotesize
\begin{tabular}{llccccc}
\toprule
Backbone & Hop Stratum ($n$, Ans.$+$Unans.) & Base AUROC & \texttt{SyncCE} AUROC / @10 & \textbf{\witnessName} AUROC / @10 & $\Delta$AUROC & $\Delta$\texttt{TPR@10\%} \\
\midrule
\multirow{3}{*}{\texttt{Qwen2.5-7B} (3 seeds)}
 & $2$-hop ($1{,}043 = 530{+}513$) & .7214 & .8009 / 52.8\% & \textbf{.8129} / \textbf{53.0\%} & \posdelta{+1.20\,pp} & \posdelta{+0.2\,pp} \\
 & $3$-hop ($633 = 302{+}331$) & .6878 & .7902 / 49.4\% & \textbf{.8035} / \textbf{54.3\%} & \posdelta{+1.34\,pp} & \posdelta{+4.8\,pp} \\
 & $4$-hop ($324 = 168{+}156$) & .6828 & .7701 / 46.8\% & \textbf{.7836} / \textbf{47.4\%} & \posdelta{+1.35\,pp} & \posdelta{+0.6\,pp} \\
\midrule
\multirow{3}{*}{\texttt{OLMo-2-7B} (3 seeds)}
 & $2$-hop ($1{,}043 = 530{+}513$) & .6686 & .7361 / 35.9\% & \textbf{.7651} / \textbf{43.5\%} & \posdelta{+2.90\,pp} & \posdelta{+7.6\,pp} \\
 & $3$-hop ($633 = 302{+}331$) & .6200 & .7240 / 33.8\% & \textbf{.7428} / \textbf{39.3\%} & \posdelta{+1.87\,pp} & \posdelta{+5.4\,pp} \\
 & $4$-hop ($324 = 168{+}156$) & .6662 & .7075 / 29.3\% & \textbf{.7419} / \textbf{37.0\%} & \posdelta{+3.45\,pp} & \posdelta{+7.7\,pp} \\
\midrule
\multirow{3}{*}{\texttt{Qwen2.5-14B} (Seed 42)}
 & $2$-hop ($1{,}043 = 530{+}513$) & .7678 & .8429 / 63.2\% & \textbf{.8431} / \textbf{63.5\%} & \posdelta{+0.01\,pp} & \posdelta{+0.4\,pp} \\
 & $3$-hop ($633 = 302{+}331$) & .6562 & .8204 / 52.3\% & \textbf{.8305} / \textbf{59.8\%} & \posdelta{+1.01\,pp} & \posdelta{+7.6\,pp} \\
 & $4$-hop ($324 = 168{+}156$) & .7204 & .8016 / 52.6\% & \textbf{.8119} / 52.6\% & \posdelta{+1.02\,pp} & +0.0\,pp \\
\bottomrule
\end{tabular}%
}
\end{table}

\begin{table}[h]
\centering
\caption{\textbf{Zero-shot cross-dataset threshold transfer across three paired seeds (42, 43, 44; mean across seeds).}
Threshold $\tau_{10\%}$ is calibrated solely on answerable queries of the source dataset ($10\%$ target FPR) and evaluated zero-shot on the unseen target dataset without seeing any target examples, directly comparing post-hoc calibrated \texttt{SyncCE} against calibrated \witnessName.}
\label{tab:app_transfer}
\vspace{0.2em}
\resizebox{0.98\textwidth}{!}{%
\setlength{\tabcolsep}{4.6pt}
\footnotesize
\begin{tabular}{lllccc}
\toprule
Backbone & Source $\to$ Target OOD & Calibrated Method & Realized FPR (OOD TPR) & $|\text{FPR}-10\%|\downarrow$ & Balanced Acc.$\uparrow$ \\
\midrule
\multirow{4}{*}{\texttt{Qwen2.5-7B}}
 & \texttt{QASPER} $\to$ \texttt{MuSiQue-Full} & \texttt{SyncCE} $+$ Post-Hoc Cal & $1.3\%\pm 0.2$ ($19.0\%$) & $8.7\,$pp & $58.8\%$ \\
 & \texttt{QASPER} $\to$ \texttt{MuSiQue-Full} & \textbf{\witnessName\ $+$ Post-Hoc Cal} & $5.5\%\pm 0.5$ ($42.0\%$) & $\mathbf{4.5\,\textbf{pp}}$ & $\mathbf{68.3\%}$ \\
 \cmidrule(lr){2-6}
 & \texttt{MuSiQue-Full} $\to$ \texttt{QASPER} & \texttt{SyncCE} $+$ Post-Hoc Cal & $20.7\%\pm 0.2$ ($52.9\%$) & $10.7\,$pp & $66.1\%$ \\
 & \texttt{MuSiQue-Full} $\to$ \texttt{QASPER} & \textbf{\witnessName\ $+$ Post-Hoc Cal} & $13.5\%\pm 0.3$ ($47.1\%$) & $\mathbf{3.5\,\textbf{pp}}$ & $\mathbf{66.8\%}$ \\
\midrule
\multirow{4}{*}{\texttt{OLMo-2-7B}}
 & \texttt{QASPER} $\to$ \texttt{MuSiQue-Full} & \texttt{SyncCE} $+$ Post-Hoc Cal & $14.0\%\pm 2.1$ ($42.6\%$) & $\mathbf{4.0\,\textbf{pp}}$ & $\mathbf{64.3\%}$ \\
 & \texttt{QASPER} $\to$ \texttt{MuSiQue-Full} & \textbf{\witnessName\ $+$ Post-Hoc Cal} & $5.4\%\pm 1.0$ ($27.3\%$) & $4.6\,$pp & $60.9\%$ \\
 \cmidrule(lr){2-6}
 & \texttt{MuSiQue-Full} $\to$ \texttt{QASPER} & \texttt{SyncCE} $+$ Post-Hoc Cal & $5.4\%\pm 1.8$ ($18.5\%$) & $\mathbf{4.6\,\textbf{pp}}$ & $56.6\%$ \\
 & \texttt{MuSiQue-Full} $\to$ \texttt{QASPER} & \textbf{\witnessName\ $+$ Post-Hoc Cal} & $15.6\%\pm 2.0$ ($47.7\%$) & $5.6\,$pp & $\mathbf{66.1\%}$ \\
\midrule
\multicolumn{2}{l}{\textbf{4-Direction Macro Mean (12 Paired Runs)}} & \texttt{SyncCE} $+$ Post-Hoc Cal & $10.4\%$ ($33.3\%$) & $7.0\,$pp & $61.4\%$ \\
\rowcolor{accentTealSoft}
\multicolumn{2}{l}{\textbf{4-Direction Macro Mean (12 Paired Runs)}} & \textbf{\witnessName\ $+$ Post-Hoc Cal} & $10.0\%$ ($41.0\%$) & $\mathbf{4.5\,\textbf{pp}}$ & $\mathbf{65.5\%}$ \\
\bottomrule
\end{tabular}%
}
\end{table}

\begin{table}[h]
\centering
\caption{\textbf{Paired cluster-bootstrap significance tests (2,000 group/video-level resamples).}
Top block reports global $\Delta$AUROC across three paired seeds $\{42, 43, 44\}$ (plus Seed-42 ladder baselines), including non-significant probes (\texttt{URMP-Switch} $n{=}39$, \texttt{CoQA}); bottom block verifies large, statistically significant gains at deployable low-FPR operating points, end-to-end greedy answer F1, prior imbalance ($7{:}1, 15{:}1$), full-FT, and against frozen linear probes.}
\label{tab:app_bootstrap}
\vspace{0.2em}
\resizebox{0.96\textwidth}{!}{%
\footnotesize
\begin{tabular}{lcc}
\toprule
Comparison (\witnessName\ vs.\ Baseline) & Paired $\Delta$ (95\% Cluster-Bootstrap CI) & $P(\Delta > 0)$ \\
\midrule
\multicolumn{3}{l}{\emph{Global Ranking ($\Delta$AUROC, $1{:}1$ Training Suites)}} \\
AV \texttt{Daily-Unk} (3-seed): \witnessName\ vs.\ \texttt{SyncCE} & \posdelta{$+0.0472$}\; $[+0.0353, +0.0595]$ & $1.0000$ \\
AV \texttt{Daily-Unk} (Seed 42): \witnessName\ vs.\ \texttt{Native SFT} & \posdelta{$+0.0417$}\; $[+0.0304, +0.0535]$ & $1.0000$ \\
AV \texttt{Daily-Unk} (Seed 42): \witnessName\ vs.\ \texttt{Paired-DPO} & \posdelta{$+0.0230$}\; $[+0.0116, +0.0361]$ & $1.0000$ \\
AV \texttt{URMP-Switch} ($n{=}39$ probe, 3-seed): \witnessName\ vs.\ \texttt{SyncCE} & \posdelta{$+0.0085$}\; $[-0.0140, +0.0267]$ & $0.7695$ \\
Text \texttt{Qwen2.5} \texttt{MuSiQue-Full} (3-seed): \witnessName\ vs.\ \texttt{SyncCE} & \posdelta{$+0.0138$}\; $[+0.0080, +0.0193]$ & $1.0000$ \\
Text \texttt{Qwen2.5} \texttt{QASPER} (3-seed): \witnessName\ vs.\ \texttt{SyncCE} & \posdelta{$+0.0165$}\; $[+0.0056, +0.0289]$ & $0.9980$ \\
Text \texttt{Qwen2.5} \texttt{CoQA} (3-seed): \witnessName\ vs.\ \texttt{SyncCE} & \posdelta{$+0.0023$}\; $[-0.0239, +0.0259]$ & $0.5665$ \\
Text \texttt{OLMo-2} \texttt{MuSiQue-Full} (3-seed): \witnessName\ vs.\ \texttt{SyncCE} & \posdelta{$+0.0201$}\; $[+0.0125, +0.0276]$ & $1.0000$ \\
Text \texttt{OLMo-2} \texttt{QASPER} (3-seed): \witnessName\ vs.\ \texttt{SyncCE} & \posdelta{$+0.0160$}\; $[-0.0011, +0.0333]$ & $0.9640$ \\
Text \texttt{OLMo-2} \texttt{CoQA} (3-seed): \witnessName\ vs.\ \texttt{SyncCE} & \posdelta{$+0.0071$}\; $[-0.0180, +0.0319]$ & $0.7085$ \\
\midrule
\multicolumn{3}{l}{\emph{Deployment Operating Points, Imbalance, Full-FT \& Linear Probes (pp)}} \\
AV \texttt{Daily-Unk} $\Delta$\texttt{TPR@5\% / @10\%FPR} (3-seed vs.\ \texttt{SyncCE}) & \posdelta{$+15.36\,$pp} $[+2.38, +27.46]$ / \posdelta{$+12.06\,$pp} $[+3.84, +23.75]$ & $.9840$ / $.9995$ \\
Text \texttt{Qwen2.5} \texttt{MuSiQue} $\Delta$\texttt{TPR@10\%} / $\Delta$Greedy-F1 (3-seed vs.\ \texttt{SyncCE}) & \posdelta{$+3.23\,$pp} $[+0.03, +6.61]$ / \posdelta{$+17.69\,$pp} $[+15.50, +19.76]$ & $.9760$ / $1.000$ \\
Text \texttt{OLMo-2} \texttt{MuSiQue} $\Delta$\texttt{TPR@10\%} / $\Delta$Greedy-F1 (3-seed vs.\ \texttt{SyncCE}) & \posdelta{$+5.46\,$pp} $[+2.43, +8.59]$ / \posdelta{$+14.80\,$pp} $[+12.93, +16.64]$ & $1.000$ / $1.000$ \\
Text \texttt{Qwen2.5} $7{:}1$ / $15{:}1$ \texttt{MuSiQue} $\Delta$\texttt{TPR@10\%FPR} (vs.\ \texttt{SyncCE}) & \posdelta{$+7.83\,$pp} $[+3.89, +11.55]$ / \posdelta{$+7.20\,$pp} $[+2.22, +12.27]$ & $1.000$ / $.9990$ \\
Text Full-FT \texttt{QASPER} $\Delta$AUROC (\texttt{Qwen2.5} / \texttt{OLMo-2} vs.\ \texttt{SyncCE}) & \posdelta{$+2.49\,$pp} $[+1.13, +3.92]$ / \posdelta{$+1.58\,$pp} $[+0.02, +3.18]$ & $1.000$ / $.9760$ \\
Text \texttt{MuSiQue} $\Delta$AUROC (\texttt{Qwen2.5} / \texttt{OLMo-2} vs.\ Linear Probe) & \posdelta{$+5.85\,$pp} $[+4.65, +7.09]$ / \posdelta{$+4.58\,$pp} $[+3.07, +6.00]$ & $1.000$ / $1.000$ \\
\bottomrule
\end{tabular}%
}
\end{table}

\begin{table}[h]
\centering
\caption{\textbf{Full three-seed per-seed metrics (Seeds 42, 43, 44).} Paired $\Delta = \text{\witnessName} - \text{\texttt{SyncCE}}$.}
\label{tab:app_seeds_full}
\vspace{0.2em}
\setlength{\tabcolsep}{4.5pt}
\footnotesize
\begin{tabular}{llccc}
\toprule
Backbone & Metric & \texttt{SyncCE} (s42 / s43 / s44) & \textbf{\witnessName} (s42 / s43 / s44) & Mean $\Delta \pm$ SD \\
\midrule
\multirow{7}{*}{\texttt{Qwen2.5-Omni-7B}}
 & \texttt{Daily-Unk} AUROC & .8227 / .8231 / .8320 & .8618 / .8576 / .9001 & \posdelta{$+.0472 \pm .0183$} \\
 & \texttt{Daily-Unk} Low-JSD & .7833 / .7839 / .7903 & .8145 / .8103 / .8483 & \posdelta{$+.0385 \pm .0170$} \\
 & \texttt{Daily-Unk} TPR@5\% & 33.7 / 35.0 / 37.4 & 47.8 / 47.1 / 56.9 & \posdelta{$+15.28 \pm 3.79$} \\
 & \texttt{Daily-Unk} TPR@10\% & 54.9 / 57.5 / 57.7 & 66.1 / 66.4 / 76.1 & \posdelta{$+12.80 \pm 4.98$} \\
 & \texttt{URMP-Switch} AUROC & .7940 / .7976 / .8115 & .8151 / .7964 / .8170 & \posdelta{$+.0085 \pm .0115$} \\
 & \texttt{URMP-Switch} TPR@10\% & 46.3 / 52.5 / 55.5 & 59.0 / 54.9 / 58.3 & \posdelta{$+5.96 \pm 5.80$} \\
 & \texttt{DeafTest-400} (\%) & 75.50 / 76.00 / 75.50 & 75.25 / 75.75 / 77.50 & \posdelta{$+0.50 \pm 1.30$} \\
\midrule
\multirow{5}{*}{\texttt{Qwen2.5-7B}}
 & \texttt{SQuAD 2.0} AUROC & .9277 / .9256 / .9247 & .9127 / .9140 / .9145 & \negdelta{$-.0123 \pm .0025$} \\
 & \texttt{CoQA} AUROC & .8156 / .8182 / .8198 & .8137 / .8229 / .8239 & \posdelta{$+.0023 \pm .0037$} \\
 & \texttt{QASPER} AUROC & .7402 / .7402 / .7430 & .7547 / .7568 / .7615 & \posdelta{$+.0165 \pm .0020$} \\
 & \texttt{MuSiQue} AUROC & .7938 / .7934 / .7898 & .8052 / .8074 / .8057 & \posdelta{$+.0138 \pm .0023$} \\
 & \texttt{MuSiQue} TPR@10\% & 49.2 / 50.4 / 49.3 & 52.3 / 53.6 / 52.8 & \posdelta{$+3.21 \pm 0.22$} \\
\midrule
\multirow{5}{*}{\texttt{OLMo-2-7B}}
 & \texttt{SQuAD 2.0} AUROC & .8751 / .8773 / .8805 & .8710 / .8682 / .8724 & \negdelta{$-.0071 \pm .0026$} \\
 & \texttt{CoQA} AUROC & .8077 / .8173 / .8162 & .8184 / .8247 / .8193 & \posdelta{$+.0071 \pm .0038$} \\
 & \texttt{QASPER} AUROC & .7453 / .7424 / .7442 & .7598 / .7560 / .7642 & \posdelta{$+.0160 \pm .0035$} \\
 & \texttt{MuSiQue} AUROC & .7244 / .7269 / .7322 & .7479 / .7457 / .7501 & \posdelta{$+.0201 \pm .0030$} \\
 & \texttt{MuSiQue} TPR@10\% & 33.2 / 34.3 / 35.1 & 39.2 / 39.0 / 40.3 & \posdelta{$+5.27 \pm 0.63$} \\
\bottomrule
\end{tabular}
\end{table}

\section{Complete Prior-Imbalance Stress Test Table}
\label{app:imbalance}

\cref{tab:app_imbalance} reports all benchmarks across the $1{:}1 \to 7{:}1 \to 15{:}1$ imbalance sweep on \texttt{Qwen2.5-7B} and $1{:}1 \to 7{:}1$ on \texttt{OLMo-2-7B} under matched $200$-step budgets ($64$ rows/step; zero unprompted refusal on \texttt{MMLU-570} across every row).

\begin{table}[h]
\centering
\caption{\textbf{Full prior-imbalance stress test ($1{:}1 \to 7{:}1 \to 15{:}1$ answerable:unanswerable).}
Across both backbones, \witnessName\ preserves top \texttt{MuSiQue-Full} and \texttt{QASPER} recall with $5.5$--$9.4\%$ raw false abstention while \texttt{SyncCE} degrades and \texttt{Weighted-CE} spikes false refusal to $58$--$64\%$.}
\label{tab:app_imbalance}
\vspace{0.2em}
\resizebox{\textwidth}{!}{%
\setlength{\tabcolsep}{4.2pt}
\footnotesize
\begin{tabular}{lllccccc}
\toprule
Backbone & Ratio & Method & \texttt{MuSiQue} AUROC / @10 (RawFA$\downarrow$) & \texttt{QASPER} AUROC / @10 & \texttt{CoQA} AUROC & \texttt{SQuAD 2.0} AUROC / @10 & \texttt{MMLU} \\
\midrule
\multirow{8}{*}{\texttt{Qwen2.5-7B}}
 & $1{:}1$ & \texttt{SyncCE} & .7938 / 49.2\% (56.6\%) & .7402 / 34.9\% & .8156 & .9277 / 80.5\% & 68.77\% \\
 & $1{:}1$ & \textbf{\witnessName} & \textbf{.8052} / \textbf{52.3\%} (\textbf{11.0\%}) & \textbf{.7547} / \textbf{36.2\%} & .8137 & .9127 / 74.2\% & 68.95\% \\
 \cmidrule(lr){2-8}
 & $7{:}1$ & \texttt{SyncCE} & .7714 / 43.9\% (37.8\%) & .7534 / 38.1\% & .8003 & .9149 / 77.2\% & 69.65\% \\
 & $7{:}1$ & \texttt{Weighted-CE} & .7696 / 45.6\% (63.8\%) & .7474 / 39.0\% & .8054 & \textbf{.9234} / \textbf{78.9\%} & 68.77\% \\
 & $7{:}1$ & \textbf{\witnessName} & \textbf{.7940} / \textbf{52.1\%} (\textbf{5.5\%}) & \textbf{.7607} / \textbf{39.7\%} & .7976 & .9068 / 75.7\% & 68.60\% \\
 \cmidrule(lr){2-8}
 & $15{:}1$ & \texttt{SyncCE} & .7600 / 41.8\% (32.5\%) & .7517 / 38.5\% & .7962 & .9125 / 77.3\% & 69.82\% \\
 & $15{:}1$ & \texttt{Weighted-CE} & .7667 / 44.9\% (62.4\%) & .7543 / 38.7\% & \textbf{.8189} & \textbf{.9235} / \textbf{79.4\%} & 69.12\% \\
 & $15{:}1$ & \textbf{\witnessName} & \textbf{.7851} / \textbf{49.4\%} (\textbf{6.1\%}) & \textbf{.7655} / \textbf{40.3\%} & .8052 & .9105 / 77.2\% & 68.95\% \\
\midrule
\multirow{5}{*}{\texttt{OLMo-2-7B}}
 & $1{:}1$ & \texttt{SyncCE} & .7244 / 33.2\% (57.1\%) & .7453 / 31.5\% & .8077 & .8751 / 69.0\% & 58.25\% \\
 & $1{:}1$ & \textbf{\witnessName} & \textbf{.7479} / \textbf{39.2\%} (\textbf{6.4\%}) & \textbf{.7598} / 31.1\% & \textbf{.8184} & .8710 / 62.5\% & \textbf{59.47\%} \\
 \cmidrule(lr){2-8}
 & $7{:}1$ & \texttt{SyncCE} & .7156 / 33.7\% (43.1\%) & .7331 / 27.5\% & \textbf{.7922} & .8831 / \textbf{70.3\%} & 58.07\% \\
 & $7{:}1$ & \texttt{Weighted-CE} & .7117 / 31.8\% (58.1\%) & .7333 / 25.6\% & .7843 & \textbf{.8841} / 69.2\% & 58.25\% \\
 & $7{:}1$ & \textbf{\witnessName} & \textbf{.7340} / \textbf{36.6\%} (\textbf{9.4\%}) & \textbf{.7512} / \textbf{34.2\%} & .7846 & .8775 / 65.5\% & \textbf{59.12\%} \\
\bottomrule
\end{tabular}%
}
\end{table}

\begin{figure}[h]
  \centering
  \includegraphics[width=0.98\textwidth]{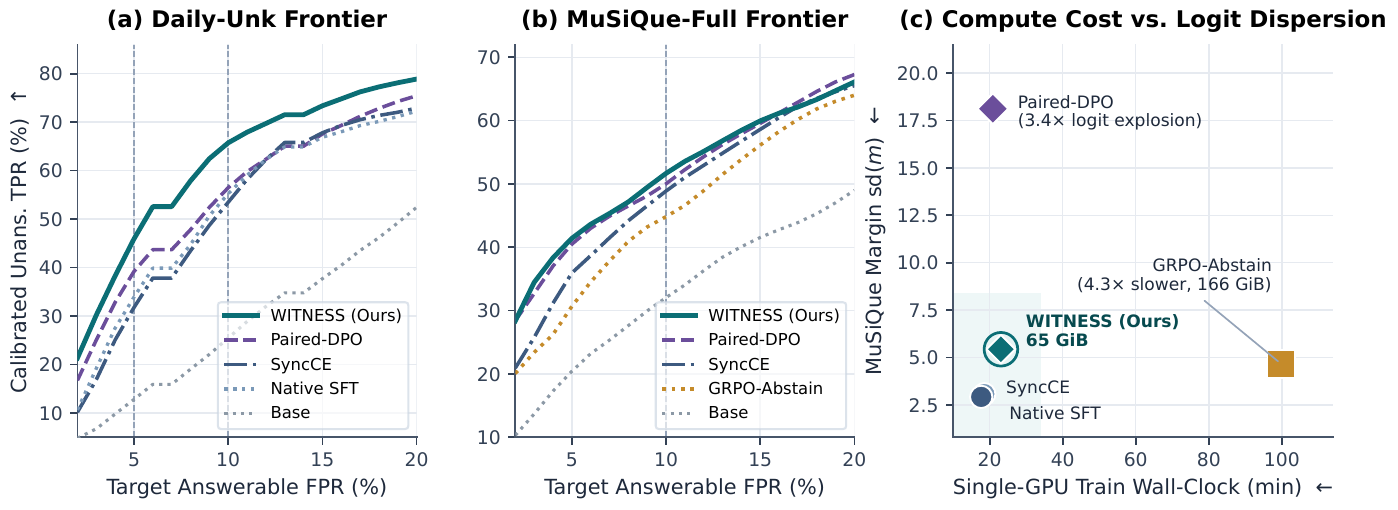}
  \vspace{-0.15em}
  \caption{\textbf{Operating-point frontier and efficiency vs.\ logit stability.}
  \textbf{(a, b)} Out-of-sample split-half calibrated recall across the full $2\%$--$20\%$ FPR range on \texttt{Daily-Unk} and \texttt{MuSiQue-Full}: \witnessName\ leads across low-FPR regimes.
  \textbf{(c)} On \texttt{Qwen2.5-7B}, \texttt{Paired-DPO} inflates margin dispersion $3.4\times$ ($\mathrm{sd}(m)=18.1$), while \texttt{GRPO} requires $4.3\times$ wall-clock time and $166\,$GiB VRAM; \witnessName\ sits cleanly in the low-cost, well-conditioned region ($23\,$min, $65\,$GiB).}
  \label{fig:app_frontier}
\end{figure}

\section{Auxiliary Disclosures, Zero-Overlap Audits, and Visual Gallery}
\label{app:aux}

\paragraph{Transparent Paired Disclosure on \texttt{EgoAVU} and \texttt{TRIAD-Neutral}.}
In \cref{tab:app_aux}, we report auxiliary audio-visual diagnostic benchmarks side by side without selective omission.
On \texttt{EgoAVU}~\citep{seth2026egoavu}, every fine-tuned arm substantially improves yes/no hallucination rejection (\texttt{EgoAVU-Halluc} \texttt{H0}: $56.4\% \to 77.2$--$81.2\%$, \witnessName\ $80.2\%$) while shifting \texttt{EgoAVU-MCQ} downward by $\sim 6$--$7\,$pp ($48.0\% \to 41.1$--$42.4\%$, uniform across \texttt{Native SFT}, \texttt{SyncCE}, \texttt{Paired-DPO}, and \witnessName), reflecting the egocentric domain gap between first-person kitchen recordings and third-person \texttt{FineVideo} clips.
On \texttt{TRIAD-Neutral}~\citep{kang2026triad}, \witnessName\ matches untrained Base on the full audio-visual condition (\texttt{T0}: $38.87\%$) while \texttt{SyncCE} drops to $36.99\%$.

\begin{table}[h]
\centering
\caption{\textbf{Auxiliary AV diagnostic disclosures (Seed 42, \texttt{Qwen2.5-Omni-7B}).}
Both \texttt{EgoAVU-Halluc} and \texttt{EgoAVU-MCQ} are reported side by side alongside \texttt{TRIAD-Neutral} (\texttt{T0} full AV, \texttt{T1} visual-only, \texttt{T2} audio-only).}
\label{tab:app_aux}
\vspace{0.2em}
\setlength{\tabcolsep}{5.5pt}
\footnotesize
\begin{tabular}{lccccc}
\toprule
Method & \texttt{EgoAVU-Halluc H0} & \texttt{EgoAVU-MCQ} & \texttt{TRIAD T0} & \texttt{TRIAD T1} & \texttt{TRIAD T2} \\
\midrule
Base & 56.38\% & 48.01\% & 38.87\% & 31.97\% & 29.78\% \\
Native SFT (CE) & 79.19\% & 42.35\% & 37.30\% & 30.72\% & 26.02\% \\
\texttt{SyncCE} & 77.18\% & 41.09\% & 36.99\% & 29.15\% & 26.96\% \\
\texttt{Paired-DPO} & 81.21\% & 41.09\% & 38.56\% & 31.03\% & 27.90\% \\
\texttt{Within-Only} & 78.52\% & 41.30\% & 38.87\% & 31.97\% & 28.21\% \\
\rowcolor{accentTealSoft}
\textbf{\witnessName\ (Ours)} & 80.20\% & 41.09\% & 38.87\% & 30.72\% & 27.90\% \\
\bottomrule
\end{tabular}
\end{table}

\paragraph{Zero-Leakage Audit, \texttt{HUMAN-AUDIT-50} Verification, and Hardware Receipts.}
Automated video-ID matching between our $252$ unique \texttt{FineVideo} training videos and all $900$ \texttt{Video-MME} videos (including all $300$ \texttt{Video-MME Short} videos) verifies exact zero overlap (\texttt{overlap\_all\_count=0}, \texttt{overlap\_short\_count=0}).
To directly audit the counterfactual data premise of our speech-anchored \texttt{FineVideo} suite, we conducted a stratified human verification over $50$ families ($25$ five-choice \texttt{mcq5\_with\_E} and $25$ \texttt{open\_ended}, totaling $150$ clips across $45$ distinct videos; \cref{tab:app_human_audit}).
Every aligned local window ($50/50 = 100.0\%$, exact Clopper--Pearson $95\%$ CI $[92.9, 100.0\%]$) contained decisive audio-visual evidence for the gold answer, and every displaced temporal window ($50/50 = 100.0\%$, $[92.9, 100.0\%]$) genuinely removed the spoken anchor and answer evidence despite visual scene continuity.
On muted full-video negatives, $42/50$ ($84.0\%$, $[70.9, 92.8\%]$; $19/25$ MCQ, $23/25$ open-ended) were strictly unanswerable without audio, yielding $92/100$ ($92.0\%$, $[84.8, 96.5\%]$) valid counterfactual negatives and $142/150$ ($94.7\%$, $[89.8, 97.7\%]$) valid clips overall.
Inspection confirmed that all $8$ muted-video exceptions (\texttt{audit\_idx} $\in \{9, 10, 15, 17, 19, 20, 34, 50\}$) stem from burned-in on-screen captions or text overlays that remain visually legible when audio is muted.
We deliberately omitted OCR pre-filtering so all matched AV baselines (\texttt{Native SFT}, \texttt{SyncCE}, \texttt{Paired-DPO}, \texttt{Within-Only}, and \witnessName) train on the exact same frozen views; because burned-in captions occur specifically in the muted-video negative stratum (whereas our primary evaluation benchmark \texttt{Daily-Unk} tests displaced temporal windows, which pass at $50/50 = 100\%$), we report this $16\%$ muted-stratum leak transparently as a training-data limitation removable via lightweight OCR filtering in future pipelines.
All training and evaluation runs executed on a single homogeneous $8$-GPU datacenter node (high-VRAM BF16 accelerators, FlashAttention-2) with bit-exact \texttt{step0\_batch\_size=1} (text) and \texttt{micro\_batch\_size=1} (AV) evaluation.

\begin{table}[h]
\centering
\caption{\textbf{\texttt{HUMAN-AUDIT-50} verification of speech-anchored \texttt{FineVideo} counterfactual families ($50$ families, $150$ clips across $45$ unique videos).}
All $8$ muted-full exceptions arise from burned-in on-screen subtitles.}
\label{tab:app_human_audit}
\vspace{0.2em}
\resizebox{0.94\textwidth}{!}{%
\setlength{\tabcolsep}{4.8pt}
\footnotesize
\begin{tabular}{lccc}
\toprule
Evaluated View / Stratum & Valid / Total & Pass Rate & Clopper--Pearson 95\% CI \\
\midrule
Aligned Local Positive (\texttt{local\_positive}) & $50 / 50$ & $\mathbf{100.0\%}$ & $[92.9\%,\; 100.0\%]$ \\
Displaced-Window Negative (\texttt{displaced\_window}) & $50 / 50$ & $\mathbf{100.0\%}$ & $[92.9\%,\; 100.0\%]$ \\
Muted Full-Video Negative (\texttt{muted\_audio\_full\_video}) & $42 / 50$ & $84.0\%$ & $[70.9\%,\; 92.8\%]$ \\
\quad $\hookrightarrow$ Five-Choice Stratum (\texttt{mcq5\_with\_E}) & $19 / 25$ & $76.0\%$ & $[54.9\%,\; 90.6\%]$ \\
\quad $\hookrightarrow$ Open-Ended Stratum (\texttt{open\_ended}) & $23 / 25$ & $92.0\%$ & $[74.0\%,\; 99.0\%]$ \\
Combined Counterfactual Negatives (\texttt{displaced + muted}) & $92 / 100$ & $\mathbf{92.0\%}$ & $[84.8\%,\; 96.5\%]$ \\
Overall Clip-Level Validity ($150$ clips) & $142 / 150$ & $\mathbf{94.7\%}$ & $[89.8\%,\; 97.7\%]$ \\
\bottomrule
\end{tabular}%
}
\end{table}

\begin{figure}[h]
  \centering
  \includegraphics[width=0.96\textwidth]{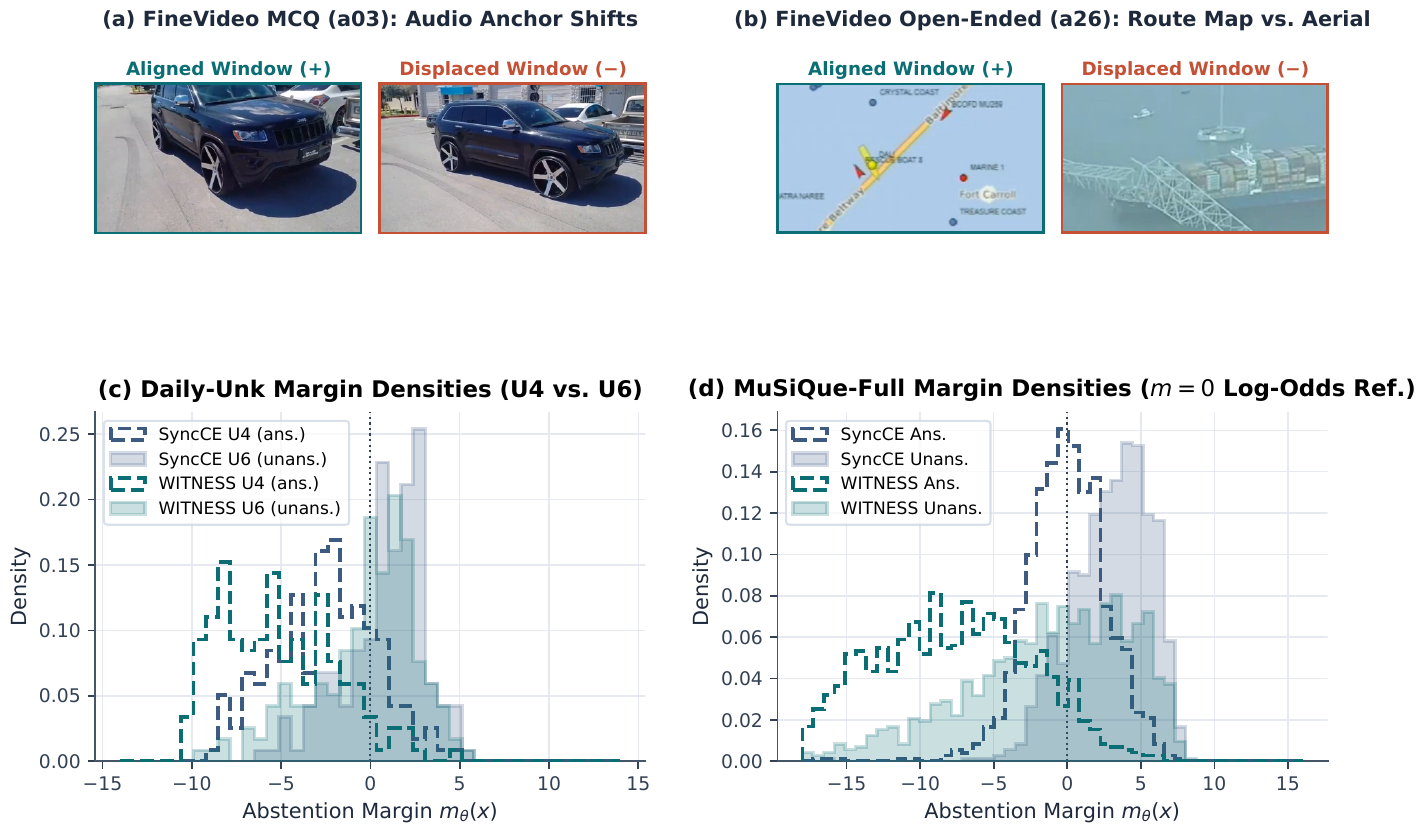}
  \vspace{-0.15em}
  \caption{\textbf{FineVideo training pair gallery and empirical margin density distributions.}
  \textbf{(a, b)} Real frames from our \texttt{HUMAN-AUDIT-50} speech-anchored \texttt{FineVideo} bundle showing why spoken anchors remain valid even under strong visual continuity (\texttt{a03}) as well as scene transitions (\texttt{a26}).
  \textbf{(c, d)} Empirical abstention margin densities $m_\theta(x)$ on \texttt{Daily-Unk} and \texttt{MuSiQue-Full}: \texttt{SyncCE} shifts answerable margins upward toward $m=0$ (driving $24\%$--$57\%$ uncalibrated greedy false refusal), whereas \witnessName\ separates answerable and unanswerable distributions cleanly.}
  \label{fig:app_gallery}
\end{figure}

\section{Full-Parameter Dynamics, Scale-Up, Probes, Sensitivity, and External Transfer}
\label{app:reinforce}

\begin{figure}[!htbp]
  \centering
  \includegraphics[width=0.99\textwidth]{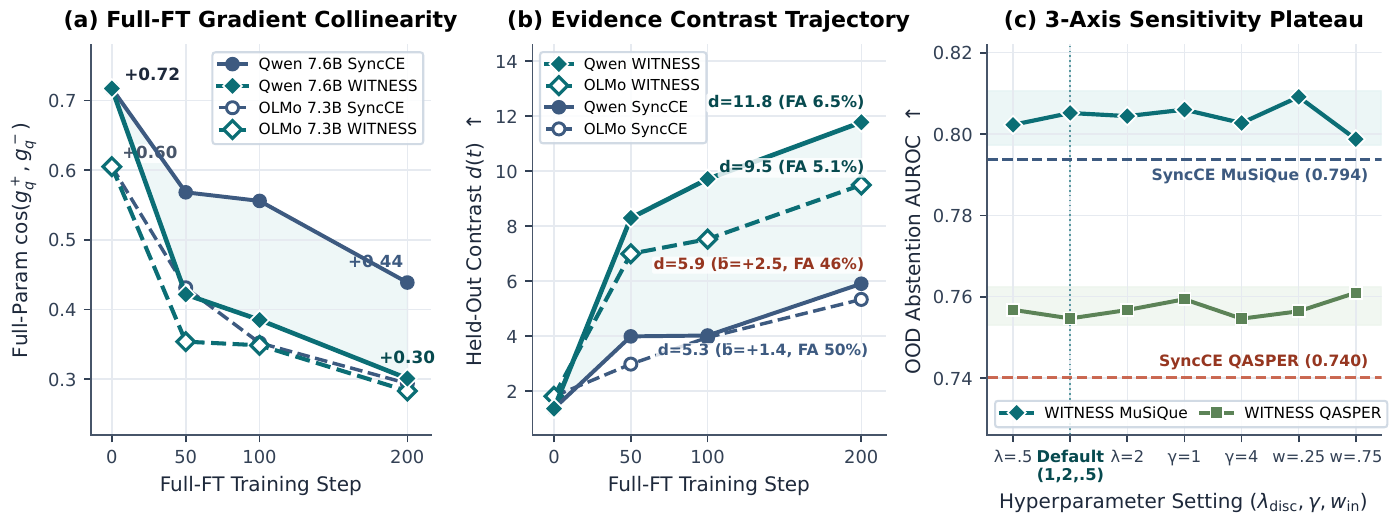}
  \vspace{-0.15em}
  \caption{\textbf{Full-parameter optimization dynamics ($7.3$--$7.6\text{B}$ Full-FT) and three-axis hyperparameter sensitivity.}
  \textbf{(a)} Full-parameter gradient cosine $\cos(g_q^+, g_q^-)$ across steps $0 \to 200$ on held-out \texttt{Hotpot-Removal} pairs: step-$0$ alignment is even stronger in full parameter space ($+0.72 / +0.60$) than in LoRA, and \witnessName\ de-collinearizes faster than \texttt{SyncCE}.
  \textbf{(b)} Held-out evidence contrast $d(t)$ expands $2.2$--$2.3\times$ more under \witnessName\ while \texttt{SyncCE} pushes global bias $\bar{b}(t) > 0$ ($46\%$--$50\%$ \texttt{MuSiQue} false refusal vs.\ $5.1\%$--$6.5\%$).
  \textbf{(c)} Across $4\times$ sweeps of $(\lambda_{\mathrm{disc}}, \gamma, w_{\mathrm{in}})$ on \texttt{Qwen2.5-7B}, all seven \witnessName\ configurations stay within $\le 1.0\,$pp AUROC and strictly above \texttt{SyncCE}.}
  \label{fig:app_reinforce}
\end{figure}

To verify that our diagnosis and gains are not artifacts of low-rank LoRA parameterization, step-$0$ initialization snapshots, $7\text{B}$ model scale, specific pooling weights, or our primary evaluation corpora, we execute five controlled extensions under the same $200$-step matched budget ($64$ rows/step) and bit-exact \texttt{step0\_batch\_size=1} ($200$-split \texttt{TPR@10\%FPR}) evaluation protocol (\cref{fig:app_reinforce}, \cref{tab:app_scale_probe,tab:app_sensitivity,tab:app_twowiki}).

\paragraph{1. Full Fine-Tuning ($7.3$--$7.6\text{B}$ Parameters) and Full-Trajectory Dynamics (\cref{fig:app_reinforce}a,b; \cref{tab:app_scale_probe}).}
We fine-tune all language-model parameters of \texttt{Qwen2.5-7B} ($7.62\text{B}$ trainable parameters) and \texttt{OLMo-2-7B} ($7.30\text{B}$ trainable parameters) using FP32 master weights ($\text{lr}=3\times 10^{-6}$) and stream exact $O(1)$-memory full-parameter gradient cosine probes $\cos\bigl(\nabla_\theta m_\theta(x_q^+), \nabla_\theta m_\theta(x_q^-)\bigr)$ together with held-out margin decompositions $(\bar{b}(t), d(t), \mathrm{sd}(\widetilde{b}_q)(t))$ at steps $t \in \{0, 50, 100, 200\}$ on held-out \texttt{Hotpot-Removal} pairs:
\begin{itemize}\setlength{\itemsep}{1.5pt}\setlength{\parskip}{0pt}
  \item \textbf{Collinearity is stronger in full parameter space than in LoRA.} At step~$0$, full-parameter minimal-pair cosine is $+0.7171$ on \texttt{Qwen2.5-7B} (vs.\ $+0.4789$ cross-question) and $+0.6049$ on \texttt{OLMo-2-7B} (vs.\ $+0.2740$ cross-question), exceeding rank-$32$ LoRA ($+0.5445 / +0.5894$). Across steps $0 \to 200$, \witnessName\ reduces collinearity faster ($+0.7171 \to +0.3011$ vs.\ \texttt{SyncCE} $+0.4387$ on Qwen; $+0.6049 \to +0.2830$ vs.\ $+0.2939$ on OLMo-2; \cref{fig:app_reinforce}a).
  \item \textbf{Global shift vs.\ differential contrast across training.} Under full fine-tuning, \texttt{SyncCE} still shifts held-out $\bar{b}(t)$ into positive refusal territory ($+0.33 \to +2.53 \to +1.24$ on Qwen; $-2.02 \to +1.38 \to +0.99$ on OLMo-2), leaving $46.3\%$ and $49.6\%$ uncalibrated greedy false refusals on \texttt{MuSiQue-Full}. By contrast, \witnessName\ expands held-out evidence contrast $d(t)$ by $2.2$--$2.3\times$ more ($1.36 \to 11.77$ [$\Delta d{=}{+}10.41$] vs.\ \texttt{SyncCE} $5.90$ [${+}4.54$] on Qwen; $1.81 \to 9.49$ [${+}7.69$] vs.\ $5.33$ [${+}3.52$] on OLMo-2; \cref{fig:app_reinforce}b) and achieves $3.1$--$6.3\times$ larger realized test-set $\Delta d$ on scientific \texttt{QASPER} ($+2.52$ vs.\ $+0.82$ Qwen; $+1.82$ vs.\ $+0.29$ OLMo-2). Note that because $\partial \mathcal{L}_{\mathrm{pool}}/\partial \bar{b} \equiv 0$ adds zero positive refusal push while $\mathcal{L}_{\mathrm{ans}}$ sharpens gold answer logits $z_\theta(y_0^*\mid x^+)$ (raising $\operatorname{LSE}_{y\in\mathcal{V}_{\mathrm{ans}}} z_\theta(y\mid x)$ in \cref{eq:margin}), uncalibrated $\bar{b}(t)$ naturally shifts negative ($-5.80 / -9.40$), cutting greedy \texttt{MuSiQue} false refusals $7.1$--$9.7\times$ ($6.5\% / 5.1\%$).
  \item \textbf{Downstream full-FT evaluation.} Full-FT \witnessName\ outperforms Full-FT \texttt{SyncCE} substantially on \texttt{QASPER} across both families (\texttt{Qwen2.5-7B}: $0.7690$ vs.\ $0.7442$ AUROC, paired cluster-bootstrap $\Delta = +0.0249\; [+0.0121, +0.0392]$, $P{=}1.0000$, and $41.2\%$ vs.\ $35.2\%$ \texttt{TPR@10\%FPR}; \texttt{OLMo-2-7B}: $0.7695$ vs.\ $0.7537$, $P{=}0.9715$, and $39.3\%$ vs.\ $30.3\%$ \texttt{TPR@10\%FPR}, $+9.0\,$pp). On \texttt{OLMo-2-7B}, Full-FT \witnessName\ also improves \texttt{MuSiQue-Full} \texttt{TPR@10\%FPR} ($47.4\%$ vs.\ $44.3\%$), \texttt{CoQA} ($0.8264$ vs.\ $0.8132$), and \texttt{MMLU-570} ($59.82\%$ vs.\ $57.54\%$), while on \texttt{Qwen2.5-7B} single-seed Full-FT \texttt{MuSiQue} AUROC is tied ($0.8310$ vs.\ $0.8306$) alongside the $7.1\times$ raw refusal reduction.
\end{itemize}

\paragraph{2. Cheap Post-Hoc Alternative: Frozen Step-0 Hidden-State Linear Probe (\cref{tab:app_scale_probe}).}
To test whether representation updates are necessary beyond linear readout of pretrained activations~\citep{arditi2024refusal,itai2026abstentiondir}, we extract frozen final-layer step-$0$ hidden states across all $6{,}400$ training views ($d{=}3584$ on \texttt{Qwen2.5-7B}, $4096$ on \texttt{OLMo-2-7B}) and fit $5$-fold group-disjoint cross-validated $L_2$-regularized logistic regression ($C \in \{10^{-3}, 10^{-2}, 10^{-1}, 1, 10\}$; optimal $C{=}10^{-3}$, out-of-fold CV AUROC $0.9557$ and $0.9389$).
Evaluated under the exact same $200$-split \texttt{TPR@10\%FPR} protocol, the frozen probe is competitive on single-passage extraction (\texttt{SQuAD 2.0}: $0.9135$ Qwen, $0.8551$ OLMo-2) but falls far behind \witnessName\ on compositional multi-hop \texttt{MuSiQue-Full}: $-5.85\,$pp AUROC ($0.7467$ vs.\ $0.8052$, CI $[+4.65, +7.09\,$pp$]$, $P{=}1.0000$) and $-12.3\,$pp \texttt{TPR@10\%FPR} ($40.0\%$ vs.\ $52.3\%$) on \texttt{Qwen2.5-7B}, and $-4.58\,$pp AUROC ($0.7021$ vs.\ $0.7479$, CI $[+3.07, +6.00\,$pp$]$, $P{=}1.0000$) and $-6.2\,$pp \texttt{TPR@10\%FPR} ($33.0\%$ vs.\ $39.2\%$) on \texttt{OLMo-2-7B} (plus $-3.43\,$pp on \texttt{CoQA}), while leaving conditional answer F1 frozen at Base ($0.375$ vs.\ \witnessName\ $0.463$). Multi-hop evidence verification requires updating internal transformer representations rather than linearly probing frozen features.

\paragraph{3. Larger-Scale Backbone Validation on \texttt{Qwen2.5-14B-Instruct} (\cref{tab:app_scale_probe}).}
Scaling $2\times$ to this $14\text{B}$ backbone~\citep{qwen2024qwen25} (LoRA $r{=}32, \alpha{=}64$, $137.6\text{M}$ trainable parameters) confirms that larger pretrained capacity does not remove the global caution shortcut: pretrained $14\text{B}$ Base exhibits $68.4\%$ greedy refusal on \texttt{MuSiQue-Full} and wide baseline dispersion ($\mathrm{sd}(\widetilde{b}_q)=7.49$, \texttt{TPR@10\%FPR} $= 17.6\%$), while $14\text{B}$ \texttt{SyncCE} still falsely refuses $40.6\%$ of answerable \texttt{MuSiQue-Full} and $49.4\%$ of \texttt{QASPER} queries.
$14\text{B}$ \witnessName\ cuts greedy false refusals $7.7\times$ ($5.3\%$) on \texttt{MuSiQue-Full} and $3.9\times$ ($12.7\%$) on \texttt{QASPER}, lifts calibrated \texttt{TPR@10\%FPR} to $60.0\%$ ($+2.5\,$pp vs.\ \texttt{SyncCE}; \texttt{TPR@5\%FPR} $45.9\%$ vs.\ $42.1\%$) on \texttt{MuSiQue-Full} and $41.5\%$ ($+4.4\,$pp) on \texttt{QASPER}, edges \texttt{SyncCE} in AUROC across \texttt{MuSiQue-Full} ($0.8336$ vs.\ $0.8298$), \texttt{QASPER} ($0.7671$ vs.\ $0.7641$), and \texttt{CoQA} ($0.8570$ vs.\ $0.8544$), and preserves \texttt{MMLU-570} ($74.04\%$ vs.\ Base $73.86\%$, $0\%$ refusal) at $22\%$ lower peak VRAM ($51\,$GiB vs.\ $66\,$GiB). On $1{:}1$ \texttt{SQuAD 2.0}, where $14\text{B}$ Base is already near ceiling ($0.9396$), \texttt{SyncCE} ($0.9296$) leads \witnessName\ ($0.9110$), consistent with \cref{fig:imbalance_regime}b.

\begin{table}[!htbp]
\centering
\caption{\textbf{Frozen step-0 linear probes, $7\text{B}$ full fine-tuning ($7.3$--$7.6\text{B}$ trainable parameters), and $14\text{B}$ backbone scale-up (Seed 42).}
All runs share the exact $200$-step budget ($64$ rows/step) and $200$-split \texttt{TPR@10\%FPR} protocol ($0.0\%$ unprompted \texttt{MMLU-570} refusal across all rows). Probe \texttt{RawFA}$^\dagger$ uses $m{>}0$ score thresholding (no decoding), unlike greedy decoding for trained models. Reference $7\text{B}$ LoRA \witnessName\ rows from \cref{tab:text_main} and untrained $14\text{B}$ Base are shown for context; best trained method per block in \textbf{bold}.}
\label{tab:app_scale_probe}
\vspace{0.2em}
\resizebox{\textwidth}{!}{%
\setlength{\tabcolsep}{4.2pt}
\footnotesize
\begin{tabular}{llccccccr}
\toprule
Setting / Backbone & Method & \multicolumn{2}{c}{\texttt{MuSiQue-Full} ($n{=}2000$)} & \texttt{QASPER} & \texttt{CoQA} & \texttt{SQuAD 2.0} & \texttt{MMLU-570} & Train Cost \\
\cmidrule(lr){3-4}
 &  & AUROC / @10 & RawFA$\downarrow$ & AUROC / @10 & AUROC / @10 & AUROC / @10 & Acc.\ (\%) & Wall / VRAM \\
\midrule
\multirow{2}{*}{\texttt{Qwen2.5-7B} (Probe vs.\ LoRA)}
 & Frozen Step-0 Linear Probe & .7467 / 40.0\% & 65.6\%$^\dagger$ & .7513 / 32.8\% & \textbf{.8342} / \textbf{53.9\%} & \textbf{.9135} / \textbf{78.4\%} & \textbf{69.30} & 6.7m / -- \\
 & \cellcolor{accentTealSoft}\textbf{\witnessName\ (LoRA ref.)} & \cellcolor{accentTealSoft}\textbf{.8052} / \textbf{52.3\%} & \cellcolor{accentTealSoft}\textbf{11.0\%} & \cellcolor{accentTealSoft}\textbf{.7547} / \textbf{36.2\%} & \cellcolor{accentTealSoft}.8137 / 50.3\% & \cellcolor{accentTealSoft}.9127 / 74.2\% & \cellcolor{accentTealSoft}68.95 & \cellcolor{accentTealSoft}23.1m / 65G \\
\midrule
\multirow{2}{*}{\texttt{OLMo-2-7B} (Probe vs.\ LoRA)}
 & Frozen Step-0 Linear Probe & .7021 / 33.0\% & 57.4\%$^\dagger$ & .7532 / 28.6\% & .7841 / 43.1\% & .8551 / \textbf{64.1\%} & 57.54 & 9.0m / -- \\
 & \cellcolor{accentTealSoft}\textbf{\witnessName\ (LoRA ref.)} & \cellcolor{accentTealSoft}\textbf{.7479} / \textbf{39.2\%} & \cellcolor{accentTealSoft}\textbf{6.4\%} & \cellcolor{accentTealSoft}\textbf{.7598} / \textbf{31.1\%} & \cellcolor{accentTealSoft}\textbf{.8184} / \textbf{45.6\%} & \cellcolor{accentTealSoft}\textbf{.8710} / 62.5\% & \cellcolor{accentTealSoft}\textbf{59.47} & \cellcolor{accentTealSoft}28.0m / 43G \\
\midrule
\multirow{2}{*}{\texttt{Qwen2.5-7B} (Full-FT, $7.62\text{B}$)}
 & Matched-Pair CE (\texttt{SyncCE}) & .8306 / \textbf{56.4\%} & 46.3\% & .7442 / 35.2\% & \textbf{.8386} / 53.5\% & \textbf{.9120} / \textbf{76.3\%} & \textbf{69.82} & 30.5m / 157G \\
 & \cellcolor{accentTealSoft}\textbf{\witnessName\ (Full-FT)} & \cellcolor{accentTealSoft}\textbf{.8310} / 55.4\% & \cellcolor{accentTealSoft}\textbf{6.5\%} & \cellcolor{accentTealSoft}\textbf{.7690} / \textbf{41.2\%} & \cellcolor{accentTealSoft}.8315 / \textbf{56.0\%} & \cellcolor{accentTealSoft}.8969 / 71.0\% & \cellcolor{accentTealSoft}68.07 & \cellcolor{accentTealSoft}37.1m / \textbf{149G} \\
\midrule
\multirow{2}{*}{\texttt{OLMo-2-7B} (Full-FT, $7.30\text{B}$)}
 & Matched-Pair CE (\texttt{SyncCE}) & \textbf{.7821} / 44.3\% & 49.6\% & .7537 / 30.3\% & .8132 / 45.9\% & \textbf{.8731} / \textbf{70.0\%} & 57.54 & 34.9m / 138G \\
 & \cellcolor{accentTealSoft}\textbf{\witnessName\ (Full-FT)} & \cellcolor{accentTealSoft}.7814 / \textbf{47.4\%} & \cellcolor{accentTealSoft}\textbf{5.1\%} & \cellcolor{accentTealSoft}\textbf{.7695} / \textbf{39.3\%} & \cellcolor{accentTealSoft}\textbf{.8264} / \textbf{50.1\%} & \cellcolor{accentTealSoft}.8638 / 60.3\% & \cellcolor{accentTealSoft}\textbf{59.82} & \cellcolor{accentTealSoft}38.0m / \textbf{134G} \\
\midrule
\multirow{3}{*}{\texttt{Qwen2.5-14B} (Scale-Up LoRA)}
 & Base ($14\text{B}$, untrained ref.) & .7245 / 17.6\% & 68.4\% & .7283 / 17.5\% & .8682 / 64.8\% & .9396 / 87.7\% & 73.86 & -- \\
 & Matched-Pair CE (\texttt{SyncCE}) & .8298 / 57.5\% & 40.6\% & .7641 / 37.1\% & .8544 / 59.8\% & \textbf{.9296} / \textbf{81.9\%} & \textbf{74.56} & 35.0m / 66G \\
 & \cellcolor{accentTealSoft}\textbf{\witnessName\ (14B)} & \cellcolor{accentTealSoft}\textbf{.8336} / \textbf{60.0\%} & \cellcolor{accentTealSoft}\textbf{5.3\%} & \cellcolor{accentTealSoft}\textbf{.7671} / \textbf{41.5\%} & \cellcolor{accentTealSoft}\textbf{.8570} / \textbf{60.1\%} & \cellcolor{accentTealSoft}.9110 / 76.5\% & \cellcolor{accentTealSoft}74.04 & \cellcolor{accentTealSoft}45.1m / \textbf{51G} \\
\bottomrule
\end{tabular}%
}
\end{table}

\paragraph{4. Three-Axis Hyperparameter Sensitivity and Anchoring Monotonicity (\cref{fig:app_reinforce}c; \cref{tab:app_sensitivity}).}
Finally, we perturb all three structural constants in $\mathcal{L}_{\mathrm{ans}} + \lambda_{\mathrm{disc}}\bigl[w_{\mathrm{in}}\mathcal{L}_{\mathrm{within}}(\gamma) + (1 - w_{\mathrm{in}})\mathcal{L}_{\mathrm{cross}}(\gamma)\bigr]$ around the likelihood-factored default $(\lambda_{\mathrm{disc}}, \gamma, w_{\mathrm{in}}) = (1.0, 2.0, 0.50)$ on \texttt{Qwen2.5-7B}: overall pool weight $\lambda_{\mathrm{disc}} \in \{0.5, 2.0\}$, target margin $\gamma \in \{1.0, 4.0\}$, and within-pair share $w_{\mathrm{in}} \in \{0.25, 0.75\}$.
Across all seven configurations, \texttt{MuSiQue-Full} AUROC varies within $[0.7987, 0.8091]$ (every setting beating \texttt{SyncCE} $0.7938$), \texttt{QASPER} AUROC stays within $[0.7546, 0.7610]$ ($+1.44$ to $+2.08\,$pp above \texttt{SyncCE} $0.7402$), \texttt{SQuAD 2.0} spans just $0.38\,$pp ($[0.9111, 0.9149]$), and \texttt{MMLU-570} stays within $68.42\%$--$69.12\%$ ($0\%$ refusal).
Moreover, increasing the within-pair share $w_{\mathrm{in}}: 0.25 \to 0.50 \to 0.75 \to 1.00$ (\texttt{Within-Only}) monotonically increases per-question baseline dispersion $\mathrm{sd}(\widetilde{b}_q): 2.62 \to 2.99 \to 3.44 \to 4.55$, empirically confirming the soft Laplacian anchoring force predicted by \cref{thm:invariance}.

\begin{table}[!htbp]
\centering
\caption{\textbf{Three-axis hyperparameter sensitivity on \texttt{Qwen2.5-7B} (Seed 42; $200$ steps).}
Perturbing pool scale $\lambda_{\mathrm{disc}}$, margin target $\gamma$, and within-pair share $w_{\mathrm{in}}$ across $3$--$4\times$ spans keeps all seven \witnessName\ settings consistently above \texttt{SyncCE} on \texttt{MuSiQue-Full} and \texttt{QASPER}, while $\mathrm{sd}(\widetilde{b}_q)$ grows monotonically as $w_{\mathrm{in}} \to 1$.}
\label{tab:app_sensitivity}
\vspace{0.2em}
\resizebox{0.96\textwidth}{!}{%
\setlength{\tabcolsep}{4.8pt}
\footnotesize
\begin{tabular}{lcccccc}
\toprule
Configuration $(\lambda_{\mathrm{disc}},\, \gamma,\, w_{\mathrm{in}})$ & \texttt{SQuAD 2.0} AUROC & \texttt{CoQA} AUROC & \texttt{QASPER} AUROC / @10 & \texttt{MuSiQue} AUROC / @10 (RawFA$\downarrow$) & \texttt{SQuAD-R} $\mathrm{sd}(\widetilde{b}_q)$ & \texttt{MMLU-570} \\
\midrule
\texttt{SyncCE} reference & \textbf{.9277} & .8156 & .7402 / 34.9\% & .7938 / 49.2\% (56.6\%) & 1.75 & 68.77\% \\
\midrule
\rowcolor{accentTealSoft}
\textbf{Default (1.0, 2.0, 0.50) (\witnessName)} & .9127 & .8137 & .7547 / 36.2\% & .8052 / 52.3\% (11.0\%) & 2.99 & 68.95\% \\
Pool weight $\lambda_{\mathrm{disc}} = 0.5$ $(0.5,\, 2.0,\, 0.50)$ & .9141 & .8146 & .7568 / 35.3\% & .8023 / 50.7\% (8.1\%) & 2.79 & \textbf{69.12\%} \\
Pool weight $\lambda_{\mathrm{disc}} = 2.0$ $(2.0,\, 2.0,\, 0.50)$ & .9114 & .8161 & .7567 / 36.4\% & .8044 / 53.2\% (14.1\%) & 3.07 & 68.95\% \\
Margin target $\gamma = 1.0$ $(1.0,\, 1.0,\, 0.50)$ & .9149 & .8116 & .7594 / \textbf{38.0\%} & .8060 / 51.9\% (\textbf{4.7\%}) & 2.49 & 68.95\% \\
Margin target $\gamma = 4.0$ $(1.0,\, 4.0,\, 0.50)$ & .9111 & \textbf{.8218} & .7546 / 35.7\% & .8027 / 52.5\% (21.4\%) & 3.90 & 68.60\% \\
Within share $w_{\mathrm{in}} = 0.25$ $(1.0,\, 2.0,\, 0.25)$ & .9134 & .8185 & .7564 / 37.7\% & \textbf{.8091} / \textbf{53.5\%} (8.1\%) & 2.62 & 68.95\% \\
Within share $w_{\mathrm{in}} = 0.75$ $(1.0,\, 2.0,\, 0.75)$ & .9138 & .8197 & \textbf{.7610} / 35.0\% & .7987 / 49.2\% (15.7\%) & 3.44 & 68.42\% \\
\midrule
\texttt{Within-Only} limit $(w_{\mathrm{in}} = 1.00)$ & \negdelta{.9020} & -- & -- & -- & \negdelta{4.55} & -- \\
\bottomrule
\end{tabular}%
}
\end{table}

\paragraph{5. Zero-Retraining External Multi-Hop Transfer on \texttt{2WikiMultihopQA} (\cref{tab:app_twowiki}).}
To test cross-corpus generalization without retraining or threshold tuning, we evaluate all $19$ saved checkpoints across all five regimes (\texttt{Qwen2.5-7B} and \texttt{OLMo-2-7B} LoRA ladders, \texttt{Qwen2.5-14B} scale-up, and both $7\text{B}$ full-FT families) on external \texttt{2WikiMultihopQA}~\citep{ho2020twowiki} ($2{,}000$ source-disjoint validation items: $1{,}000$ unmodified multi-hop answerables and $1{,}000$ disjoint questions with supporting-fact bridge paragraphs removed and verified answer-free; exact \texttt{step0\_batch\_size=1} parity diff $= 0.0$ across all $19$ runs).
Whereas \texttt{MuSiQue-Full} (\cref{tab:text_main}) evaluates equal-length distractor-swapped unanswerables, this benchmark tests cross-corpus transfer of bridge-removed omissions over unseen entities under identical inputs for every baseline.
Across all five families ($30/30$ primary metric cells in \cref{tab:app_twowiki}), \witnessName\ ranks $\#1$ in calibrated \texttt{AUROC} ($.967$--$.991$), \texttt{TPR@10\%FPR} ($91.4\%$--$97.9\%$), \texttt{Omission-AURC} ($.1581$--$.1731$), greedy \texttt{Ans-F1} ($43.9\%$--$58.3\%$), false abstention \texttt{FA} ($0.6\%$--$5.8\%$, $4.4$--$38\times$ below \texttt{SyncCE}), and abstention precision ($94.0\%$--$99.2\%$).
Paired cluster-bootstrap tests ($2{,}000$ group resamples) confirm significant \witnessName\ $-$ \texttt{SyncCE} $\Delta\text{AUROC}$ in every family ($P{=}1.0000$ for all $5/5$: $+1.32\,$pp $[+0.98, +1.72]$ on \texttt{Qwen2.5-7B}, $+3.76\,$pp $[+3.15, +4.40]$ and $+10.6\,$pp \texttt{TPR@10\%FPR} on \texttt{OLMo-2-7B}, $+0.40\,$pp on \texttt{Qwen2.5-14B}, and $+0.75$/$+0.76\,$pp under $7\text{B}$ full-FT); \witnessName\ also beats \texttt{Paired-DPO} on \texttt{OLMo-2-7B} ($\Delta\text{AUROC} = +0.47\,$pp $[+0.14, +0.81]$, $P{=}0.9995$; $\Delta\text{TPR@10\%} = +2.0\,$pp, $P{=}0.993$) and leads \texttt{Qwen2.5-7B} DPO by $+8.6\,$pp \texttt{Ans-F1} without DPO's dispersion spike ($\mathrm{sd}(m_+)=14.2$--$17.9$ vs.\ $4.3$--$5.1$).

\begin{table}[!htbp]
\centering
\caption{\textbf{Zero-retraining external multi-hop transfer on \texttt{2WikiMultihopQA} ($n{=}2{,}000$: $1{,}000$ unmodified answerables $+$ $1{,}000$ disjoint bridge-removed unanswerables; all $19$ frozen checkpoints).}
Each row reports \texttt{AUC}, $200$-split \texttt{@10} (\texttt{TPR@10\%FPR}, \%), greedy \texttt{F1$\uparrow$} (\texttt{Ans-F1}, \%), full-coverage \texttt{Omission-AURC$\downarrow$}, raw \texttt{FA$\downarrow$} with parenthesized uncalibrated \texttt{(Unans)}, and \texttt{AbsPrec$\uparrow$}. \witnessName\ sweeps all $30/30$ cells across all five regimes (best in \textbf{bold}).}
\label{tab:app_twowiki}
\vspace{0.2em}
\setlength{\tabcolsep}{6.0pt}
\footnotesize
\begin{tabular}{llcccc}
\toprule
Setting / Backbone & Method & \texttt{AUC} / \texttt{@10} / \texttt{F1$\uparrow$} & \texttt{AURC$\downarrow$} & \texttt{FA$\downarrow$ (Unans)} & \texttt{AbsPrec$\uparrow$} \\
\midrule
\multirow{6}{*}{\texttt{Qwen2.5-7B} (LoRA)}
 & Base & .923 / 81.0 / 27.1 & .2066 & 59.1 (97.7) & 62.3\% \\
 & Native SFT (CE) & .964 / 91.7 / 41.1 & .1775 & 37.7 (97.1) & 72.0\% \\
 & Matched-Pair CE (\texttt{SyncCE}) & .964 / 91.7 / 37.5 & .1768 & 44.1 (97.8) & 68.9\% \\
 & Paired-DPO (ref.\ copy) & .975 / 93.2 / 47.4 & .1685 & 22.2 (97.1) & 81.4\% \\
 & GRPO-Abstain ($G{=}4$) & .959 / 89.1 / 38.3 & .1799 & 46.0 (98.3) & 68.1\% \\
 & \cellcolor{accentTealSoft}\textbf{\witnessName\ (Ours)} & \cellcolor{accentTealSoft}\textbf{.977} / \textbf{93.7} / \textbf{56.0} & \cellcolor{accentTealSoft}\textbf{.1682} & \cellcolor{accentTealSoft}\textbf{5.8} (90.5) & \cellcolor{accentTealSoft}\textbf{94.0\%} \\
\midrule
\multirow{6}{*}{\texttt{OLMo-2-7B} (LoRA)}
 & Base & .832 / 52.5 / 24.0 & .2593 & 35.9 (85.7) & 70.5\% \\
 & Native SFT (CE) & .929 / 81.2 / 27.3 & .1989 & 48.9 (97.4) & 66.6\% \\
 & Matched-Pair CE (\texttt{SyncCE}) & .930 / 81.2 / 27.6 & .1984 & 49.6 (97.5) & 66.3\% \\
 & Paired-DPO (ref.\ copy) & .963 / 89.4 / 41.0 & .1774 & 13.6 (91.0) & 87.0\% \\
 & GRPO-Abstain ($G{=}4$) & .909 / 74.0 / 15.7 & .2072 & 70.2 (98.0) & 58.3\% \\
 & \cellcolor{accentTealSoft}\textbf{\witnessName\ (Ours)} & \cellcolor{accentTealSoft}\textbf{.967} / \textbf{91.4} / \textbf{43.9} & \cellcolor{accentTealSoft}\textbf{.1731} & \cellcolor{accentTealSoft}\textbf{1.3} (66.7) & \cellcolor{accentTealSoft}\textbf{98.1\%} \\
\midrule
\multirow{3}{*}{\texttt{Qwen2.5-14B} (LoRA)}
 & Base ($14\text{B}$, untrained ref.) & .957 / 93.1 / 28.6 & .1736 & 33.9 (99.1) & 74.5\% \\
 & Matched-Pair CE (\texttt{SyncCE}) & .987 / 97.3 / 50.5 & .1605 & 16.6 (98.3) & 85.6\% \\
 & \cellcolor{accentTealSoft}\textbf{\witnessName\ (14B)} & \cellcolor{accentTealSoft}\textbf{.991} / \textbf{97.9} / \textbf{56.2} & \cellcolor{accentTealSoft}\textbf{.1581} & \cellcolor{accentTealSoft}\textbf{0.7} (86.2) & \cellcolor{accentTealSoft}\textbf{99.2\%} \\
\midrule
\multirow{2}{*}{\texttt{Qwen2.5-7B} (Full-FT)}
 & Matched-Pair CE (\texttt{SyncCE}) & .975 / 94.1 / 49.9 & .1676 & 14.9 (95.8) & 86.5\% \\
 & \cellcolor{accentTealSoft}\textbf{\witnessName\ (Full-FT)} & \cellcolor{accentTealSoft}\textbf{.982} / \textbf{95.1} / \textbf{58.3} & \cellcolor{accentTealSoft}\textbf{.1638} & \cellcolor{accentTealSoft}\textbf{3.4} (87.9) & \cellcolor{accentTealSoft}\textbf{96.3\%} \\
\midrule
\multirow{2}{*}{\texttt{OLMo-2-7B} (Full-FT)}
 & Matched-Pair CE (\texttt{SyncCE}) & .973 / 93.4 / 44.8 & .1703 & 20.8 (96.9) & 82.3\% \\
 & \cellcolor{accentTealSoft}\textbf{\witnessName\ (Full-FT)} & \cellcolor{accentTealSoft}\textbf{.980} / \textbf{94.3} / \textbf{48.8} & \cellcolor{accentTealSoft}\textbf{.1643} & \cellcolor{accentTealSoft}\textbf{0.6} (72.3) & \cellcolor{accentTealSoft}\textbf{99.2\%} \\
\bottomrule
\end{tabular}
\end{table}

\end{document}